\documentclass[11pt]{article}
\pdfoutput=1 

\usepackage[letterpaper, margin=1in]{geometry}
\usepackage[T1]{fontenc}
\usepackage[utf8]{inputenc}
\usepackage{mathptmx}                 
\usepackage[scaled=0.92]{helvet}      
\usepackage{microtype}

\usepackage{amsmath, amssymb, mathtools}
\DeclareMathOperator{\softmax}{softmax}
\DeclareMathOperator*{\argmax}{arg\,max}
\newcommand{\lmhead}{\texttt{lm\_head}}
\newcommand{\Pc}{P_{\mathrm{c}}}       

\usepackage{booktabs, multirow, array}
\usepackage{graphicx}
\usepackage{float}                    
\usepackage{placeins}                 
\usepackage[font=small, labelfont=bf, labelsep=period, skip=7pt]{caption}
\usepackage{enumitem}
\usepackage{xcolor}
\usepackage{pifont}
\usepackage{tikz}
\usetikzlibrary{arrows.meta}

\definecolor{cBlue}{HTML}{0F4D92}
\definecolor{cBlue2}{HTML}{3775BA}
\definecolor{cBlueL}{HTML}{DCE8F5}
\definecolor{cGreen}{HTML}{2E7D3A}
\definecolor{cGreenM}{HTML}{8BCF8B}
\definecolor{cGreenL}{HTML}{DDF3DE}
\definecolor{cRed}{HTML}{B64342}
\definecolor{cRedM}{HTML}{E9A6A1}
\definecolor{cRedL}{HTML}{F6CFCB}
\definecolor{cGrey}{HTML}{CFCECE}
\definecolor{cGreyL}{HTML}{ECECEC}
\definecolor{cGreyM}{HTML}{767676}
\definecolor{cGreyD}{HTML}{4D4D4D}
\definecolor{cInk}{HTML}{272727}
\definecolor{cPanel}{HTML}{F5F5F5}

\usepackage[numbers, sort&compress]{natbib}
\usepackage[colorlinks=true, linkcolor=cBlue, citecolor=cBlue, urlcolor=cBlue,
    pdfauthor={Ao Sun}, pdftitle={CHAIR2: Learning Which of a Model's Answers to Trust from Designed Questions}]{hyperref}
\usepackage[capitalize, noabbrev]{cleveref}

\newcommand{\ours}{CHAIR2}
\DeclareRobustCommand{\V}[1]{\ifcsname num:#1\endcsname\csname num:#1\endcsname\else\textcolor{cRed}{\textbf{[?\detokenize{#1}]}}\fi}
\newcommand{\Vx}[1]{\csname num:#1\endcsname}   
\newcommand{\lead}[1]{\textbf{#1}\enspace}   
\newcommand{\re}{$^\dagger$}           
\expandafter\newcommand\csname num:r.n\endcsname{23}
\expandafter\newcommand\csname num:r.models\endcsname{4}
\expandafter\newcommand\csname num:r.tasks\endcsname{7}
\expandafter\newcommand\csname num:has.arith\endcsname{1}
\expandafter\newcommand\csname num:has.math\endcsname{1}
\expandafter\newcommand\csname num:has.logic\endcsname{1}
\expandafter\newcommand\csname num:has.knowledge\endcsname{1}
\expandafter\newcommand\csname num:r.arith.n\endcsname{8}
\expandafter\newcommand\csname num:r.arith.models\endcsname{4}
\expandafter\newcommand\csname num:r.arith.pos\endcsname{8}
\expandafter\newcommand\csname num:r.arith.sig\endcsname{6}
\expandafter\newcommand\csname num:r.arith.neg\endcsname{0}
\expandafter\newcommand\csname num:r.arith.tie\endcsname{0}
\expandafter\newcommand\csname num:r.arith.gain.min\endcsname{\ensuremath{+}0.3}
\expandafter\newcommand\csname num:r.arith.gain.max\endcsname{\ensuremath{+}7.5}
\expandafter\newcommand\csname num:r.arith.auroc.min\endcsname{0.85}
\expandafter\newcommand\csname num:r.arith.auroc.max\endcsname{0.94}
\expandafter\newcommand\csname num:r.arith.auroc.vscontrol.pos\endcsname{8}
\expandafter\newcommand\csname num:r.arith.auroc.vscontrol.mean\endcsname{\ensuremath{+}0.071}
\expandafter\newcommand\csname num:r.arith.auroc.vslilave.pos\endcsname{8}
\expandafter\newcommand\csname num:r.arith.auroc.vslilave.mean\endcsname{\ensuremath{+}0.033}
\expandafter\newcommand\csname num:r.arith.vote.vslilave.pos\endcsname{7}
\expandafter\newcommand\csname num:r.arith.vote.vslilave.sig\endcsname{1}
\expandafter\newcommand\csname num:r.arith.lilave.vssc.pos\endcsname{8}
\expandafter\newcommand\csname num:r.arith.lilave.vssc.mean\endcsname{\ensuremath{+}3.7}
\expandafter\newcommand\csname num:r.arith.both.better\endcsname{4}
\expandafter\newcommand\csname num:r.arith.both.mean\endcsname{\ensuremath{+}0.1}
\expandafter\newcommand\csname num:r.arith.half.pos\endcsname{8}
\expandafter\newcommand\csname num:r.arith.gain\endcsname{\ensuremath{+}4.8}
\expandafter\newcommand\csname num:r.arith.gain.ci\endcsname{[\ensuremath{+}3.7, \ensuremath{+}5.7]}
\expandafter\newcommand\csname num:r.arith.gain.k4\endcsname{\ensuremath{+}4.8}
\expandafter\newcommand\csname num:r.arith.gain.k4.ci\endcsname{[\ensuremath{+}3.8, \ensuremath{+}5.9]}
\expandafter\newcommand\csname num:r.arith.gain.k2\endcsname{\ensuremath{+}7.9}
\expandafter\newcommand\csname num:r.arith.gain.k2.ci\endcsname{[\ensuremath{+}6.7, \ensuremath{+}9.2]}
\expandafter\newcommand\csname num:r.arith.vsgreedy\endcsname{\ensuremath{+}13.9}
\expandafter\newcommand\csname num:r.arith.vsgreedy.ci\endcsname{[\ensuremath{+}12.2, \ensuremath{+}15.6]}
\expandafter\newcommand\csname num:r.arith.sc.vsgreedy\endcsname{\ensuremath{+}9.2}
\expandafter\newcommand\csname num:r.arith.sc.vsgreedy.ci\endcsname{[\ensuremath{+}7.6, \ensuremath{+}10.8]}
\expandafter\newcommand\csname num:r.arith.vscontrol\endcsname{\ensuremath{+}2.9}
\expandafter\newcommand\csname num:r.arith.vscontrol.ci\endcsname{[\ensuremath{+}2.1, \ensuremath{+}3.6]}
\expandafter\newcommand\csname num:r.arith.vslilave\endcsname{\ensuremath{+}1.0}
\expandafter\newcommand\csname num:r.arith.vslilave.ci\endcsname{[\ensuremath{+}0.3, \ensuremath{+}1.7]}
\expandafter\newcommand\csname num:r.arith.lilave.vssc.pooled\endcsname{\ensuremath{+}3.7}
\expandafter\newcommand\csname num:r.arith.lilave.vssc.pooled.ci\endcsname{[\ensuremath{+}2.9, \ensuremath{+}4.5]}
\expandafter\newcommand\csname num:r.arith.t4vs8\endcsname{\ensuremath{+}0.9}
\expandafter\newcommand\csname num:r.arith.t4vs8.ci\endcsname{[\ensuremath{-}0.3, \ensuremath{+}2.0]}
\expandafter\newcommand\csname num:r.arith.t2vs4\endcsname{\ensuremath{-}2.5}
\expandafter\newcommand\csname num:r.arith.t2vs4.ci\endcsname{[\ensuremath{-}3.6, \ensuremath{-}1.3]}
\expandafter\newcommand\csname num:r.math.n\endcsname{3}
\expandafter\newcommand\csname num:r.math.models\endcsname{3}
\expandafter\newcommand\csname num:r.math.pos\endcsname{3}
\expandafter\newcommand\csname num:r.math.sig\endcsname{1}
\expandafter\newcommand\csname num:r.math.neg\endcsname{0}
\expandafter\newcommand\csname num:r.math.tie\endcsname{0}
\expandafter\newcommand\csname num:r.math.gain.min\endcsname{\ensuremath{+}0.5}
\expandafter\newcommand\csname num:r.math.gain.max\endcsname{\ensuremath{+}2.3}
\expandafter\newcommand\csname num:r.math.auroc.min\endcsname{0.89}
\expandafter\newcommand\csname num:r.math.auroc.max\endcsname{0.93}
\expandafter\newcommand\csname num:r.math.auroc.vscontrol.pos\endcsname{3}
\expandafter\newcommand\csname num:r.math.auroc.vscontrol.mean\endcsname{\ensuremath{+}0.053}
\expandafter\newcommand\csname num:r.math.auroc.vslilave.pos\endcsname{3}
\expandafter\newcommand\csname num:r.math.auroc.vslilave.mean\endcsname{\ensuremath{+}0.024}
\expandafter\newcommand\csname num:r.math.vote.vslilave.pos\endcsname{3}
\expandafter\newcommand\csname num:r.math.vote.vslilave.sig\endcsname{0}
\expandafter\newcommand\csname num:r.math.lilave.vssc.pos\endcsname{3}
\expandafter\newcommand\csname num:r.math.lilave.vssc.mean\endcsname{\ensuremath{+}0.8}
\expandafter\newcommand\csname num:r.math.both.better\endcsname{2}
\expandafter\newcommand\csname num:r.math.both.mean\endcsname{\ensuremath{+}0.0}
\expandafter\newcommand\csname num:r.math.half.pos\endcsname{3}
\expandafter\newcommand\csname num:r.math.gain\endcsname{\ensuremath{+}1.3}
\expandafter\newcommand\csname num:r.math.gain.ci\endcsname{[\ensuremath{-}0.1, \ensuremath{+}2.5]}
\expandafter\newcommand\csname num:r.math.gain.k4\endcsname{\ensuremath{+}1.2}
\expandafter\newcommand\csname num:r.math.gain.k4.ci\endcsname{[\ensuremath{-}0.1, \ensuremath{+}2.6]}
\expandafter\newcommand\csname num:r.math.gain.k2\endcsname{\ensuremath{+}1.5}
\expandafter\newcommand\csname num:r.math.gain.k2.ci\endcsname{[\ensuremath{+}0.2, \ensuremath{+}2.8]}
\expandafter\newcommand\csname num:r.math.vsgreedy\endcsname{\ensuremath{+}9.4}
\expandafter\newcommand\csname num:r.math.vsgreedy.ci\endcsname{[\ensuremath{+}7.2, \ensuremath{+}11.8]}
\expandafter\newcommand\csname num:r.math.sc.vsgreedy\endcsname{\ensuremath{+}8.2}
\expandafter\newcommand\csname num:r.math.sc.vsgreedy.ci\endcsname{[\ensuremath{+}5.9, \ensuremath{+}10.6]}
\expandafter\newcommand\csname num:r.math.vscontrol\endcsname{\ensuremath{+}1.6}
\expandafter\newcommand\csname num:r.math.vscontrol.ci\endcsname{[\ensuremath{+}0.5, \ensuremath{+}2.7]}
\expandafter\newcommand\csname num:r.math.vslilave\endcsname{\ensuremath{+}0.5}
\expandafter\newcommand\csname num:r.math.vslilave.ci\endcsname{[\ensuremath{-}0.7, \ensuremath{+}1.7]}
\expandafter\newcommand\csname num:r.math.lilave.vssc.pooled\endcsname{\ensuremath{+}0.8}
\expandafter\newcommand\csname num:r.math.lilave.vssc.pooled.ci\endcsname{[\ensuremath{-}0.3, \ensuremath{+}1.8]}
\expandafter\newcommand\csname num:r.math.t4vs8\endcsname{\ensuremath{-}1.9}
\expandafter\newcommand\csname num:r.math.t4vs8.ci\endcsname{[\ensuremath{-}3.4, \ensuremath{-}0.3]}
\expandafter\newcommand\csname num:r.math.t2vs4\endcsname{\ensuremath{-}3.2}
\expandafter\newcommand\csname num:r.math.t2vs4.ci\endcsname{[\ensuremath{-}4.6, \ensuremath{-}1.8]}
\expandafter\newcommand\csname num:r.logic.n\endcsname{5}
\expandafter\newcommand\csname num:r.logic.models\endcsname{3}
\expandafter\newcommand\csname num:r.logic.pos\endcsname{4}
\expandafter\newcommand\csname num:r.logic.sig\endcsname{2}
\expandafter\newcommand\csname num:r.logic.neg\endcsname{1}
\expandafter\newcommand\csname num:r.logic.tie\endcsname{0}
\expandafter\newcommand\csname num:r.logic.gain.min\endcsname{\ensuremath{-}0.5}
\expandafter\newcommand\csname num:r.logic.gain.max\endcsname{\ensuremath{+}8.8}
\expandafter\newcommand\csname num:r.logic.auroc.min\endcsname{0.66}
\expandafter\newcommand\csname num:r.logic.auroc.max\endcsname{0.88}
\expandafter\newcommand\csname num:r.logic.auroc.vscontrol.pos\endcsname{5}
\expandafter\newcommand\csname num:r.logic.auroc.vscontrol.mean\endcsname{\ensuremath{+}0.118}
\expandafter\newcommand\csname num:r.logic.auroc.vslilave.pos\endcsname{5}
\expandafter\newcommand\csname num:r.logic.auroc.vslilave.mean\endcsname{\ensuremath{+}0.025}
\expandafter\newcommand\csname num:r.logic.vote.vslilave.pos\endcsname{3}
\expandafter\newcommand\csname num:r.logic.vote.vslilave.sig\endcsname{1}
\expandafter\newcommand\csname num:r.logic.lilave.vssc.pos\endcsname{5}
\expandafter\newcommand\csname num:r.logic.lilave.vssc.mean\endcsname{\ensuremath{+}2.9}
\expandafter\newcommand\csname num:r.logic.both.better\endcsname{1}
\expandafter\newcommand\csname num:r.logic.both.mean\endcsname{\ensuremath{+}0.1}
\expandafter\newcommand\csname num:r.logic.half.pos\endcsname{5}
\expandafter\newcommand\csname num:r.logic.gain\endcsname{\ensuremath{+}4.0}
\expandafter\newcommand\csname num:r.logic.gain.ci\endcsname{[\ensuremath{+}2.7, \ensuremath{+}5.3]}
\expandafter\newcommand\csname num:r.logic.gain.k4\endcsname{\ensuremath{+}3.4}
\expandafter\newcommand\csname num:r.logic.gain.k4.ci\endcsname{[\ensuremath{+}2.0, \ensuremath{+}4.8]}
\expandafter\newcommand\csname num:r.logic.gain.k2\endcsname{\ensuremath{+}2.4}
\expandafter\newcommand\csname num:r.logic.gain.k2.ci\endcsname{[\ensuremath{+}0.9, \ensuremath{+}3.9]}
\expandafter\newcommand\csname num:r.logic.vsgreedy\endcsname{\ensuremath{+}13.6}
\expandafter\newcommand\csname num:r.logic.vsgreedy.ci\endcsname{[\ensuremath{+}11.1, \ensuremath{+}16.1]}
\expandafter\newcommand\csname num:r.logic.sc.vsgreedy\endcsname{\ensuremath{+}9.7}
\expandafter\newcommand\csname num:r.logic.sc.vsgreedy.ci\endcsname{[\ensuremath{+}6.9, \ensuremath{+}12.2]}
\expandafter\newcommand\csname num:r.logic.vscontrol\endcsname{\ensuremath{+}3.0}
\expandafter\newcommand\csname num:r.logic.vscontrol.ci\endcsname{[\ensuremath{+}1.9, \ensuremath{+}4.2]}
\expandafter\newcommand\csname num:r.logic.vslilave\endcsname{\ensuremath{+}1.1}
\expandafter\newcommand\csname num:r.logic.vslilave.ci\endcsname{[\ensuremath{+}0.1, \ensuremath{+}2.2]}
\expandafter\newcommand\csname num:r.logic.lilave.vssc.pooled\endcsname{\ensuremath{+}2.9}
\expandafter\newcommand\csname num:r.logic.lilave.vssc.pooled.ci\endcsname{[\ensuremath{+}1.6, \ensuremath{+}4.2]}
\expandafter\newcommand\csname num:r.logic.t4vs8\endcsname{\ensuremath{-}0.2}
\expandafter\newcommand\csname num:r.logic.t4vs8.ci\endcsname{[\ensuremath{-}2.1, \ensuremath{+}1.6]}
\expandafter\newcommand\csname num:r.logic.t2vs4\endcsname{\ensuremath{-}1.7}
\expandafter\newcommand\csname num:r.logic.t2vs4.ci\endcsname{[\ensuremath{-}3.5, \ensuremath{+}0.1]}
\expandafter\newcommand\csname num:r.knowledge.n\endcsname{7}
\expandafter\newcommand\csname num:r.knowledge.models\endcsname{4}
\expandafter\newcommand\csname num:r.knowledge.pos\endcsname{6}
\expandafter\newcommand\csname num:r.knowledge.sig\endcsname{2}
\expandafter\newcommand\csname num:r.knowledge.neg\endcsname{0}
\expandafter\newcommand\csname num:r.knowledge.tie\endcsname{1}
\expandafter\newcommand\csname num:r.knowledge.gain.min\endcsname{\ensuremath{+}0.0}
\expandafter\newcommand\csname num:r.knowledge.gain.max\endcsname{\ensuremath{+}4.3}
\expandafter\newcommand\csname num:r.knowledge.auroc.min\endcsname{0.67}
\expandafter\newcommand\csname num:r.knowledge.auroc.max\endcsname{0.79}
\expandafter\newcommand\csname num:r.knowledge.auroc.vscontrol.pos\endcsname{7}
\expandafter\newcommand\csname num:r.knowledge.auroc.vscontrol.mean\endcsname{\ensuremath{+}0.090}
\expandafter\newcommand\csname num:r.knowledge.auroc.vslilave.pos\endcsname{7}
\expandafter\newcommand\csname num:r.knowledge.auroc.vslilave.mean\endcsname{\ensuremath{+}0.024}
\expandafter\newcommand\csname num:r.knowledge.vote.vslilave.pos\endcsname{7}
\expandafter\newcommand\csname num:r.knowledge.vote.vslilave.sig\endcsname{1}
\expandafter\newcommand\csname num:r.knowledge.lilave.vssc.pos\endcsname{3}
\expandafter\newcommand\csname num:r.knowledge.lilave.vssc.mean\endcsname{\ensuremath{+}0.4}
\expandafter\newcommand\csname num:r.knowledge.both.better\endcsname{2}
\expandafter\newcommand\csname num:r.knowledge.both.mean\endcsname{\ensuremath{+}0.1}
\expandafter\newcommand\csname num:r.knowledge.half.pos\endcsname{6}
\expandafter\newcommand\csname num:r.knowledge.gain\endcsname{\ensuremath{+}1.9}
\expandafter\newcommand\csname num:r.knowledge.gain.ci\endcsname{[\ensuremath{+}1.0, \ensuremath{+}2.8]}
\expandafter\newcommand\csname num:r.knowledge.gain.k4\endcsname{\ensuremath{+}1.2}
\expandafter\newcommand\csname num:r.knowledge.gain.k4.ci\endcsname{[\ensuremath{+}0.2, \ensuremath{+}2.3]}
\expandafter\newcommand\csname num:r.knowledge.gain.k2\endcsname{\ensuremath{+}2.3}
\expandafter\newcommand\csname num:r.knowledge.gain.k2.ci\endcsname{[\ensuremath{+}1.0, \ensuremath{+}3.5]}
\expandafter\newcommand\csname num:r.knowledge.vsgreedy\endcsname{\ensuremath{+}8.7}
\expandafter\newcommand\csname num:r.knowledge.vsgreedy.ci\endcsname{[\ensuremath{+}6.6, \ensuremath{+}10.7]}
\expandafter\newcommand\csname num:r.knowledge.sc.vsgreedy\endcsname{\ensuremath{+}6.8}
\expandafter\newcommand\csname num:r.knowledge.sc.vsgreedy.ci\endcsname{[\ensuremath{+}4.7, \ensuremath{+}8.8]}
\expandafter\newcommand\csname num:r.knowledge.vscontrol\endcsname{\ensuremath{+}1.9}
\expandafter\newcommand\csname num:r.knowledge.vscontrol.ci\endcsname{[\ensuremath{+}1.1, \ensuremath{+}2.7]}
\expandafter\newcommand\csname num:r.knowledge.vslilave\endcsname{\ensuremath{+}1.5}
\expandafter\newcommand\csname num:r.knowledge.vslilave.ci\endcsname{[\ensuremath{+}0.8, \ensuremath{+}2.2]}
\expandafter\newcommand\csname num:r.knowledge.lilave.vssc.pooled\endcsname{\ensuremath{+}0.4}
\expandafter\newcommand\csname num:r.knowledge.lilave.vssc.pooled.ci\endcsname{[\ensuremath{-}0.4, \ensuremath{+}1.2]}
\expandafter\newcommand\csname num:r.knowledge.t4vs8\endcsname{\ensuremath{+}0.4}
\expandafter\newcommand\csname num:r.knowledge.t4vs8.ci\endcsname{[\ensuremath{-}0.9, \ensuremath{+}1.7]}
\expandafter\newcommand\csname num:r.knowledge.t2vs4\endcsname{\ensuremath{-}2.1}
\expandafter\newcommand\csname num:r.knowledge.t2vs4.ci\endcsname{[\ensuremath{-}3.5, \ensuremath{-}0.7]}
\expandafter\newcommand\csname num:r.all.models\endcsname{4}
\expandafter\newcommand\csname num:r.all.pos\endcsname{21}
\expandafter\newcommand\csname num:r.all.sig\endcsname{11}
\expandafter\newcommand\csname num:r.all.neg\endcsname{1}
\expandafter\newcommand\csname num:r.all.tie\endcsname{1}
\expandafter\newcommand\csname num:r.all.gain.min\endcsname{\ensuremath{-}0.5}
\expandafter\newcommand\csname num:r.all.gain.max\endcsname{\ensuremath{+}8.8}
\expandafter\newcommand\csname num:r.all.auroc.min\endcsname{0.66}
\expandafter\newcommand\csname num:r.all.auroc.max\endcsname{0.94}
\expandafter\newcommand\csname num:r.all.auroc.vscontrol.pos\endcsname{23}
\expandafter\newcommand\csname num:r.all.auroc.vscontrol.mean\endcsname{\ensuremath{+}0.085}
\expandafter\newcommand\csname num:r.all.auroc.vslilave.pos\endcsname{23}
\expandafter\newcommand\csname num:r.all.auroc.vslilave.mean\endcsname{\ensuremath{+}0.027}
\expandafter\newcommand\csname num:r.all.vote.vslilave.pos\endcsname{20}
\expandafter\newcommand\csname num:r.all.vote.vslilave.sig\endcsname{3}
\expandafter\newcommand\csname num:r.all.lilave.vssc.pos\endcsname{19}
\expandafter\newcommand\csname num:r.all.lilave.vssc.mean\endcsname{\ensuremath{+}2.1}
\expandafter\newcommand\csname num:r.all.both.better\endcsname{9}
\expandafter\newcommand\csname num:r.all.both.mean\endcsname{\ensuremath{+}0.1}
\expandafter\newcommand\csname num:r.all.half.pos\endcsname{22}
\expandafter\newcommand\csname num:r.all.gain\endcsname{\ensuremath{+}3.3}
\expandafter\newcommand\csname num:r.all.gain.ci\endcsname{[\ensuremath{+}2.7, \ensuremath{+}3.8]}
\expandafter\newcommand\csname num:r.all.gain.k4\endcsname{\ensuremath{+}2.9}
\expandafter\newcommand\csname num:r.all.gain.k4.ci\endcsname{[\ensuremath{+}2.3, \ensuremath{+}3.5]}
\expandafter\newcommand\csname num:r.all.gain.k2\endcsname{\ensuremath{+}4.1}
\expandafter\newcommand\csname num:r.all.gain.k2.ci\endcsname{[\ensuremath{+}3.5, \ensuremath{+}4.8]}
\expandafter\newcommand\csname num:r.all.vsgreedy\endcsname{\ensuremath{+}11.7}
\expandafter\newcommand\csname num:r.all.vsgreedy.ci\endcsname{[\ensuremath{+}10.6, \ensuremath{+}12.7]}
\expandafter\newcommand\csname num:r.all.sc.vsgreedy\endcsname{\ensuremath{+}8.4}
\expandafter\newcommand\csname num:r.all.sc.vsgreedy.ci\endcsname{[\ensuremath{+}7.3, \ensuremath{+}9.5]}
\expandafter\newcommand\csname num:r.all.vscontrol\endcsname{\ensuremath{+}2.4}
\expandafter\newcommand\csname num:r.all.vscontrol.ci\endcsname{[\ensuremath{+}2.0, \ensuremath{+}2.9]}
\expandafter\newcommand\csname num:r.all.vslilave\endcsname{\ensuremath{+}1.1}
\expandafter\newcommand\csname num:r.all.vslilave.ci\endcsname{[\ensuremath{+}0.7, \ensuremath{+}1.5]}
\expandafter\newcommand\csname num:r.all.lilave.vssc.pooled\endcsname{\ensuremath{+}2.1}
\expandafter\newcommand\csname num:r.all.lilave.vssc.pooled.ci\endcsname{[\ensuremath{+}1.6, \ensuremath{+}2.6]}
\expandafter\newcommand\csname num:r.all.t4vs8\endcsname{\ensuremath{+}0.1}
\expandafter\newcommand\csname num:r.all.t4vs8.ci\endcsname{[\ensuremath{-}0.6, \ensuremath{+}0.8]}
\expandafter\newcommand\csname num:r.all.t2vs4\endcsname{\ensuremath{-}2.3}
\expandafter\newcommand\csname num:r.all.t2vs4.ci\endcsname{[\ensuremath{-}3.0, \ensuremath{-}1.5]}
\expandafter\newcommand\csname num:r.task.arc.n\endcsname{3}
\expandafter\newcommand\csname num:r.task.arc.models\endcsname{3}
\expandafter\newcommand\csname num:r.task.arc.pos\endcsname{3}
\expandafter\newcommand\csname num:r.task.arc.sig\endcsname{1}
\expandafter\newcommand\csname num:r.task.arc.neg\endcsname{0}
\expandafter\newcommand\csname num:r.task.arc.tie\endcsname{0}
\expandafter\newcommand\csname num:r.task.arc.gain.min\endcsname{\ensuremath{+}1.0}
\expandafter\newcommand\csname num:r.task.arc.gain.max\endcsname{\ensuremath{+}4.3}
\expandafter\newcommand\csname num:r.task.arc.auroc.min\endcsname{0.73}
\expandafter\newcommand\csname num:r.task.arc.auroc.max\endcsname{0.78}
\expandafter\newcommand\csname num:r.task.arc.auroc.vscontrol.pos\endcsname{3}
\expandafter\newcommand\csname num:r.task.arc.auroc.vscontrol.mean\endcsname{\ensuremath{+}0.093}
\expandafter\newcommand\csname num:r.task.arc.auroc.vslilave.pos\endcsname{3}
\expandafter\newcommand\csname num:r.task.arc.auroc.vslilave.mean\endcsname{\ensuremath{+}0.017}
\expandafter\newcommand\csname num:r.task.arc.vote.vslilave.pos\endcsname{3}
\expandafter\newcommand\csname num:r.task.arc.vote.vslilave.sig\endcsname{0}
\expandafter\newcommand\csname num:r.task.arc.lilave.vssc.pos\endcsname{2}
\expandafter\newcommand\csname num:r.task.arc.lilave.vssc.mean\endcsname{\ensuremath{+}1.1}
\expandafter\newcommand\csname num:r.task.arc.both.better\endcsname{2}
\expandafter\newcommand\csname num:r.task.arc.both.mean\endcsname{\ensuremath{+}0.3}
\expandafter\newcommand\csname num:r.task.arc.half.pos\endcsname{3}
\expandafter\newcommand\csname num:r.task.arc.gain\endcsname{\ensuremath{+}2.4}
\expandafter\newcommand\csname num:r.task.arc.gain.ci\endcsname{[\ensuremath{+}0.9, \ensuremath{+}3.8]}
\expandafter\newcommand\csname num:r.task.arc.gain.k4\endcsname{\ensuremath{+}1.7}
\expandafter\newcommand\csname num:r.task.arc.gain.k4.ci\endcsname{[\ensuremath{-}0.1, \ensuremath{+}3.3]}
\expandafter\newcommand\csname num:r.task.arc.gain.k2\endcsname{\ensuremath{+}2.0}
\expandafter\newcommand\csname num:r.task.arc.gain.k2.ci\endcsname{[\ensuremath{+}0.0, \ensuremath{+}3.8]}
\expandafter\newcommand\csname num:r.task.arc.vsgreedy\endcsname{\ensuremath{+}11.5}
\expandafter\newcommand\csname num:r.task.arc.vsgreedy.ci\endcsname{[\ensuremath{+}8.3, \ensuremath{+}14.6]}
\expandafter\newcommand\csname num:r.task.arc.sc.vsgreedy\endcsname{\ensuremath{+}9.1}
\expandafter\newcommand\csname num:r.task.arc.sc.vsgreedy.ci\endcsname{[\ensuremath{+}6.2, \ensuremath{+}12.2]}
\expandafter\newcommand\csname num:r.task.arc.vscontrol\endcsname{\ensuremath{+}1.7}
\expandafter\newcommand\csname num:r.task.arc.vscontrol.ci\endcsname{[\ensuremath{+}0.3, \ensuremath{+}2.9]}
\expandafter\newcommand\csname num:r.task.arc.vslilave\endcsname{\ensuremath{+}1.3}
\expandafter\newcommand\csname num:r.task.arc.vslilave.ci\endcsname{[\ensuremath{+}0.1, \ensuremath{+}2.5]}
\expandafter\newcommand\csname num:r.task.arc.lilave.vssc.pooled\endcsname{\ensuremath{+}1.1}
\expandafter\newcommand\csname num:r.task.arc.lilave.vssc.pooled.ci\endcsname{[\ensuremath{-}0.2, \ensuremath{+}2.3]}
\expandafter\newcommand\csname num:r.task.arc.t4vs8\endcsname{\ensuremath{+}0.6}
\expandafter\newcommand\csname num:r.task.arc.t4vs8.ci\endcsname{[\ensuremath{-}1.5, \ensuremath{+}2.8]}
\expandafter\newcommand\csname num:r.task.arc.t2vs4\endcsname{\ensuremath{-}3.9}
\expandafter\newcommand\csname num:r.task.arc.t2vs4.ci\endcsname{[\ensuremath{-}6.0, \ensuremath{-}1.9]}
\expandafter\newcommand\csname num:r.task.deduction.n\endcsname{2}
\expandafter\newcommand\csname num:r.task.deduction.models\endcsname{2}
\expandafter\newcommand\csname num:r.task.deduction.pos\endcsname{1}
\expandafter\newcommand\csname num:r.task.deduction.sig\endcsname{0}
\expandafter\newcommand\csname num:r.task.deduction.neg\endcsname{1}
\expandafter\newcommand\csname num:r.task.deduction.tie\endcsname{0}
\expandafter\newcommand\csname num:r.task.deduction.gain.min\endcsname{\ensuremath{-}0.5}
\expandafter\newcommand\csname num:r.task.deduction.gain.max\endcsname{\ensuremath{+}1.8}
\expandafter\newcommand\csname num:r.task.deduction.auroc.min\endcsname{0.66}
\expandafter\newcommand\csname num:r.task.deduction.auroc.max\endcsname{0.69}
\expandafter\newcommand\csname num:r.task.deduction.auroc.vscontrol.pos\endcsname{2}
\expandafter\newcommand\csname num:r.task.deduction.auroc.vscontrol.mean\endcsname{\ensuremath{+}0.072}
\expandafter\newcommand\csname num:r.task.deduction.auroc.vslilave.pos\endcsname{2}
\expandafter\newcommand\csname num:r.task.deduction.auroc.vslilave.mean\endcsname{\ensuremath{+}0.010}
\expandafter\newcommand\csname num:r.task.deduction.vote.vslilave.pos\endcsname{1}
\expandafter\newcommand\csname num:r.task.deduction.vote.vslilave.sig\endcsname{0}
\expandafter\newcommand\csname num:r.task.deduction.lilave.vssc.pos\endcsname{2}
\expandafter\newcommand\csname num:r.task.deduction.lilave.vssc.mean\endcsname{\ensuremath{+}0.6}
\expandafter\newcommand\csname num:r.task.deduction.both.better\endcsname{0}
\expandafter\newcommand\csname num:r.task.deduction.both.mean\endcsname{\ensuremath{-}0.1}
\expandafter\newcommand\csname num:r.task.deduction.half.pos\endcsname{2}
\expandafter\newcommand\csname num:r.task.deduction.gain\endcsname{\ensuremath{+}0.6}
\expandafter\newcommand\csname num:r.task.deduction.gain.ci\endcsname{[\ensuremath{-}1.0, \ensuremath{+}2.3]}
\expandafter\newcommand\csname num:r.task.deduction.gain.k4\endcsname{\ensuremath{+}1.5}
\expandafter\newcommand\csname num:r.task.deduction.gain.k4.ci\endcsname{[\ensuremath{-}0.3, \ensuremath{+}3.4]}
\expandafter\newcommand\csname num:r.task.deduction.gain.k2\endcsname{\ensuremath{+}0.4}
\expandafter\newcommand\csname num:r.task.deduction.gain.k2.ci\endcsname{[\ensuremath{-}2.0, \ensuremath{+}2.8]}
\expandafter\newcommand\csname num:r.task.deduction.vsgreedy\endcsname{\ensuremath{+}3.9}
\expandafter\newcommand\csname num:r.task.deduction.vsgreedy.ci\endcsname{[\ensuremath{+}0.1, \ensuremath{+}7.6]}
\expandafter\newcommand\csname num:r.task.deduction.sc.vsgreedy\endcsname{\ensuremath{+}3.3}
\expandafter\newcommand\csname num:r.task.deduction.sc.vsgreedy.ci\endcsname{[\ensuremath{-}0.5, \ensuremath{+}7.0]}
\expandafter\newcommand\csname num:r.task.deduction.vscontrol\endcsname{\ensuremath{+}0.8}
\expandafter\newcommand\csname num:r.task.deduction.vscontrol.ci\endcsname{[\ensuremath{-}0.6, \ensuremath{+}2.1]}
\expandafter\newcommand\csname num:r.task.deduction.vslilave\endcsname{\ensuremath{+}0.0}
\expandafter\newcommand\csname num:r.task.deduction.vslilave.ci\endcsname{[\ensuremath{-}1.5, \ensuremath{+}1.5]}
\expandafter\newcommand\csname num:r.task.deduction.lilave.vssc.pooled\endcsname{\ensuremath{+}0.6}
\expandafter\newcommand\csname num:r.task.deduction.lilave.vssc.pooled.ci\endcsname{[\ensuremath{-}1.3, \ensuremath{+}2.5]}
\expandafter\newcommand\csname num:r.task.deduction.t4vs8\endcsname{\ensuremath{-}2.5}
\expandafter\newcommand\csname num:r.task.deduction.t4vs8.ci\endcsname{[\ensuremath{-}4.9, \ensuremath{+}0.0]}
\expandafter\newcommand\csname num:r.task.deduction.t2vs4\endcsname{\ensuremath{-}2.9}
\expandafter\newcommand\csname num:r.task.deduction.t2vs4.ci\endcsname{[\ensuremath{-}5.5, \ensuremath{-}0.1]}
\expandafter\newcommand\csname num:r.task.gsm8k.n\endcsname{4}
\expandafter\newcommand\csname num:r.task.gsm8k.models\endcsname{4}
\expandafter\newcommand\csname num:r.task.gsm8k.pos\endcsname{4}
\expandafter\newcommand\csname num:r.task.gsm8k.sig\endcsname{4}
\expandafter\newcommand\csname num:r.task.gsm8k.neg\endcsname{0}
\expandafter\newcommand\csname num:r.task.gsm8k.tie\endcsname{0}
\expandafter\newcommand\csname num:r.task.gsm8k.gain.min\endcsname{\ensuremath{+}5.2}
\expandafter\newcommand\csname num:r.task.gsm8k.gain.max\endcsname{\ensuremath{+}7.5}
\expandafter\newcommand\csname num:r.task.gsm8k.auroc.min\endcsname{0.87}
\expandafter\newcommand\csname num:r.task.gsm8k.auroc.max\endcsname{0.94}
\expandafter\newcommand\csname num:r.task.gsm8k.auroc.vscontrol.pos\endcsname{4}
\expandafter\newcommand\csname num:r.task.gsm8k.auroc.vscontrol.mean\endcsname{\ensuremath{+}0.063}
\expandafter\newcommand\csname num:r.task.gsm8k.auroc.vslilave.pos\endcsname{4}
\expandafter\newcommand\csname num:r.task.gsm8k.auroc.vslilave.mean\endcsname{\ensuremath{+}0.041}
\expandafter\newcommand\csname num:r.task.gsm8k.vote.vslilave.pos\endcsname{4}
\expandafter\newcommand\csname num:r.task.gsm8k.vote.vslilave.sig\endcsname{0}
\expandafter\newcommand\csname num:r.task.gsm8k.lilave.vssc.pos\endcsname{4}
\expandafter\newcommand\csname num:r.task.gsm8k.lilave.vssc.mean\endcsname{\ensuremath{+}5.6}
\expandafter\newcommand\csname num:r.task.gsm8k.both.better\endcsname{2}
\expandafter\newcommand\csname num:r.task.gsm8k.both.mean\endcsname{\ensuremath{+}0.1}
\expandafter\newcommand\csname num:r.task.gsm8k.half.pos\endcsname{4}
\expandafter\newcommand\csname num:r.task.gsm8k.gain\endcsname{\ensuremath{+}6.2}
\expandafter\newcommand\csname num:r.task.gsm8k.gain.ci\endcsname{[\ensuremath{+}4.8, \ensuremath{+}7.6]}
\expandafter\newcommand\csname num:r.task.gsm8k.gain.k4\endcsname{\ensuremath{+}5.2}
\expandafter\newcommand\csname num:r.task.gsm8k.gain.k4.ci\endcsname{[\ensuremath{+}3.9, \ensuremath{+}6.5]}
\expandafter\newcommand\csname num:r.task.gsm8k.gain.k2\endcsname{\ensuremath{+}7.4}
\expandafter\newcommand\csname num:r.task.gsm8k.gain.k2.ci\endcsname{[\ensuremath{+}5.8, \ensuremath{+}8.9]}
\expandafter\newcommand\csname num:r.task.gsm8k.vsgreedy\endcsname{\ensuremath{+}15.7}
\expandafter\newcommand\csname num:r.task.gsm8k.vsgreedy.ci\endcsname{[\ensuremath{+}13.5, \ensuremath{+}18.0]}
\expandafter\newcommand\csname num:r.task.gsm8k.sc.vsgreedy\endcsname{\ensuremath{+}9.6}
\expandafter\newcommand\csname num:r.task.gsm8k.sc.vsgreedy.ci\endcsname{[\ensuremath{+}7.5, \ensuremath{+}11.7]}
\expandafter\newcommand\csname num:r.task.gsm8k.vscontrol\endcsname{\ensuremath{+}4.0}
\expandafter\newcommand\csname num:r.task.gsm8k.vscontrol.ci\endcsname{[\ensuremath{+}2.9, \ensuremath{+}5.1]}
\expandafter\newcommand\csname num:r.task.gsm8k.vslilave\endcsname{\ensuremath{+}0.6}
\expandafter\newcommand\csname num:r.task.gsm8k.vslilave.ci\endcsname{[\ensuremath{-}0.2, \ensuremath{+}1.5]}
\expandafter\newcommand\csname num:r.task.gsm8k.lilave.vssc.pooled\endcsname{\ensuremath{+}5.6}
\expandafter\newcommand\csname num:r.task.gsm8k.lilave.vssc.pooled.ci\endcsname{[\ensuremath{+}4.3, \ensuremath{+}6.8]}
\expandafter\newcommand\csname num:r.task.gsm8k.t4vs8\endcsname{\ensuremath{+}1.7}
\expandafter\newcommand\csname num:r.task.gsm8k.t4vs8.ci\endcsname{[\ensuremath{+}0.2, \ensuremath{+}3.2]}
\expandafter\newcommand\csname num:r.task.gsm8k.t2vs4\endcsname{\ensuremath{-}2.2}
\expandafter\newcommand\csname num:r.task.gsm8k.t2vs4.ci\endcsname{[\ensuremath{-}3.5, \ensuremath{-}0.8]}
\expandafter\newcommand\csname num:r.task.math.n\endcsname{3}
\expandafter\newcommand\csname num:r.task.math.models\endcsname{3}
\expandafter\newcommand\csname num:r.task.math.pos\endcsname{3}
\expandafter\newcommand\csname num:r.task.math.sig\endcsname{1}
\expandafter\newcommand\csname num:r.task.math.neg\endcsname{0}
\expandafter\newcommand\csname num:r.task.math.tie\endcsname{0}
\expandafter\newcommand\csname num:r.task.math.gain.min\endcsname{\ensuremath{+}0.5}
\expandafter\newcommand\csname num:r.task.math.gain.max\endcsname{\ensuremath{+}2.3}
\expandafter\newcommand\csname num:r.task.math.auroc.min\endcsname{0.89}
\expandafter\newcommand\csname num:r.task.math.auroc.max\endcsname{0.93}
\expandafter\newcommand\csname num:r.task.math.auroc.vscontrol.pos\endcsname{3}
\expandafter\newcommand\csname num:r.task.math.auroc.vscontrol.mean\endcsname{\ensuremath{+}0.053}
\expandafter\newcommand\csname num:r.task.math.auroc.vslilave.pos\endcsname{3}
\expandafter\newcommand\csname num:r.task.math.auroc.vslilave.mean\endcsname{\ensuremath{+}0.024}
\expandafter\newcommand\csname num:r.task.math.vote.vslilave.pos\endcsname{3}
\expandafter\newcommand\csname num:r.task.math.vote.vslilave.sig\endcsname{0}
\expandafter\newcommand\csname num:r.task.math.lilave.vssc.pos\endcsname{3}
\expandafter\newcommand\csname num:r.task.math.lilave.vssc.mean\endcsname{\ensuremath{+}0.8}
\expandafter\newcommand\csname num:r.task.math.both.better\endcsname{2}
\expandafter\newcommand\csname num:r.task.math.both.mean\endcsname{\ensuremath{+}0.0}
\expandafter\newcommand\csname num:r.task.math.half.pos\endcsname{3}
\expandafter\newcommand\csname num:r.task.math.gain\endcsname{\ensuremath{+}1.3}
\expandafter\newcommand\csname num:r.task.math.gain.ci\endcsname{[\ensuremath{-}0.1, \ensuremath{+}2.5]}
\expandafter\newcommand\csname num:r.task.math.gain.k4\endcsname{\ensuremath{+}1.2}
\expandafter\newcommand\csname num:r.task.math.gain.k4.ci\endcsname{[\ensuremath{-}0.1, \ensuremath{+}2.6]}
\expandafter\newcommand\csname num:r.task.math.gain.k2\endcsname{\ensuremath{+}1.5}
\expandafter\newcommand\csname num:r.task.math.gain.k2.ci\endcsname{[\ensuremath{+}0.2, \ensuremath{+}2.8]}
\expandafter\newcommand\csname num:r.task.math.vsgreedy\endcsname{\ensuremath{+}9.4}
\expandafter\newcommand\csname num:r.task.math.vsgreedy.ci\endcsname{[\ensuremath{+}7.2, \ensuremath{+}11.8]}
\expandafter\newcommand\csname num:r.task.math.sc.vsgreedy\endcsname{\ensuremath{+}8.2}
\expandafter\newcommand\csname num:r.task.math.sc.vsgreedy.ci\endcsname{[\ensuremath{+}5.9, \ensuremath{+}10.6]}
\expandafter\newcommand\csname num:r.task.math.vscontrol\endcsname{\ensuremath{+}1.6}
\expandafter\newcommand\csname num:r.task.math.vscontrol.ci\endcsname{[\ensuremath{+}0.5, \ensuremath{+}2.7]}
\expandafter\newcommand\csname num:r.task.math.vslilave\endcsname{\ensuremath{+}0.5}
\expandafter\newcommand\csname num:r.task.math.vslilave.ci\endcsname{[\ensuremath{-}0.7, \ensuremath{+}1.7]}
\expandafter\newcommand\csname num:r.task.math.lilave.vssc.pooled\endcsname{\ensuremath{+}0.8}
\expandafter\newcommand\csname num:r.task.math.lilave.vssc.pooled.ci\endcsname{[\ensuremath{-}0.3, \ensuremath{+}1.8]}
\expandafter\newcommand\csname num:r.task.math.t4vs8\endcsname{\ensuremath{-}1.9}
\expandafter\newcommand\csname num:r.task.math.t4vs8.ci\endcsname{[\ensuremath{-}3.4, \ensuremath{-}0.3]}
\expandafter\newcommand\csname num:r.task.math.t2vs4\endcsname{\ensuremath{-}3.2}
\expandafter\newcommand\csname num:r.task.math.t2vs4.ci\endcsname{[\ensuremath{-}4.6, \ensuremath{-}1.8]}
\expandafter\newcommand\csname num:r.task.proofwriter.n\endcsname{3}
\expandafter\newcommand\csname num:r.task.proofwriter.models\endcsname{3}
\expandafter\newcommand\csname num:r.task.proofwriter.pos\endcsname{3}
\expandafter\newcommand\csname num:r.task.proofwriter.sig\endcsname{2}
\expandafter\newcommand\csname num:r.task.proofwriter.neg\endcsname{0}
\expandafter\newcommand\csname num:r.task.proofwriter.tie\endcsname{0}
\expandafter\newcommand\csname num:r.task.proofwriter.gain.min\endcsname{\ensuremath{+}2.5}
\expandafter\newcommand\csname num:r.task.proofwriter.gain.max\endcsname{\ensuremath{+}8.8}
\expandafter\newcommand\csname num:r.task.proofwriter.auroc.min\endcsname{0.75}
\expandafter\newcommand\csname num:r.task.proofwriter.auroc.max\endcsname{0.88}
\expandafter\newcommand\csname num:r.task.proofwriter.auroc.vscontrol.pos\endcsname{3}
\expandafter\newcommand\csname num:r.task.proofwriter.auroc.vscontrol.mean\endcsname{\ensuremath{+}0.149}
\expandafter\newcommand\csname num:r.task.proofwriter.auroc.vslilave.pos\endcsname{3}
\expandafter\newcommand\csname num:r.task.proofwriter.auroc.vslilave.mean\endcsname{\ensuremath{+}0.035}
\expandafter\newcommand\csname num:r.task.proofwriter.vote.vslilave.pos\endcsname{2}
\expandafter\newcommand\csname num:r.task.proofwriter.vote.vslilave.sig\endcsname{1}
\expandafter\newcommand\csname num:r.task.proofwriter.lilave.vssc.pos\endcsname{3}
\expandafter\newcommand\csname num:r.task.proofwriter.lilave.vssc.mean\endcsname{\ensuremath{+}4.3}
\expandafter\newcommand\csname num:r.task.proofwriter.both.better\endcsname{1}
\expandafter\newcommand\csname num:r.task.proofwriter.both.mean\endcsname{\ensuremath{+}0.3}
\expandafter\newcommand\csname num:r.task.proofwriter.half.pos\endcsname{3}
\expandafter\newcommand\csname num:r.task.proofwriter.gain\endcsname{\ensuremath{+}6.2}
\expandafter\newcommand\csname num:r.task.proofwriter.gain.ci\endcsname{[\ensuremath{+}4.3, \ensuremath{+}8.1]}
\expandafter\newcommand\csname num:r.task.proofwriter.gain.k4\endcsname{\ensuremath{+}4.6}
\expandafter\newcommand\csname num:r.task.proofwriter.gain.k4.ci\endcsname{[\ensuremath{+}2.6, \ensuremath{+}6.6]}
\expandafter\newcommand\csname num:r.task.proofwriter.gain.k2\endcsname{\ensuremath{+}3.7}
\expandafter\newcommand\csname num:r.task.proofwriter.gain.k2.ci\endcsname{[\ensuremath{+}1.8, \ensuremath{+}5.7]}
\expandafter\newcommand\csname num:r.task.proofwriter.vsgreedy\endcsname{\ensuremath{+}20.1}
\expandafter\newcommand\csname num:r.task.proofwriter.vsgreedy.ci\endcsname{[\ensuremath{+}16.9, \ensuremath{+}23.3]}
\expandafter\newcommand\csname num:r.task.proofwriter.sc.vsgreedy\endcsname{\ensuremath{+}13.9}
\expandafter\newcommand\csname num:r.task.proofwriter.sc.vsgreedy.ci\endcsname{[\ensuremath{+}10.3, \ensuremath{+}17.2]}
\expandafter\newcommand\csname num:r.task.proofwriter.vscontrol\endcsname{\ensuremath{+}4.5}
\expandafter\newcommand\csname num:r.task.proofwriter.vscontrol.ci\endcsname{[\ensuremath{+}2.8, \ensuremath{+}6.3]}
\expandafter\newcommand\csname num:r.task.proofwriter.vslilave\endcsname{\ensuremath{+}1.8}
\expandafter\newcommand\csname num:r.task.proofwriter.vslilave.ci\endcsname{[\ensuremath{+}0.4, \ensuremath{+}3.3]}
\expandafter\newcommand\csname num:r.task.proofwriter.lilave.vssc.pooled\endcsname{\ensuremath{+}4.3}
\expandafter\newcommand\csname num:r.task.proofwriter.lilave.vssc.pooled.ci\endcsname{[\ensuremath{+}2.7, \ensuremath{+}6.2]}
\expandafter\newcommand\csname num:r.task.proofwriter.t4vs8\endcsname{\ensuremath{+}1.3}
\expandafter\newcommand\csname num:r.task.proofwriter.t4vs8.ci\endcsname{[\ensuremath{-}1.2, \ensuremath{+}3.8]}
\expandafter\newcommand\csname num:r.task.proofwriter.t2vs4\endcsname{\ensuremath{-}0.9}
\expandafter\newcommand\csname num:r.task.proofwriter.t2vs4.ci\endcsname{[\ensuremath{-}3.3, \ensuremath{+}1.7]}
\expandafter\newcommand\csname num:r.task.strategyqa.n\endcsname{4}
\expandafter\newcommand\csname num:r.task.strategyqa.models\endcsname{4}
\expandafter\newcommand\csname num:r.task.strategyqa.pos\endcsname{3}
\expandafter\newcommand\csname num:r.task.strategyqa.sig\endcsname{1}
\expandafter\newcommand\csname num:r.task.strategyqa.neg\endcsname{0}
\expandafter\newcommand\csname num:r.task.strategyqa.tie\endcsname{1}
\expandafter\newcommand\csname num:r.task.strategyqa.gain.min\endcsname{\ensuremath{+}0.0}
\expandafter\newcommand\csname num:r.task.strategyqa.gain.max\endcsname{\ensuremath{+}3.8}
\expandafter\newcommand\csname num:r.task.strategyqa.auroc.min\endcsname{0.67}
\expandafter\newcommand\csname num:r.task.strategyqa.auroc.max\endcsname{0.79}
\expandafter\newcommand\csname num:r.task.strategyqa.auroc.vscontrol.pos\endcsname{4}
\expandafter\newcommand\csname num:r.task.strategyqa.auroc.vscontrol.mean\endcsname{\ensuremath{+}0.088}
\expandafter\newcommand\csname num:r.task.strategyqa.auroc.vslilave.pos\endcsname{4}
\expandafter\newcommand\csname num:r.task.strategyqa.auroc.vslilave.mean\endcsname{\ensuremath{+}0.029}
\expandafter\newcommand\csname num:r.task.strategyqa.vote.vslilave.pos\endcsname{4}
\expandafter\newcommand\csname num:r.task.strategyqa.vote.vslilave.sig\endcsname{1}
\expandafter\newcommand\csname num:r.task.strategyqa.lilave.vssc.pos\endcsname{1}
\expandafter\newcommand\csname num:r.task.strategyqa.lilave.vssc.mean\endcsname{\ensuremath{-}0.1}
\expandafter\newcommand\csname num:r.task.strategyqa.both.better\endcsname{0}
\expandafter\newcommand\csname num:r.task.strategyqa.both.mean\endcsname{\ensuremath{-}0.1}
\expandafter\newcommand\csname num:r.task.strategyqa.half.pos\endcsname{3}
\expandafter\newcommand\csname num:r.task.strategyqa.gain\endcsname{\ensuremath{+}1.5}
\expandafter\newcommand\csname num:r.task.strategyqa.gain.ci\endcsname{[\ensuremath{+}0.3, \ensuremath{+}2.6]}
\expandafter\newcommand\csname num:r.task.strategyqa.gain.k4\endcsname{\ensuremath{+}0.9}
\expandafter\newcommand\csname num:r.task.strategyqa.gain.k4.ci\endcsname{[\ensuremath{-}0.4, \ensuremath{+}2.3]}
\expandafter\newcommand\csname num:r.task.strategyqa.gain.k2\endcsname{\ensuremath{+}2.5}
\expandafter\newcommand\csname num:r.task.strategyqa.gain.k2.ci\endcsname{[\ensuremath{+}0.9, \ensuremath{+}4.2]}
\expandafter\newcommand\csname num:r.task.strategyqa.vsgreedy\endcsname{\ensuremath{+}6.6}
\expandafter\newcommand\csname num:r.task.strategyqa.vsgreedy.ci\endcsname{[\ensuremath{+}3.8, \ensuremath{+}9.2]}
\expandafter\newcommand\csname num:r.task.strategyqa.sc.vsgreedy\endcsname{\ensuremath{+}5.1}
\expandafter\newcommand\csname num:r.task.strategyqa.sc.vsgreedy.ci\endcsname{[\ensuremath{+}2.3, \ensuremath{+}7.9]}
\expandafter\newcommand\csname num:r.task.strategyqa.vscontrol\endcsname{\ensuremath{+}2.1}
\expandafter\newcommand\csname num:r.task.strategyqa.vscontrol.ci\endcsname{[\ensuremath{+}1.0, \ensuremath{+}3.1]}
\expandafter\newcommand\csname num:r.task.strategyqa.vslilave\endcsname{\ensuremath{+}1.6}
\expandafter\newcommand\csname num:r.task.strategyqa.vslilave.ci\endcsname{[\ensuremath{+}0.7, \ensuremath{+}2.6]}
\expandafter\newcommand\csname num:r.task.strategyqa.lilave.vssc.pooled\endcsname{\ensuremath{-}0.1}
\expandafter\newcommand\csname num:r.task.strategyqa.lilave.vssc.pooled.ci\endcsname{[\ensuremath{-}1.1, \ensuremath{+}0.8]}
\expandafter\newcommand\csname num:r.task.strategyqa.t4vs8\endcsname{\ensuremath{+}0.3}
\expandafter\newcommand\csname num:r.task.strategyqa.t4vs8.ci\endcsname{[\ensuremath{-}1.5, \ensuremath{+}2.1]}
\expandafter\newcommand\csname num:r.task.strategyqa.t2vs4\endcsname{\ensuremath{-}0.8}
\expandafter\newcommand\csname num:r.task.strategyqa.t2vs4.ci\endcsname{[\ensuremath{-}2.6, \ensuremath{+}1.1]}
\expandafter\newcommand\csname num:r.task.svamp.n\endcsname{4}
\expandafter\newcommand\csname num:r.task.svamp.models\endcsname{4}
\expandafter\newcommand\csname num:r.task.svamp.pos\endcsname{4}
\expandafter\newcommand\csname num:r.task.svamp.sig\endcsname{2}
\expandafter\newcommand\csname num:r.task.svamp.neg\endcsname{0}
\expandafter\newcommand\csname num:r.task.svamp.tie\endcsname{0}
\expandafter\newcommand\csname num:r.task.svamp.gain.min\endcsname{\ensuremath{+}0.3}
\expandafter\newcommand\csname num:r.task.svamp.gain.max\endcsname{\ensuremath{+}5.7}
\expandafter\newcommand\csname num:r.task.svamp.auroc.min\endcsname{0.85}
\expandafter\newcommand\csname num:r.task.svamp.auroc.max\endcsname{0.94}
\expandafter\newcommand\csname num:r.task.svamp.auroc.vscontrol.pos\endcsname{4}
\expandafter\newcommand\csname num:r.task.svamp.auroc.vscontrol.mean\endcsname{\ensuremath{+}0.078}
\expandafter\newcommand\csname num:r.task.svamp.auroc.vslilave.pos\endcsname{4}
\expandafter\newcommand\csname num:r.task.svamp.auroc.vslilave.mean\endcsname{\ensuremath{+}0.026}
\expandafter\newcommand\csname num:r.task.svamp.vote.vslilave.pos\endcsname{3}
\expandafter\newcommand\csname num:r.task.svamp.vote.vslilave.sig\endcsname{1}
\expandafter\newcommand\csname num:r.task.svamp.lilave.vssc.pos\endcsname{4}
\expandafter\newcommand\csname num:r.task.svamp.lilave.vssc.mean\endcsname{\ensuremath{+}1.9}
\expandafter\newcommand\csname num:r.task.svamp.both.better\endcsname{2}
\expandafter\newcommand\csname num:r.task.svamp.both.mean\endcsname{\ensuremath{+}0.2}
\expandafter\newcommand\csname num:r.task.svamp.half.pos\endcsname{4}
\expandafter\newcommand\csname num:r.task.svamp.gain\endcsname{\ensuremath{+}3.3}
\expandafter\newcommand\csname num:r.task.svamp.gain.ci\endcsname{[\ensuremath{+}1.9, \ensuremath{+}4.8]}
\expandafter\newcommand\csname num:r.task.svamp.gain.k4\endcsname{\ensuremath{+}4.5}
\expandafter\newcommand\csname num:r.task.svamp.gain.k4.ci\endcsname{[\ensuremath{+}2.8, \ensuremath{+}6.2]}
\expandafter\newcommand\csname num:r.task.svamp.gain.k2\endcsname{\ensuremath{+}8.4}
\expandafter\newcommand\csname num:r.task.svamp.gain.k2.ci\endcsname{[\ensuremath{+}6.3, \ensuremath{+}10.6]}
\expandafter\newcommand\csname num:r.task.svamp.vsgreedy\endcsname{\ensuremath{+}12.1}
\expandafter\newcommand\csname num:r.task.svamp.vsgreedy.ci\endcsname{[\ensuremath{+}9.8, \ensuremath{+}14.6]}
\expandafter\newcommand\csname num:r.task.svamp.sc.vsgreedy\endcsname{\ensuremath{+}8.8}
\expandafter\newcommand\csname num:r.task.svamp.sc.vsgreedy.ci\endcsname{[\ensuremath{+}6.5, \ensuremath{+}11.2]}
\expandafter\newcommand\csname num:r.task.svamp.vscontrol\endcsname{\ensuremath{+}1.8}
\expandafter\newcommand\csname num:r.task.svamp.vscontrol.ci\endcsname{[\ensuremath{+}0.7, \ensuremath{+}2.8]}
\expandafter\newcommand\csname num:r.task.svamp.vslilave\endcsname{\ensuremath{+}1.4}
\expandafter\newcommand\csname num:r.task.svamp.vslilave.ci\endcsname{[\ensuremath{+}0.3, \ensuremath{+}2.6]}
\expandafter\newcommand\csname num:r.task.svamp.lilave.vssc.pooled\endcsname{\ensuremath{+}1.9}
\expandafter\newcommand\csname num:r.task.svamp.lilave.vssc.pooled.ci\endcsname{[\ensuremath{+}0.8, \ensuremath{+}3.0]}
\expandafter\newcommand\csname num:r.task.svamp.t4vs8\endcsname{\ensuremath{+}0.0}
\expandafter\newcommand\csname num:r.task.svamp.t4vs8.ci\endcsname{[\ensuremath{-}1.8, \ensuremath{+}1.8]}
\expandafter\newcommand\csname num:r.task.svamp.t2vs4\endcsname{\ensuremath{-}2.8}
\expandafter\newcommand\csname num:r.task.svamp.t2vs4.ci\endcsname{[\ensuremath{-}4.8, \ensuremath{-}0.9]}
\expandafter\newcommand\csname num:c.gsm8k.q05.greedy\endcsname{0.346}
\expandafter\newcommand\csname num:c.gsm8k.q05.sc\endcsname{0.426}
\expandafter\newcommand\csname num:c.gsm8k.q05.trace\endcsname{0.478}
\expandafter\newcommand\csname num:c.gsm8k.q05.oracle\endcsname{0.642}
\expandafter\newcommand\csname num:c.gsm8k.q05.control\endcsname{0.442}
\expandafter\newcommand\csname num:c.gsm8k.q05.lilave\endcsname{0.474}
\expandafter\newcommand\csname num:c.gsm8k.q05.auroc\endcsname{0.875}
\expandafter\newcommand\csname num:c.gsm8k.q05.auroc.control\endcsname{0.821}
\expandafter\newcommand\csname num:c.gsm8k.q05.auroc.lilave\endcsname{0.830}
\expandafter\newcommand\csname num:c.gsm8k.q05.half.sc\endcsname{0.679}
\expandafter\newcommand\csname num:c.gsm8k.q05.half.trace\endcsname{0.768}
\expandafter\newcommand\csname num:c.gsm8k.q05.gain\endcsname{\ensuremath{+}5.2}
\expandafter\newcommand\csname num:c.gsm8k.q05.gain.ci\endcsname{[\ensuremath{+}2.6, \ensuremath{+}8.0]}
\expandafter\newcommand\csname num:c.gsm8k.q05.n.train\endcsname{400}
\expandafter\newcommand\csname num:c.gsm8k.q05.n.test\endcsname{500}
\expandafter\newcommand\csname num:c.gsm8k.q15.greedy\endcsname{0.556}
\expandafter\newcommand\csname num:c.gsm8k.q15.sc\endcsname{0.656}
\expandafter\newcommand\csname num:c.gsm8k.q15.trace\endcsname{0.718}
\expandafter\newcommand\csname num:c.gsm8k.q15.oracle\endcsname{0.856}
\expandafter\newcommand\csname num:c.gsm8k.q15.control\endcsname{0.676}
\expandafter\newcommand\csname num:c.gsm8k.q15.lilave\endcsname{0.712}
\expandafter\newcommand\csname num:c.gsm8k.q15.auroc\endcsname{0.902}
\expandafter\newcommand\csname num:c.gsm8k.q15.auroc.control\endcsname{0.822}
\expandafter\newcommand\csname num:c.gsm8k.q15.auroc.lilave\endcsname{0.862}
\expandafter\newcommand\csname num:c.gsm8k.q15.half.sc\endcsname{0.914}
\expandafter\newcommand\csname num:c.gsm8k.q15.half.trace\endcsname{0.976}
\expandafter\newcommand\csname num:c.gsm8k.q15.gain\endcsname{\ensuremath{+}6.2}
\expandafter\newcommand\csname num:c.gsm8k.q15.gain.ci\endcsname{[\ensuremath{+}3.4, \ensuremath{+}8.8]}
\expandafter\newcommand\csname num:c.gsm8k.q15.n.train\endcsname{400}
\expandafter\newcommand\csname num:c.gsm8k.q15.n.test\endcsname{500}
\expandafter\newcommand\csname num:c.gsm8k.smol.greedy\endcsname{0.360}
\expandafter\newcommand\csname num:c.gsm8k.smol.sc\endcsname{0.490}
\expandafter\newcommand\csname num:c.gsm8k.smol.trace\endcsname{0.548}
\expandafter\newcommand\csname num:c.gsm8k.smol.oracle\endcsname{0.718}
\expandafter\newcommand\csname num:c.gsm8k.smol.control\endcsname{0.502}
\expandafter\newcommand\csname num:c.gsm8k.smol.lilave\endcsname{0.538}
\expandafter\newcommand\csname num:c.gsm8k.smol.auroc\endcsname{0.868}
\expandafter\newcommand\csname num:c.gsm8k.smol.auroc.control\endcsname{0.802}
\expandafter\newcommand\csname num:c.gsm8k.smol.auroc.lilave\endcsname{0.822}
\expandafter\newcommand\csname num:c.gsm8k.smol.half.sc\endcsname{0.754}
\expandafter\newcommand\csname num:c.gsm8k.smol.half.trace\endcsname{0.836}
\expandafter\newcommand\csname num:c.gsm8k.smol.gain\endcsname{\ensuremath{+}5.8}
\expandafter\newcommand\csname num:c.gsm8k.smol.gain.ci\endcsname{[\ensuremath{+}3.2, \ensuremath{+}8.6]}
\expandafter\newcommand\csname num:c.gsm8k.smol.n.train\endcsname{400}
\expandafter\newcommand\csname num:c.gsm8k.smol.n.test\endcsname{500}
\expandafter\newcommand\csname num:c.gsm8k.q3.greedy\endcsname{0.700}
\expandafter\newcommand\csname num:c.gsm8k.q3.sc\endcsname{0.773}
\expandafter\newcommand\csname num:c.gsm8k.q3.trace\endcsname{0.848}
\expandafter\newcommand\csname num:c.gsm8k.q3.oracle\endcsname{0.910}
\expandafter\newcommand\csname num:c.gsm8k.q3.control\endcsname{0.813}
\expandafter\newcommand\csname num:c.gsm8k.q3.lilave\endcsname{0.843}
\expandafter\newcommand\csname num:c.gsm8k.q3.auroc\endcsname{0.936}
\expandafter\newcommand\csname num:c.gsm8k.q3.auroc.control\endcsname{0.881}
\expandafter\newcommand\csname num:c.gsm8k.q3.auroc.lilave\endcsname{0.903}
\expandafter\newcommand\csname num:c.gsm8k.q3.half.sc\endcsname{0.974}
\expandafter\newcommand\csname num:c.gsm8k.q3.half.trace\endcsname{0.985}
\expandafter\newcommand\csname num:c.gsm8k.q3.gain\endcsname{\ensuremath{+}7.5}
\expandafter\newcommand\csname num:c.gsm8k.q3.gain.ci\endcsname{[\ensuremath{+}4.3, \ensuremath{+}10.5]}
\expandafter\newcommand\csname num:c.gsm8k.q3.n.train\endcsname{300}
\expandafter\newcommand\csname num:c.gsm8k.q3.n.test\endcsname{400}
\expandafter\newcommand\csname num:c.svamp.q05.greedy\endcsname{0.583}
\expandafter\newcommand\csname num:c.svamp.q05.sc\endcsname{0.693}
\expandafter\newcommand\csname num:c.svamp.q05.trace\endcsname{0.720}
\expandafter\newcommand\csname num:c.svamp.q05.oracle\endcsname{0.873}
\expandafter\newcommand\csname num:c.svamp.q05.control\endcsname{0.697}
\expandafter\newcommand\csname num:c.svamp.q05.lilave\endcsname{0.703}
\expandafter\newcommand\csname num:c.svamp.q05.auroc\endcsname{0.855}
\expandafter\newcommand\csname num:c.svamp.q05.auroc.control\endcsname{0.786}
\expandafter\newcommand\csname num:c.svamp.q05.auroc.lilave\endcsname{0.830}
\expandafter\newcommand\csname num:c.svamp.q05.half.sc\endcsname{0.870}
\expandafter\newcommand\csname num:c.svamp.q05.half.trace\endcsname{0.933}
\expandafter\newcommand\csname num:c.svamp.q05.gain\endcsname{\ensuremath{+}2.7}
\expandafter\newcommand\csname num:c.svamp.q05.gain.ci\endcsname{[\ensuremath{-}0.7, \ensuremath{+}6.0]}
\expandafter\newcommand\csname num:c.svamp.q05.n.train\endcsname{300}
\expandafter\newcommand\csname num:c.svamp.q05.n.test\endcsname{300}
\expandafter\newcommand\csname num:c.svamp.q15.greedy\endcsname{0.773}
\expandafter\newcommand\csname num:c.svamp.q15.sc\endcsname{0.867}
\expandafter\newcommand\csname num:c.svamp.q15.trace\endcsname{0.870}
\expandafter\newcommand\csname num:c.svamp.q15.oracle\endcsname{0.943}
\expandafter\newcommand\csname num:c.svamp.q15.control\endcsname{0.853}
\expandafter\newcommand\csname num:c.svamp.q15.lilave\endcsname{0.877}
\expandafter\newcommand\csname num:c.svamp.q15.auroc\endcsname{0.895}
\expandafter\newcommand\csname num:c.svamp.q15.auroc.control\endcsname{0.827}
\expandafter\newcommand\csname num:c.svamp.q15.auroc.lilave\endcsname{0.889}
\expandafter\newcommand\csname num:c.svamp.q15.half.sc\endcsname{0.982}
\expandafter\newcommand\csname num:c.svamp.q15.half.trace\endcsname{0.993}
\expandafter\newcommand\csname num:c.svamp.q15.gain\endcsname{\ensuremath{+}0.3}
\expandafter\newcommand\csname num:c.svamp.q15.gain.ci\endcsname{[\ensuremath{-}2.0, \ensuremath{+}2.7]}
\expandafter\newcommand\csname num:c.svamp.q15.n.train\endcsname{300}
\expandafter\newcommand\csname num:c.svamp.q15.n.test\endcsname{300}
\expandafter\newcommand\csname num:c.svamp.smol.greedy\endcsname{0.513}
\expandafter\newcommand\csname num:c.svamp.smol.sc\endcsname{0.627}
\expandafter\newcommand\csname num:c.svamp.smol.trace\endcsname{0.683}
\expandafter\newcommand\csname num:c.svamp.smol.oracle\endcsname{0.840}
\expandafter\newcommand\csname num:c.svamp.smol.control\endcsname{0.677}
\expandafter\newcommand\csname num:c.svamp.smol.lilave\endcsname{0.667}
\expandafter\newcommand\csname num:c.svamp.smol.auroc\endcsname{0.857}
\expandafter\newcommand\csname num:c.svamp.smol.auroc.control\endcsname{0.767}
\expandafter\newcommand\csname num:c.svamp.smol.auroc.lilave\endcsname{0.804}
\expandafter\newcommand\csname num:c.svamp.smol.half.sc\endcsname{0.848}
\expandafter\newcommand\csname num:c.svamp.smol.half.trace\endcsname{0.933}
\expandafter\newcommand\csname num:c.svamp.smol.gain\endcsname{\ensuremath{+}5.7}
\expandafter\newcommand\csname num:c.svamp.smol.gain.ci\endcsname{[\ensuremath{+}2.3, \ensuremath{+}9.0]}
\expandafter\newcommand\csname num:c.svamp.smol.n.train\endcsname{300}
\expandafter\newcommand\csname num:c.svamp.smol.n.test\endcsname{300}
\expandafter\newcommand\csname num:c.svamp.q3.greedy\endcsname{0.860}
\expandafter\newcommand\csname num:c.svamp.q3.sc\endcsname{0.893}
\expandafter\newcommand\csname num:c.svamp.q3.trace\endcsname{0.940}
\expandafter\newcommand\csname num:c.svamp.q3.oracle\endcsname{0.960}
\expandafter\newcommand\csname num:c.svamp.q3.control\endcsname{0.917}
\expandafter\newcommand\csname num:c.svamp.q3.lilave\endcsname{0.910}
\expandafter\newcommand\csname num:c.svamp.q3.auroc\endcsname{0.938}
\expandafter\newcommand\csname num:c.svamp.q3.auroc.control\endcsname{0.852}
\expandafter\newcommand\csname num:c.svamp.q3.auroc.lilave\endcsname{0.917}
\expandafter\newcommand\csname num:c.svamp.q3.half.sc\endcsname{0.989}
\expandafter\newcommand\csname num:c.svamp.q3.half.trace\endcsname{1.000}
\expandafter\newcommand\csname num:c.svamp.q3.gain\endcsname{\ensuremath{+}4.7}
\expandafter\newcommand\csname num:c.svamp.q3.gain.ci\endcsname{[\ensuremath{+}2.3, \ensuremath{+}7.3]}
\expandafter\newcommand\csname num:c.svamp.q3.n.train\endcsname{300}
\expandafter\newcommand\csname num:c.svamp.q3.n.test\endcsname{300}
\expandafter\newcommand\csname num:c.math.q05.greedy\endcsname{0.255}
\expandafter\newcommand\csname num:c.math.q05.sc\endcsname{0.305}
\expandafter\newcommand\csname num:c.math.q05.trace\endcsname{0.328}
\expandafter\newcommand\csname num:c.math.q05.oracle\endcsname{0.475}
\expandafter\newcommand\csname num:c.math.q05.control\endcsname{0.318}
\expandafter\newcommand\csname num:c.math.q05.lilave\endcsname{0.318}
\expandafter\newcommand\csname num:c.math.q05.auroc\endcsname{0.888}
\expandafter\newcommand\csname num:c.math.q05.auroc.control\endcsname{0.845}
\expandafter\newcommand\csname num:c.math.q05.auroc.lilave\endcsname{0.863}
\expandafter\newcommand\csname num:c.math.q05.half.sc\endcsname{0.530}
\expandafter\newcommand\csname num:c.math.q05.half.trace\endcsname{0.585}
\expandafter\newcommand\csname num:c.math.q05.gain\endcsname{\ensuremath{+}2.3}
\expandafter\newcommand\csname num:c.math.q05.gain.ci\endcsname{[\ensuremath{+}0.5, \ensuremath{+}4.3]}
\expandafter\newcommand\csname num:c.math.q05.n.train\endcsname{300}
\expandafter\newcommand\csname num:c.math.q05.n.test\endcsname{400}
\expandafter\newcommand\csname num:c.math.q15.greedy\endcsname{0.390}
\expandafter\newcommand\csname num:c.math.q15.sc\endcsname{0.483}
\expandafter\newcommand\csname num:c.math.q15.trace\endcsname{0.493}
\expandafter\newcommand\csname num:c.math.q15.oracle\endcsname{0.630}
\expandafter\newcommand\csname num:c.math.q15.control\endcsname{0.470}
\expandafter\newcommand\csname num:c.math.q15.lilave\endcsname{0.490}
\expandafter\newcommand\csname num:c.math.q15.auroc\endcsname{0.910}
\expandafter\newcommand\csname num:c.math.q15.auroc.control\endcsname{0.832}
\expandafter\newcommand\csname num:c.math.q15.auroc.lilave\endcsname{0.883}
\expandafter\newcommand\csname num:c.math.q15.half.sc\endcsname{0.776}
\expandafter\newcommand\csname num:c.math.q15.half.trace\endcsname{0.835}
\expandafter\newcommand\csname num:c.math.q15.gain\endcsname{\ensuremath{+}1.0}
\expandafter\newcommand\csname num:c.math.q15.gain.ci\endcsname{[\ensuremath{-}1.5, \ensuremath{+}3.5]}
\expandafter\newcommand\csname num:c.math.q15.n.train\endcsname{300}
\expandafter\newcommand\csname num:c.math.q15.n.test\endcsname{400}
\expandafter\newcommand\csname num:c.math.q3.greedy\endcsname{0.543}
\expandafter\newcommand\csname num:c.math.q3.sc\endcsname{0.645}
\expandafter\newcommand\csname num:c.math.q3.trace\endcsname{0.650}
\expandafter\newcommand\csname num:c.math.q3.oracle\endcsname{0.738}
\expandafter\newcommand\csname num:c.math.q3.control\endcsname{0.635}
\expandafter\newcommand\csname num:c.math.q3.lilave\endcsname{0.648}
\expandafter\newcommand\csname num:c.math.q3.auroc\endcsname{0.932}
\expandafter\newcommand\csname num:c.math.q3.auroc.control\endcsname{0.895}
\expandafter\newcommand\csname num:c.math.q3.auroc.lilave\endcsname{0.913}
\expandafter\newcommand\csname num:c.math.q3.half.sc\endcsname{0.898}
\expandafter\newcommand\csname num:c.math.q3.half.trace\endcsname{0.955}
\expandafter\newcommand\csname num:c.math.q3.gain\endcsname{\ensuremath{+}0.5}
\expandafter\newcommand\csname num:c.math.q3.gain.ci\endcsname{[\ensuremath{-}1.5, \ensuremath{+}2.5]}
\expandafter\newcommand\csname num:c.math.q3.n.train\endcsname{300}
\expandafter\newcommand\csname num:c.math.q3.n.test\endcsname{400}
\expandafter\newcommand\csname num:c.proofwriter.q05.greedy\endcsname{0.278}
\expandafter\newcommand\csname num:c.proofwriter.q05.sc\endcsname{0.470}
\expandafter\newcommand\csname num:c.proofwriter.q05.trace\endcsname{0.495}
\expandafter\newcommand\csname num:c.proofwriter.q05.oracle\endcsname{0.843}
\expandafter\newcommand\csname num:c.proofwriter.q05.control\endcsname{0.495}
\expandafter\newcommand\csname num:c.proofwriter.q05.lilave\endcsname{0.503}
\expandafter\newcommand\csname num:c.proofwriter.q05.auroc\endcsname{0.813}
\expandafter\newcommand\csname num:c.proofwriter.q05.auroc.control\endcsname{0.643}
\expandafter\newcommand\csname num:c.proofwriter.q05.auroc.lilave\endcsname{0.786}
\expandafter\newcommand\csname num:c.proofwriter.q05.half.sc\endcsname{0.545}
\expandafter\newcommand\csname num:c.proofwriter.q05.half.trace\endcsname{0.570}
\expandafter\newcommand\csname num:c.proofwriter.q05.gain\endcsname{\ensuremath{+}2.5}
\expandafter\newcommand\csname num:c.proofwriter.q05.gain.ci\endcsname{[\ensuremath{-}0.8, \ensuremath{+}6.0]}
\expandafter\newcommand\csname num:c.proofwriter.q05.n.train\endcsname{300}
\expandafter\newcommand\csname num:c.proofwriter.q05.n.test\endcsname{400}
\expandafter\newcommand\csname num:c.proofwriter.q15.greedy\endcsname{0.410}
\expandafter\newcommand\csname num:c.proofwriter.q15.sc\endcsname{0.488}
\expandafter\newcommand\csname num:c.proofwriter.q15.trace\endcsname{0.560}
\expandafter\newcommand\csname num:c.proofwriter.q15.oracle\endcsname{0.918}
\expandafter\newcommand\csname num:c.proofwriter.q15.control\endcsname{0.505}
\expandafter\newcommand\csname num:c.proofwriter.q15.lilave\endcsname{0.550}
\expandafter\newcommand\csname num:c.proofwriter.q15.auroc\endcsname{0.747}
\expandafter\newcommand\csname num:c.proofwriter.q15.auroc.control\endcsname{0.603}
\expandafter\newcommand\csname num:c.proofwriter.q15.auroc.lilave\endcsname{0.707}
\expandafter\newcommand\csname num:c.proofwriter.q15.half.sc\endcsname{0.556}
\expandafter\newcommand\csname num:c.proofwriter.q15.half.trace\endcsname{0.670}
\expandafter\newcommand\csname num:c.proofwriter.q15.gain\endcsname{\ensuremath{+}7.3}
\expandafter\newcommand\csname num:c.proofwriter.q15.gain.ci\endcsname{[\ensuremath{+}4.0, \ensuremath{+}10.5]}
\expandafter\newcommand\csname num:c.proofwriter.q15.n.train\endcsname{300}
\expandafter\newcommand\csname num:c.proofwriter.q15.n.test\endcsname{400}
\expandafter\newcommand\csname num:c.proofwriter.q3.greedy\endcsname{0.563}
\expandafter\newcommand\csname num:c.proofwriter.q3.sc\endcsname{0.710}
\expandafter\newcommand\csname num:c.proofwriter.q3.trace\endcsname{0.798}
\expandafter\newcommand\csname num:c.proofwriter.q3.oracle\endcsname{0.960}
\expandafter\newcommand\csname num:c.proofwriter.q3.control\endcsname{0.718}
\expandafter\newcommand\csname num:c.proofwriter.q3.lilave\endcsname{0.745}
\expandafter\newcommand\csname num:c.proofwriter.q3.auroc\endcsname{0.875}
\expandafter\newcommand\csname num:c.proofwriter.q3.auroc.control\endcsname{0.742}
\expandafter\newcommand\csname num:c.proofwriter.q3.auroc.lilave\endcsname{0.838}
\expandafter\newcommand\csname num:c.proofwriter.q3.half.sc\endcsname{0.845}
\expandafter\newcommand\csname num:c.proofwriter.q3.half.trace\endcsname{0.935}
\expandafter\newcommand\csname num:c.proofwriter.q3.gain\endcsname{\ensuremath{+}8.8}
\expandafter\newcommand\csname num:c.proofwriter.q3.gain.ci\endcsname{[\ensuremath{+}5.8, \ensuremath{+}12.3]}
\expandafter\newcommand\csname num:c.proofwriter.q3.n.train\endcsname{300}
\expandafter\newcommand\csname num:c.proofwriter.q3.n.test\endcsname{400}
\expandafter\newcommand\csname num:c.deduction.q05.greedy\endcsname{0.188}
\expandafter\newcommand\csname num:c.deduction.q05.sc\endcsname{0.245}
\expandafter\newcommand\csname num:c.deduction.q05.trace\endcsname{0.240}
\expandafter\newcommand\csname num:c.deduction.q05.oracle\endcsname{0.660}
\expandafter\newcommand\csname num:c.deduction.q05.control\endcsname{0.240}
\expandafter\newcommand\csname num:c.deduction.q05.lilave\endcsname{0.250}
\expandafter\newcommand\csname num:c.deduction.q05.auroc\endcsname{0.690}
\expandafter\newcommand\csname num:c.deduction.q05.auroc.control\endcsname{0.611}
\expandafter\newcommand\csname num:c.deduction.q05.auroc.lilave\endcsname{0.683}
\expandafter\newcommand\csname num:c.deduction.q05.half.sc\endcsname{0.265}
\expandafter\newcommand\csname num:c.deduction.q05.half.trace\endcsname{0.290}
\expandafter\newcommand\csname num:c.deduction.q05.gain\endcsname{\ensuremath{-}0.5}
\expandafter\newcommand\csname num:c.deduction.q05.gain.ci\endcsname{[\ensuremath{-}2.8, \ensuremath{+}1.8]}
\expandafter\newcommand\csname num:c.deduction.q05.n.train\endcsname{300}
\expandafter\newcommand\csname num:c.deduction.q05.n.test\endcsname{400}
\expandafter\newcommand\csname num:c.deduction.q15.greedy\endcsname{0.355}
\expandafter\newcommand\csname num:c.deduction.q15.sc\endcsname{0.363}
\expandafter\newcommand\csname num:c.deduction.q15.trace\endcsname{0.380}
\expandafter\newcommand\csname num:c.deduction.q15.oracle\endcsname{0.840}
\expandafter\newcommand\csname num:c.deduction.q15.control\endcsname{0.365}
\expandafter\newcommand\csname num:c.deduction.q15.lilave\endcsname{0.370}
\expandafter\newcommand\csname num:c.deduction.q15.auroc\endcsname{0.665}
\expandafter\newcommand\csname num:c.deduction.q15.auroc.control\endcsname{0.600}
\expandafter\newcommand\csname num:c.deduction.q15.auroc.lilave\endcsname{0.652}
\expandafter\newcommand\csname num:c.deduction.q15.half.sc\endcsname{0.423}
\expandafter\newcommand\csname num:c.deduction.q15.half.trace\endcsname{0.470}
\expandafter\newcommand\csname num:c.deduction.q15.gain\endcsname{\ensuremath{+}1.8}
\expandafter\newcommand\csname num:c.deduction.q15.gain.ci\endcsname{[\ensuremath{-}0.5, \ensuremath{+}4.3]}
\expandafter\newcommand\csname num:c.deduction.q15.n.train\endcsname{300}
\expandafter\newcommand\csname num:c.deduction.q15.n.test\endcsname{400}
\expandafter\newcommand\csname num:c.strategyqa.q05.greedy\endcsname{0.425}
\expandafter\newcommand\csname num:c.strategyqa.q05.sc\endcsname{0.535}
\expandafter\newcommand\csname num:c.strategyqa.q05.trace\endcsname{0.548}
\expandafter\newcommand\csname num:c.strategyqa.q05.oracle\endcsname{0.943}
\expandafter\newcommand\csname num:c.strategyqa.q05.control\endcsname{0.513}
\expandafter\newcommand\csname num:c.strategyqa.q05.lilave\endcsname{0.535}
\expandafter\newcommand\csname num:c.strategyqa.q05.auroc\endcsname{0.714}
\expandafter\newcommand\csname num:c.strategyqa.q05.auroc.control\endcsname{0.604}
\expandafter\newcommand\csname num:c.strategyqa.q05.auroc.lilave\endcsname{0.683}
\expandafter\newcommand\csname num:c.strategyqa.q05.half.sc\endcsname{0.561}
\expandafter\newcommand\csname num:c.strategyqa.q05.half.trace\endcsname{0.570}
\expandafter\newcommand\csname num:c.strategyqa.q05.gain\endcsname{\ensuremath{+}1.3}
\expandafter\newcommand\csname num:c.strategyqa.q05.gain.ci\endcsname{[\ensuremath{-}1.0, \ensuremath{+}3.8]}
\expandafter\newcommand\csname num:c.strategyqa.q05.n.train\endcsname{300}
\expandafter\newcommand\csname num:c.strategyqa.q05.n.test\endcsname{400}
\expandafter\newcommand\csname num:c.strategyqa.q15.greedy\endcsname{0.545}
\expandafter\newcommand\csname num:c.strategyqa.q15.sc\endcsname{0.585}
\expandafter\newcommand\csname num:c.strategyqa.q15.trace\endcsname{0.595}
\expandafter\newcommand\csname num:c.strategyqa.q15.oracle\endcsname{0.943}
\expandafter\newcommand\csname num:c.strategyqa.q15.control\endcsname{0.588}
\expandafter\newcommand\csname num:c.strategyqa.q15.lilave\endcsname{0.583}
\expandafter\newcommand\csname num:c.strategyqa.q15.auroc\endcsname{0.703}
\expandafter\newcommand\csname num:c.strategyqa.q15.auroc.control\endcsname{0.616}
\expandafter\newcommand\csname num:c.strategyqa.q15.auroc.lilave\endcsname{0.661}
\expandafter\newcommand\csname num:c.strategyqa.q15.half.sc\endcsname{0.629}
\expandafter\newcommand\csname num:c.strategyqa.q15.half.trace\endcsname{0.625}
\expandafter\newcommand\csname num:c.strategyqa.q15.gain\endcsname{\ensuremath{+}1.0}
\expandafter\newcommand\csname num:c.strategyqa.q15.gain.ci\endcsname{[\ensuremath{-}1.0, \ensuremath{+}3.0]}
\expandafter\newcommand\csname num:c.strategyqa.q15.n.train\endcsname{300}
\expandafter\newcommand\csname num:c.strategyqa.q15.n.test\endcsname{400}
\expandafter\newcommand\csname num:c.strategyqa.smol.greedy\endcsname{0.593}
\expandafter\newcommand\csname num:c.strategyqa.smol.sc\endcsname{0.625}
\expandafter\newcommand\csname num:c.strategyqa.smol.trace\endcsname{0.625}
\expandafter\newcommand\csname num:c.strategyqa.smol.oracle\endcsname{0.950}
\expandafter\newcommand\csname num:c.strategyqa.smol.control\endcsname{0.615}
\expandafter\newcommand\csname num:c.strategyqa.smol.lilave\endcsname{0.613}
\expandafter\newcommand\csname num:c.strategyqa.smol.auroc\endcsname{0.668}
\expandafter\newcommand\csname num:c.strategyqa.smol.auroc.control\endcsname{0.625}
\expandafter\newcommand\csname num:c.strategyqa.smol.auroc.lilave\endcsname{0.637}
\expandafter\newcommand\csname num:c.strategyqa.smol.half.sc\endcsname{0.688}
\expandafter\newcommand\csname num:c.strategyqa.smol.half.trace\endcsname{0.740}
\expandafter\newcommand\csname num:c.strategyqa.smol.gain\endcsname{\ensuremath{+}0.0}
\expandafter\newcommand\csname num:c.strategyqa.smol.gain.ci\endcsname{[\ensuremath{-}2.5, \ensuremath{+}2.5]}
\expandafter\newcommand\csname num:c.strategyqa.smol.n.train\endcsname{300}
\expandafter\newcommand\csname num:c.strategyqa.smol.n.test\endcsname{400}
\expandafter\newcommand\csname num:c.strategyqa.q3.greedy\endcsname{0.570}
\expandafter\newcommand\csname num:c.strategyqa.q3.sc\endcsname{0.590}
\expandafter\newcommand\csname num:c.strategyqa.q3.trace\endcsname{0.628}
\expandafter\newcommand\csname num:c.strategyqa.q3.oracle\endcsname{0.818}
\expandafter\newcommand\csname num:c.strategyqa.q3.control\endcsname{0.598}
\expandafter\newcommand\csname num:c.strategyqa.q3.lilave\endcsname{0.600}
\expandafter\newcommand\csname num:c.strategyqa.q3.auroc\endcsname{0.788}
\expandafter\newcommand\csname num:c.strategyqa.q3.auroc.control\endcsname{0.675}
\expandafter\newcommand\csname num:c.strategyqa.q3.auroc.lilave\endcsname{0.776}
\expandafter\newcommand\csname num:c.strategyqa.q3.half.sc\endcsname{0.715}
\expandafter\newcommand\csname num:c.strategyqa.q3.half.trace\endcsname{0.800}
\expandafter\newcommand\csname num:c.strategyqa.q3.gain\endcsname{\ensuremath{+}3.8}
\expandafter\newcommand\csname num:c.strategyqa.q3.gain.ci\endcsname{[\ensuremath{+}2.0, \ensuremath{+}5.8]}
\expandafter\newcommand\csname num:c.strategyqa.q3.n.train\endcsname{300}
\expandafter\newcommand\csname num:c.strategyqa.q3.n.test\endcsname{400}
\expandafter\newcommand\csname num:c.arc.q05.greedy\endcsname{0.265}
\expandafter\newcommand\csname num:c.arc.q05.sc\endcsname{0.358}
\expandafter\newcommand\csname num:c.arc.q05.trace\endcsname{0.378}
\expandafter\newcommand\csname num:c.arc.q05.oracle\endcsname{0.730}
\expandafter\newcommand\csname num:c.arc.q05.control\endcsname{0.368}
\expandafter\newcommand\csname num:c.arc.q05.lilave\endcsname{0.360}
\expandafter\newcommand\csname num:c.arc.q05.auroc\endcsname{0.725}
\expandafter\newcommand\csname num:c.arc.q05.auroc.control\endcsname{0.630}
\expandafter\newcommand\csname num:c.arc.q05.auroc.lilave\endcsname{0.714}
\expandafter\newcommand\csname num:c.arc.q05.half.sc\endcsname{0.413}
\expandafter\newcommand\csname num:c.arc.q05.half.trace\endcsname{0.450}
\expandafter\newcommand\csname num:c.arc.q05.gain\endcsname{\ensuremath{+}2.0}
\expandafter\newcommand\csname num:c.arc.q05.gain.ci\endcsname{[\ensuremath{-}0.3, \ensuremath{+}4.3]}
\expandafter\newcommand\csname num:c.arc.q05.n.train\endcsname{300}
\expandafter\newcommand\csname num:c.arc.q05.n.test\endcsname{400}
\expandafter\newcommand\csname num:c.arc.q15.greedy\endcsname{0.610}
\expandafter\newcommand\csname num:c.arc.q15.sc\endcsname{0.713}
\expandafter\newcommand\csname num:c.arc.q15.trace\endcsname{0.723}
\expandafter\newcommand\csname num:c.arc.q15.oracle\endcsname{0.895}
\expandafter\newcommand\csname num:c.arc.q15.control\endcsname{0.708}
\expandafter\newcommand\csname num:c.arc.q15.lilave\endcsname{0.710}
\expandafter\newcommand\csname num:c.arc.q15.auroc\endcsname{0.783}
\expandafter\newcommand\csname num:c.arc.q15.auroc.control\endcsname{0.723}
\expandafter\newcommand\csname num:c.arc.q15.auroc.lilave\endcsname{0.781}
\expandafter\newcommand\csname num:c.arc.q15.half.sc\endcsname{0.849}
\expandafter\newcommand\csname num:c.arc.q15.half.trace\endcsname{0.875}
\expandafter\newcommand\csname num:c.arc.q15.gain\endcsname{\ensuremath{+}1.0}
\expandafter\newcommand\csname num:c.arc.q15.gain.ci\endcsname{[\ensuremath{-}0.8, \ensuremath{+}3.0]}
\expandafter\newcommand\csname num:c.arc.q15.n.train\endcsname{300}
\expandafter\newcommand\csname num:c.arc.q15.n.test\endcsname{400}
\expandafter\newcommand\csname num:c.arc.smol.greedy\endcsname{0.380}
\expandafter\newcommand\csname num:c.arc.smol.sc\endcsname{0.458}
\expandafter\newcommand\csname num:c.arc.smol.trace\endcsname{0.500}
\expandafter\newcommand\csname num:c.arc.smol.oracle\endcsname{0.815}
\expandafter\newcommand\csname num:c.arc.smol.control\endcsname{0.475}
\expandafter\newcommand\csname num:c.arc.smol.lilave\endcsname{0.490}
\expandafter\newcommand\csname num:c.arc.smol.auroc\endcsname{0.751}
\expandafter\newcommand\csname num:c.arc.smol.auroc.control\endcsname{0.625}
\expandafter\newcommand\csname num:c.arc.smol.auroc.lilave\endcsname{0.712}
\expandafter\newcommand\csname num:c.arc.smol.half.sc\endcsname{0.581}
\expandafter\newcommand\csname num:c.arc.smol.half.trace\endcsname{0.665}
\expandafter\newcommand\csname num:c.arc.smol.gain\endcsname{\ensuremath{+}4.3}
\expandafter\newcommand\csname num:c.arc.smol.gain.ci\endcsname{[\ensuremath{+}1.3, \ensuremath{+}7.5]}
\expandafter\newcommand\csname num:c.arc.smol.n.train\endcsname{300}
\expandafter\newcommand\csname num:c.arc.smol.n.test\endcsname{400}
\expandafter\newcommand\csname num:r.n.train.min\endcsname{300}
\expandafter\newcommand\csname num:r.n.train.max\endcsname{400}
\expandafter\newcommand\csname num:r.n.test.min\endcsname{300}
\expandafter\newcommand\csname num:r.n.test.max\endcsname{500}
\expandafter\newcommand\csname num:r.seeds.n\endcsname{4}
\expandafter\newcommand\csname num:r.seeds.cells\endcsname{2}
\expandafter\newcommand\csname num:r.seeds.gain.min\endcsname{\ensuremath{+}4.0}
\expandafter\newcommand\csname num:r.seeds.gain.max\endcsname{\ensuremath{+}6.5}
\expandafter\newcommand\csname num:r.seeds.sig\endcsname{4}
\expandafter\newcommand\csname num:r.seeds.n.train\endcsname{300}
\expandafter\newcommand\csname num:r.seeds.n.test\endcsname{400}
\expandafter\newcommand\csname num:p26.q05.labels50\endcsname{0.452}
\expandafter\newcommand\csname num:p26.q05.labels100\endcsname{0.462}
\expandafter\newcommand\csname num:p26.q05.labels200\endcsname{0.468}
\expandafter\newcommand\csname num:p26.q05.best\endcsname{0.466}
\expandafter\newcommand\csname num:p26.q05.last\endcsname{0.458}
\expandafter\newcommand\csname num:p26.q05.trace\endcsname{0.478}
\expandafter\newcommand\csname num:p26.q05.auroc.best\endcsname{0.872}
\expandafter\newcommand\csname num:p26.q05.auroc.trace\endcsname{0.875}
\expandafter\newcommand\csname num:p26.q05.half.control\endcsname{0.748}
\expandafter\newcommand\csname num:p26.q15.labels50\endcsname{0.720}
\expandafter\newcommand\csname num:p26.q15.labels100\endcsname{0.718}
\expandafter\newcommand\csname num:p26.q15.labels200\endcsname{0.712}
\expandafter\newcommand\csname num:p26.q15.best\endcsname{0.718}
\expandafter\newcommand\csname num:p26.q15.last\endcsname{0.708}
\expandafter\newcommand\csname num:p26.q15.trace\endcsname{0.718}
\expandafter\newcommand\csname num:p26.q15.auroc.best\endcsname{0.899}
\expandafter\newcommand\csname num:p26.q15.auroc.trace\endcsname{0.902}
\expandafter\newcommand\csname num:p26.q15.half.control\endcsname{0.948}
\expandafter\newcommand\csname num:p26.smol.labels50\endcsname{0.518}
\expandafter\newcommand\csname num:p26.smol.labels100\endcsname{0.526}
\expandafter\newcommand\csname num:p26.smol.labels200\endcsname{0.540}
\expandafter\newcommand\csname num:p26.smol.best\endcsname{0.544}
\expandafter\newcommand\csname num:p26.smol.last\endcsname{0.536}
\expandafter\newcommand\csname num:p26.smol.trace\endcsname{0.548}
\expandafter\newcommand\csname num:p26.smol.auroc.best\endcsname{0.864}
\expandafter\newcommand\csname num:p26.smol.auroc.trace\endcsname{0.868}
\expandafter\newcommand\csname num:p26.smol.half.control\endcsname{0.792}
\expandafter\newcommand\csname num:p26.trace.vs.best.min\endcsname{\ensuremath{+}0.0}
\expandafter\newcommand\csname num:p26.trace.vs.best.max\endcsname{\ensuremath{+}1.2}
\expandafter\newcommand\csname num:p26.auroc.vs.best.min\endcsname{\ensuremath{+}0.002}
\expandafter\newcommand\csname num:p26.auroc.vs.best.max\endcsname{\ensuremath{+}0.004}
\expandafter\newcommand\csname num:p26.jury3.trace\endcsname{0.720}
\expandafter\newcommand\csname num:p26.jury3.best\endcsname{0.718}
\expandafter\newcommand\csname num:p26.jury3.k2\endcsname{0.626}
\expandafter\newcommand\csname num:p26.jury3.best.k2\endcsname{0.594}
\expandafter\newcommand\csname num:p26.jury3.k4\endcsname{0.672}
\expandafter\newcommand\csname num:p26.jury3.best.k4\endcsname{0.658}
\expandafter\newcommand\csname num:p26.jury2.trace\endcsname{0.700}
\expandafter\newcommand\csname num:p26.jury2.best\endcsname{0.718}
\expandafter\newcommand\csname num:p20.q05.auroc.chair\endcsname{0.832}
\expandafter\newcommand\csname num:p20.q05.auroc.control\endcsname{0.821}
\expandafter\newcommand\csname num:p20.q05.auroc.trace\endcsname{0.875}
\expandafter\newcommand\csname num:p20.q05.auroc.steps\endcsname{0.877}
\expandafter\newcommand\csname num:p20.q05.vote.chair\endcsname{0.452}
\expandafter\newcommand\csname num:p20.q15.auroc.chair\endcsname{0.837}
\expandafter\newcommand\csname num:p20.q15.auroc.control\endcsname{0.822}
\expandafter\newcommand\csname num:p20.q15.auroc.trace\endcsname{0.902}
\expandafter\newcommand\csname num:p20.q15.auroc.steps\endcsname{0.904}
\expandafter\newcommand\csname num:p20.q15.vote.chair\endcsname{0.688}
\expandafter\newcommand\csname num:p20.smol.auroc.chair\endcsname{0.816}
\expandafter\newcommand\csname num:p20.smol.auroc.control\endcsname{0.802}
\expandafter\newcommand\csname num:p20.smol.auroc.trace\endcsname{0.868}
\expandafter\newcommand\csname num:p20.smol.auroc.steps\endcsname{0.869}
\expandafter\newcommand\csname num:p20.smol.vote.chair\endcsname{0.512}
\expandafter\newcommand\csname num:t.n\endcsname{6}
\expandafter\newcommand\csname num:t.pos\endcsname{5}
\expandafter\newcommand\csname num:t.nonneg\endcsname{6}
\expandafter\newcommand\csname num:t.neg\endcsname{0}
\expandafter\newcommand\csname num:t.sig\endcsname{4}
\expandafter\newcommand\csname num:t.gain.min\endcsname{\ensuremath{+}0.0}
\expandafter\newcommand\csname num:t.gain.max\endcsname{\ensuremath{+}5.0}
\expandafter\newcommand\csname num:t.gain.mean\endcsname{\ensuremath{+}2.6}
\expandafter\newcommand\csname num:t.auroc.min\endcsname{0.80}
\expandafter\newcommand\csname num:t.auroc.max\endcsname{0.88}
\expandafter\newcommand\csname num:t.home.auroc.min\endcsname{0.85}
\expandafter\newcommand\csname num:t.home.auroc.max\endcsname{0.90}
\expandafter\newcommand\csname num:t.home.gain.mean\endcsname{\ensuremath{+}4.3}
\expandafter\newcommand\csname num:t.models\endcsname{3}
\expandafter\newcommand\csname num:a.all.n\endcsname{14}
\expandafter\newcommand\csname num:a.all.trace.mean\endcsname{2.9}
\expandafter\newcommand\csname num:a.all.trace.min\endcsname{1.4}
\expandafter\newcommand\csname num:a.all.trace.max\endcsname{4.6}
\expandafter\newcommand\csname num:a.all.trace.never\endcsname{0}
\expandafter\newcommand\csname num:a.all.fixed.mean\endcsname{4.2}
\expandafter\newcommand\csname num:a.all.fixed.min\endcsname{2.8}
\expandafter\newcommand\csname num:a.all.fixed.max\endcsname{7.0}
\expandafter\newcommand\csname num:a.all.fixed.never\endcsname{0}
\expandafter\newcommand\csname num:a.all.count.mean\endcsname{5.2}
\expandafter\newcommand\csname num:a.all.count.min\endcsname{2.3}
\expandafter\newcommand\csname num:a.all.count.max\endcsname{7.3}
\expandafter\newcommand\csname num:a.all.count.never\endcsname{0}
\expandafter\newcommand\csname num:a.all.trace.lt.count\endcsname{14}
\expandafter\newcommand\csname num:a.all.trace.lt.fixed\endcsname{12}
\expandafter\newcommand\csname num:a.all.fixed.lt.count\endcsname{10}
\expandafter\newcommand\csname num:a.arith.n\endcsname{8}
\expandafter\newcommand\csname num:a.arith.trace.mean\endcsname{3.0}
\expandafter\newcommand\csname num:a.arith.trace.min\endcsname{1.4}
\expandafter\newcommand\csname num:a.arith.trace.max\endcsname{4.1}
\expandafter\newcommand\csname num:a.arith.trace.never\endcsname{0}
\expandafter\newcommand\csname num:a.arith.fixed.mean\endcsname{3.9}
\expandafter\newcommand\csname num:a.arith.fixed.min\endcsname{2.8}
\expandafter\newcommand\csname num:a.arith.fixed.max\endcsname{5.7}
\expandafter\newcommand\csname num:a.arith.fixed.never\endcsname{0}
\expandafter\newcommand\csname num:a.arith.count.mean\endcsname{5.1}
\expandafter\newcommand\csname num:a.arith.count.min\endcsname{2.3}
\expandafter\newcommand\csname num:a.arith.count.max\endcsname{7.0}
\expandafter\newcommand\csname num:a.arith.count.never\endcsname{0}
\expandafter\newcommand\csname num:a.arith.trace.lt.count\endcsname{8}
\expandafter\newcommand\csname num:a.arith.trace.lt.fixed\endcsname{6}
\expandafter\newcommand\csname num:a.arith.fixed.lt.count\endcsname{7}
\expandafter\newcommand\csname num:a.knowledge.n\endcsname{6}
\expandafter\newcommand\csname num:a.knowledge.trace.mean\endcsname{2.7}
\expandafter\newcommand\csname num:a.knowledge.trace.min\endcsname{1.4}
\expandafter\newcommand\csname num:a.knowledge.trace.max\endcsname{4.6}
\expandafter\newcommand\csname num:a.knowledge.trace.never\endcsname{0}
\expandafter\newcommand\csname num:a.knowledge.fixed.mean\endcsname{4.7}
\expandafter\newcommand\csname num:a.knowledge.fixed.min\endcsname{3.2}
\expandafter\newcommand\csname num:a.knowledge.fixed.max\endcsname{7.0}
\expandafter\newcommand\csname num:a.knowledge.fixed.never\endcsname{0}
\expandafter\newcommand\csname num:a.knowledge.count.mean\endcsname{5.4}
\expandafter\newcommand\csname num:a.knowledge.count.min\endcsname{3.5}
\expandafter\newcommand\csname num:a.knowledge.count.max\endcsname{7.3}
\expandafter\newcommand\csname num:a.knowledge.count.never\endcsname{0}
\expandafter\newcommand\csname num:a.knowledge.trace.lt.count\endcsname{6}
\expandafter\newcommand\csname num:a.knowledge.trace.lt.fixed\endcsname{6}
\expandafter\newcommand\csname num:a.knowledge.fixed.lt.count\endcsname{3}
\expandafter\newcommand\csname num:a.gsm8k.q05.trace\endcsname{3.60}
\expandafter\newcommand\csname num:a.gsm8k.q05.fixed\endcsname{3.15}
\expandafter\newcommand\csname num:a.gsm8k.q05.count\endcsname{6.33}
\expandafter\newcommand\csname num:a.gsm8k.q05.trace.at2\endcsname{0.384}
\expandafter\newcommand\csname num:a.gsm8k.q05.fixed.at2\endcsname{0.380}
\expandafter\newcommand\csname num:a.gsm8k.q05.trace.at3\endcsname{0.402}
\expandafter\newcommand\csname num:a.gsm8k.q05.fixed.at3\endcsname{0.422}
\expandafter\newcommand\csname num:a.gsm8k.q05.trace.at4\endcsname{0.434}
\expandafter\newcommand\csname num:a.gsm8k.q05.fixed.at4\endcsname{0.448}
\expandafter\newcommand\csname num:a.gsm8k.q15.trace\endcsname{2.37}
\expandafter\newcommand\csname num:a.gsm8k.q15.fixed\endcsname{3.90}
\expandafter\newcommand\csname num:a.gsm8k.q15.count\endcsname{5.18}
\expandafter\newcommand\csname num:a.gsm8k.q15.trace.at2\endcsname{0.649}
\expandafter\newcommand\csname num:a.gsm8k.q15.fixed.at2\endcsname{0.594}
\expandafter\newcommand\csname num:a.gsm8k.q15.trace.at3\endcsname{0.672}
\expandafter\newcommand\csname num:a.gsm8k.q15.fixed.at3\endcsname{0.638}
\expandafter\newcommand\csname num:a.gsm8k.q15.trace.at4\endcsname{0.697}
\expandafter\newcommand\csname num:a.gsm8k.q15.fixed.at4\endcsname{0.658}
\expandafter\newcommand\csname num:a.gsm8k.smol.trace\endcsname{3.67}
\expandafter\newcommand\csname num:a.gsm8k.smol.fixed\endcsname{3.91}
\expandafter\newcommand\csname num:a.gsm8k.smol.count\endcsname{7.04}
\expandafter\newcommand\csname num:a.gsm8k.smol.trace.at2\endcsname{0.414}
\expandafter\newcommand\csname num:a.gsm8k.smol.fixed.at2\endcsname{0.414}
\expandafter\newcommand\csname num:a.gsm8k.smol.trace.at3\endcsname{0.469}
\expandafter\newcommand\csname num:a.gsm8k.smol.fixed.at3\endcsname{0.448}
\expandafter\newcommand\csname num:a.gsm8k.smol.trace.at4\endcsname{0.496}
\expandafter\newcommand\csname num:a.gsm8k.smol.fixed.at4\endcsname{0.494}
\expandafter\newcommand\csname num:a.gsm8k.q3.trace\endcsname{1.81}
\expandafter\newcommand\csname num:a.gsm8k.q3.fixed\endcsname{2.80}
\expandafter\newcommand\csname num:a.gsm8k.q3.count\endcsname{2.89}
\expandafter\newcommand\csname num:a.gsm8k.q3.trace.at2\endcsname{0.795}
\expandafter\newcommand\csname num:a.gsm8k.q3.fixed.at2\endcsname{0.733}
\expandafter\newcommand\csname num:a.gsm8k.q3.trace.at3\endcsname{0.839}
\expandafter\newcommand\csname num:a.gsm8k.q3.fixed.at3\endcsname{0.783}
\expandafter\newcommand\csname num:a.gsm8k.q3.trace.at4\endcsname{0.850}
\expandafter\newcommand\csname num:a.gsm8k.q3.fixed.at4\endcsname{0.813}
\expandafter\newcommand\csname num:s.n\endcsname{23}
\expandafter\newcommand\csname num:s.splits\endcsname{10}
\expandafter\newcommand\csname num:s.subsets\endcsname{20}
\expandafter\newcommand\csname num:s.sd.median\endcsname{0.9}
\expandafter\newcommand\csname num:s.sd.max\endcsname{1.6}
\expandafter\newcommand\csname num:s.samesign\endcsname{22}
\expandafter\newcommand\csname num:s.arith.n\endcsname{8}
\expandafter\newcommand\csname num:s.arith.allpos\endcsname{7}
\expandafter\newcommand\csname num:s.arith.splits.pos\endcsname{79}
\expandafter\newcommand\csname num:s.arith.splits.n\endcsname{80}
\expandafter\newcommand\csname num:s.arith.mean\endcsname{\ensuremath{+}4.6}
\expandafter\newcommand\csname num:s.arith.mean.min\endcsname{\ensuremath{+}1.6}
\expandafter\newcommand\csname num:s.arith.mean.max\endcsname{\ensuremath{+}7.4}
\expandafter\newcommand\csname num:s.arith.orig.mean\endcsname{\ensuremath{+}4.8}
\expandafter\newcommand\csname num:s.arith.sub.pos\endcsname{160}
\expandafter\newcommand\csname num:s.arith.sub.n\endcsname{160}
\expandafter\newcommand\csname num:s.arith.sub.mean\endcsname{\ensuremath{+}5.8}
\expandafter\newcommand\csname num:s.arith.vscontrol.mean\endcsname{\ensuremath{+}2.7}
\expandafter\newcommand\csname num:s.math.n\endcsname{3}
\expandafter\newcommand\csname num:s.math.allpos\endcsname{2}
\expandafter\newcommand\csname num:s.math.splits.pos\endcsname{28}
\expandafter\newcommand\csname num:s.math.splits.n\endcsname{30}
\expandafter\newcommand\csname num:s.math.mean\endcsname{\ensuremath{+}1.4}
\expandafter\newcommand\csname num:s.math.mean.min\endcsname{\ensuremath{+}0.7}
\expandafter\newcommand\csname num:s.math.mean.max\endcsname{\ensuremath{+}1.8}
\expandafter\newcommand\csname num:s.math.orig.mean\endcsname{\ensuremath{+}1.3}
\expandafter\newcommand\csname num:s.math.sub.pos\endcsname{49}
\expandafter\newcommand\csname num:s.math.sub.n\endcsname{60}
\expandafter\newcommand\csname num:s.math.sub.mean\endcsname{\ensuremath{+}1.6}
\expandafter\newcommand\csname num:s.math.vscontrol.mean\endcsname{\ensuremath{+}1.4}
\expandafter\newcommand\csname num:s.logic.n\endcsname{5}
\expandafter\newcommand\csname num:s.logic.allpos\endcsname{3}
\expandafter\newcommand\csname num:s.logic.splits.pos\endcsname{39}
\expandafter\newcommand\csname num:s.logic.splits.n\endcsname{50}
\expandafter\newcommand\csname num:s.logic.mean\endcsname{\ensuremath{+}3.8}
\expandafter\newcommand\csname num:s.logic.mean.min\endcsname{\ensuremath{-}0.5}
\expandafter\newcommand\csname num:s.logic.mean.max\endcsname{\ensuremath{+}8.1}
\expandafter\newcommand\csname num:s.logic.orig.mean\endcsname{\ensuremath{+}4.0}
\expandafter\newcommand\csname num:s.logic.sub.pos\endcsname{84}
\expandafter\newcommand\csname num:s.logic.sub.n\endcsname{100}
\expandafter\newcommand\csname num:s.logic.sub.mean\endcsname{\ensuremath{+}3.3}
\expandafter\newcommand\csname num:s.logic.vscontrol.mean\endcsname{\ensuremath{+}2.8}
\expandafter\newcommand\csname num:s.knowledge.n\endcsname{7}
\expandafter\newcommand\csname num:s.knowledge.allpos\endcsname{3}
\expandafter\newcommand\csname num:s.knowledge.splits.pos\endcsname{56}
\expandafter\newcommand\csname num:s.knowledge.splits.n\endcsname{70}
\expandafter\newcommand\csname num:s.knowledge.mean\endcsname{\ensuremath{+}1.5}
\expandafter\newcommand\csname num:s.knowledge.mean.min\endcsname{\ensuremath{+}0.0}
\expandafter\newcommand\csname num:s.knowledge.mean.max\endcsname{\ensuremath{+}3.5}
\expandafter\newcommand\csname num:s.knowledge.orig.mean\endcsname{\ensuremath{+}1.9}
\expandafter\newcommand\csname num:s.knowledge.sub.pos\endcsname{100}
\expandafter\newcommand\csname num:s.knowledge.sub.n\endcsname{140}
\expandafter\newcommand\csname num:s.knowledge.sub.mean\endcsname{\ensuremath{+}1.0}
\expandafter\newcommand\csname num:s.knowledge.vscontrol.mean\endcsname{\ensuremath{+}1.6}
\expandafter\newcommand\csname num:s.far.name\endcsname{Qwen2.5-3B on SVAMP}
\expandafter\newcommand\csname num:s.far.orig\endcsname{\ensuremath{+}4.7}
\expandafter\newcommand\csname num:s.far.mean\endcsname{\ensuremath{+}2.0}
\expandafter\newcommand\csname num:f.ctrl.n\endcsname{12}
\expandafter\newcommand\csname num:f.ctrl.pos\endcsname{11}
\expandafter\newcommand\csname num:f.ctrl.robust\endcsname{11}
\expandafter\newcommand\csname num:f.ctrl.min\endcsname{\ensuremath{-}0.008}
\expandafter\newcommand\csname num:f.ctrl.max\endcsname{\ensuremath{+}0.055}
\expandafter\newcommand\csname num:f.ctrl.posmin\endcsname{\ensuremath{+}0.013}
\expandafter\newcommand\csname num:f.ctrl.mean\endcsname{\ensuremath{+}0.030}
\expandafter\newcommand\csname num:f.ctrl.neg.names\endcsname{SmolLM2-1.7B on NQ}
\expandafter\newcommand\csname num:f.ctrl.lodo.n\endcsname{12}
\expandafter\newcommand\csname num:f.ctrl.lodo.sigpos\endcsname{8}
\expandafter\newcommand\csname num:f.ctrl.lodo.signeg\endcsname{0}
\expandafter\newcommand\csname num:f.ctrl.lodo.min\endcsname{\ensuremath{-}0.009}
\expandafter\newcommand\csname num:f.ctrl.lodo.max\endcsname{\ensuremath{+}0.076}
\expandafter\newcommand\csname num:f.ctrl.pairs.n\endcsname{24}
\expandafter\newcommand\csname num:f.ctrl.pairs.sigpos\endcsname{11}
\expandafter\newcommand\csname num:f.ctrl.pairs.signeg\endcsname{0}
\expandafter\newcommand\csname num:f.acc.min\endcsname{0.11}
\expandafter\newcommand\csname num:f.acc.max\endcsname{0.51}
\expandafter\newcommand\csname num:f.n.train\endcsname{500}
\expandafter\newcommand\csname num:f.half.pos\endcsname{11}
\expandafter\newcommand\csname num:f.q05.triviaqa.acc\endcsname{0.224}
\expandafter\newcommand\csname num:f.q05.triviaqa.control\endcsname{0.799}
\expandafter\newcommand\csname num:f.q05.triviaqa.trace\endcsname{0.819}
\expandafter\newcommand\csname num:f.q05.nq.acc\endcsname{0.111}
\expandafter\newcommand\csname num:f.q05.nq.control\endcsname{0.700}
\expandafter\newcommand\csname num:f.q05.nq.trace\endcsname{0.749}
\expandafter\newcommand\csname num:f.q05.popqa.acc\endcsname{0.114}
\expandafter\newcommand\csname num:f.q05.popqa.control\endcsname{0.889}
\expandafter\newcommand\csname num:f.q05.popqa.trace\endcsname{0.923}
\expandafter\newcommand\csname num:f.q15.triviaqa.acc\endcsname{0.440}
\expandafter\newcommand\csname num:f.q15.triviaqa.control\endcsname{0.847}
\expandafter\newcommand\csname num:f.q15.triviaqa.trace\endcsname{0.874}
\expandafter\newcommand\csname num:f.q15.nq.acc\endcsname{0.157}
\expandafter\newcommand\csname num:f.q15.nq.control\endcsname{0.726}
\expandafter\newcommand\csname num:f.q15.nq.trace\endcsname{0.763}
\expandafter\newcommand\csname num:f.q15.popqa.acc\endcsname{0.139}
\expandafter\newcommand\csname num:f.q15.popqa.control\endcsname{0.906}
\expandafter\newcommand\csname num:f.q15.popqa.trace\endcsname{0.937}
\expandafter\newcommand\csname num:f.smol.triviaqa.acc\endcsname{0.487}
\expandafter\newcommand\csname num:f.smol.triviaqa.control\endcsname{0.858}
\expandafter\newcommand\csname num:f.smol.triviaqa.trace\endcsname{0.872}
\expandafter\newcommand\csname num:f.smol.nq.acc\endcsname{0.184}
\expandafter\newcommand\csname num:f.smol.nq.control\endcsname{0.748}
\expandafter\newcommand\csname num:f.smol.nq.trace\endcsname{0.741}
\expandafter\newcommand\csname num:f.smol.popqa.acc\endcsname{0.162}
\expandafter\newcommand\csname num:f.smol.popqa.control\endcsname{0.876}
\expandafter\newcommand\csname num:f.smol.popqa.trace\endcsname{0.914}
\expandafter\newcommand\csname num:f.q3.triviaqa.acc\endcsname{0.511}
\expandafter\newcommand\csname num:f.q3.triviaqa.control\endcsname{0.841}
\expandafter\newcommand\csname num:f.q3.triviaqa.trace\endcsname{0.896}
\expandafter\newcommand\csname num:f.q3.nq.acc\endcsname{0.180}
\expandafter\newcommand\csname num:f.q3.nq.control\endcsname{0.756}
\expandafter\newcommand\csname num:f.q3.nq.trace\endcsname{0.785}
\expandafter\newcommand\csname num:f.q3.popqa.acc\endcsname{0.158}
\expandafter\newcommand\csname num:f.q3.popqa.control\endcsname{0.901}
\expandafter\newcommand\csname num:f.q3.popqa.trace\endcsname{0.940}
\expandafter\newcommand\csname num:f.judge1.n\endcsname{12}
\expandafter\newcommand\csname num:f.judge1.pos\endcsname{12}
\expandafter\newcommand\csname num:f.judge1.robust\endcsname{12}
\expandafter\newcommand\csname num:f.judge1.min\endcsname{\ensuremath{+}0.025}
\expandafter\newcommand\csname num:f.judge1.max\endcsname{\ensuremath{+}0.080}
\expandafter\newcommand\csname num:f.judge1.posmin\endcsname{\ensuremath{+}0.025}
\expandafter\newcommand\csname num:f.judge1.mean\endcsname{\ensuremath{+}0.050}
\expandafter\newcommand\csname num:f.judge1.neg.names\endcsname{none}
\expandafter\newcommand\csname num:f.judge1.lodo.n\endcsname{12}
\expandafter\newcommand\csname num:f.judge1.lodo.sigpos\endcsname{10}
\expandafter\newcommand\csname num:f.judge1.lodo.signeg\endcsname{0}
\expandafter\newcommand\csname num:f.judge1.lodo.min\endcsname{\ensuremath{-}0.002}
\expandafter\newcommand\csname num:f.judge1.lodo.max\endcsname{\ensuremath{+}0.098}
\expandafter\newcommand\csname num:f.judge1.pairs.n\endcsname{24}
\expandafter\newcommand\csname num:f.judge1.pairs.sigpos\endcsname{17}
\expandafter\newcommand\csname num:f.judge1.pairs.signeg\endcsname{0}
\expandafter\newcommand\csname num:f.judge2.n\endcsname{12}
\expandafter\newcommand\csname num:f.judge2.pos\endcsname{12}
\expandafter\newcommand\csname num:f.judge2.robust\endcsname{12}
\expandafter\newcommand\csname num:f.judge2.min\endcsname{\ensuremath{+}0.029}
\expandafter\newcommand\csname num:f.judge2.max\endcsname{\ensuremath{+}0.159}
\expandafter\newcommand\csname num:f.judge2.posmin\endcsname{\ensuremath{+}0.029}
\expandafter\newcommand\csname num:f.judge2.mean\endcsname{\ensuremath{+}0.084}
\expandafter\newcommand\csname num:f.judge2.neg.names\endcsname{none}
\expandafter\newcommand\csname num:f.judge2.lodo.n\endcsname{12}
\expandafter\newcommand\csname num:f.judge2.lodo.sigpos\endcsname{11}
\expandafter\newcommand\csname num:f.judge2.lodo.signeg\endcsname{0}
\expandafter\newcommand\csname num:f.judge2.lodo.min\endcsname{\ensuremath{+}0.027}
\expandafter\newcommand\csname num:f.judge2.lodo.max\endcsname{\ensuremath{+}0.182}
\expandafter\newcommand\csname num:f.judge2.pairs.n\endcsname{24}
\expandafter\newcommand\csname num:f.judge2.pairs.sigpos\endcsname{22}
\expandafter\newcommand\csname num:f.judge2.pairs.signeg\endcsname{0}
\expandafter\newcommand\csname num:f.llama.pos\endcsname{2}
\expandafter\newcommand\csname num:f.llama.min\endcsname{\ensuremath{-}0.009}
\expandafter\newcommand\csname num:f.llama.max\endcsname{\ensuremath{+}0.036}
\expandafter\newcommand\csname num:f.q7.pos\endcsname{3}
\expandafter\newcommand\csname num:f.q7.min\endcsname{\ensuremath{+}0.034}
\expandafter\newcommand\csname num:f.q7.max\endcsname{\ensuremath{+}0.042}
\expandafter\newcommand\csname num:f.q7.lodo.sigpos\endcsname{0}
\expandafter\newcommand\csname num:f.q7.lodo.min\endcsname{\ensuremath{+}0.009}
\expandafter\newcommand\csname num:f.q7.lodo.max\endcsname{\ensuremath{+}0.032}
\expandafter\newcommand\csname num:f.weak.min\endcsname{\ensuremath{+}0.003}
\expandafter\newcommand\csname num:f.weak.max\endcsname{\ensuremath{+}0.138}
\expandafter\newcommand\csname num:f.strong.gt.weak\endcsname{10}
\expandafter\newcommand\csname num:f.strong.vs.weak.max\endcsname{\ensuremath{+}0.104}
\expandafter\newcommand\csname num:f.se.n\endcsname{12}
\expandafter\newcommand\csname num:f.se.pos\endcsname{12}
\expandafter\newcommand\csname num:f.se.min\endcsname{\ensuremath{+}0.009}
\expandafter\newcommand\csname num:f.se.max\endcsname{\ensuremath{+}0.109}
\expandafter\newcommand\csname num:f.se.adds.robust\endcsname{11}
\expandafter\newcommand\csname num:f.se.adds.min\endcsname{\ensuremath{-}0.010}
\expandafter\newcommand\csname num:f.se.adds.max\endcsname{\ensuremath{+}0.043}
\expandafter\newcommand\csname num:f.se.vs.logprob.pos\endcsname{11}
\expandafter\newcommand\csname num:f.ht.n\endcsname{18}
\expandafter\newcommand\csname num:f.ht.models\endcsname{6}
\expandafter\newcommand\csname num:f.ht.pos\endcsname{18}
\expandafter\newcommand\csname num:f.ht.min\endcsname{\ensuremath{+}0.012}
\expandafter\newcommand\csname num:f.ht.max\endcsname{\ensuremath{+}0.113}
\expandafter\newcommand\csname num:f.ht.belowctrl\endcsname{13}
\expandafter\newcommand\csname num:f.ht.popqa.abovectrl\endcsname{4}
\expandafter\newcommand\csname num:f.ht.popqa.n\endcsname{6}
\expandafter\newcommand\csname num:f.ht.both.min\endcsname{\ensuremath{-}0.005}
\expandafter\newcommand\csname num:f.ht.both.max\endcsname{\ensuremath{+}0.010}
\expandafter\newcommand\csname num:f.ht.transfer.min\endcsname{\ensuremath{+}0.088}
\expandafter\newcommand\csname num:f.ht.transfer.max\endcsname{\ensuremath{+}0.121}
\expandafter\newcommand\csname num:f.ht.transfer.belowctrl\endcsname{6}
\expandafter\newcommand\csname num:f.ht.transfer.belowctrl.min\endcsname{0.06}
\expandafter\newcommand\csname num:f.ht.transfer.belowctrl.max\endcsname{0.13}
\expandafter\newcommand\csname num:f.ht.trace.vs.ctrl.pos\endcsname{16}
\expandafter\newcommand\csname num:f.ht.before.vs.ht.pos\endcsname{16}
\expandafter\newcommand\csname num:f.judge.n\endcsname{720}
\expandafter\newcommand\csname num:f.judge.agree\endcsname{0.88}
\expandafter\newcommand\csname num:f.judge.kappa\endcsname{0.71}
\expandafter\newcommand\csname num:f.judge.only\endcsname{84}
\expandafter\newcommand\csname num:f.match.only\endcsname{3}
\expandafter\newcommand\csname num:ab.n\endcsname{12}
\expandafter\newcommand\csname num:ab.redo.gt.sum\endcsname{11}
\expandafter\newcommand\csname num:ab.redo.gt.tok\endcsname{9}
\expandafter\newcommand\csname num:ab.redo.lt.tok\endcsname{3}
\expandafter\newcommand\csname num:ab.ideal.gt.tok\endcsname{10}
\expandafter\newcommand\csname num:ab.single.gt.sum\endcsname{4}
\expandafter\newcommand\csname num:ab.redo.vs.tok.min\endcsname{\ensuremath{-}0.016}
\expandafter\newcommand\csname num:ab.redo.vs.tok.max\endcsname{\ensuremath{+}0.064}
\expandafter\newcommand\csname num:ab.redo.vs.tok.mean\endcsname{\ensuremath{+}0.012}
\expandafter\newcommand\csname num:ab.redo.vs.tok.triviaqa.min\endcsname{\ensuremath{+}0.008}
\expandafter\newcommand\csname num:ab.redo.vs.tok.triviaqa.max\endcsname{\ensuremath{+}0.064}
\expandafter\newcommand\csname num:ab.rel.min\endcsname{0.91}
\expandafter\newcommand\csname num:ab.rel.median\endcsname{1.00}
\expandafter\newcommand\csname num:ab.rate.min\endcsname{0.35}
\expandafter\newcommand\csname num:ab.rate.max\endcsname{0.56}
\expandafter\newcommand\csname num:ab.n.test.min\endcsname{464}
\expandafter\newcommand\csname num:ab.n.test.max\endcsname{500}
\expandafter\newcommand\csname num:ab.q15.base.correct\endcsname{41}
\expandafter\newcommand\csname num:ab.q15.base.wrong\endcsname{59}
\expandafter\newcommand\csname num:ab.q15.correct\endcsname{35}
\expandafter\newcommand\csname num:ab.q15.wrong\endcsname{13}
\expandafter\newcommand\csname num:ab.q15.abstain\endcsname{52}
\expandafter\newcommand\csname num:ab.q15.wrong.rejected\endcsname{77}
\expandafter\newcommand\csname num:ab.q15.correct.rejected\endcsname{16}
\expandafter\newcommand\csname num:ab.q15.sum.wrong\endcsname{16}
\expandafter\newcommand\csname num:ab.q15.sum.correct\endcsname{32}
\expandafter\newcommand\csname num:ab.large.n\endcsname{6}
\expandafter\newcommand\csname num:ab.large.redo.gt.sum\endcsname{6}
\expandafter\newcommand\csname num:ab.large.vs.sum.min\endcsname{\ensuremath{+}0.013}
\expandafter\newcommand\csname num:ab.large.vs.sum.max\endcsname{\ensuremath{+}0.033}
\expandafter\newcommand\csname num:lora.n\endcsname{6}
\expandafter\newcommand\csname num:lora.trace.better\endcsname{4}
\expandafter\newcommand\csname num:lora.better\endcsname{2}
\expandafter\newcommand\csname num:lora.params.min\endcsname{0.54}
\expandafter\newcommand\csname num:lora.params.max\endcsname{1.09}
\expandafter\newcommand\csname num:lora.rate.min\endcsname{0.71}
\expandafter\newcommand\csname num:lora.rate.max\endcsname{0.88}
\expandafter\newcommand\csname num:sp.n\endcsname{18}
\expandafter\newcommand\csname num:sp.gt.sum\endcsname{9}
\expandafter\newcommand\csname num:sp.gt.tok\endcsname{7}
\expandafter\newcommand\csname num:sp.reliable\endcsname{13}
\expandafter\newcommand\csname num:ms.auroc.critic\endcsname{0.828}
\expandafter\newcommand\csname num:ms.auroc.control\endcsname{0.809}
\expandafter\newcommand\csname num:ms.unchanged\endcsname{40}
\expandafter\newcommand\csname num:ms.kept.plain\endcsname{0.532}
\expandafter\newcommand\csname num:ms.kept.pipeline\endcsname{0.411}
\expandafter\newcommand\csname num:ms.cw.plain\endcsname{\ensuremath{-}0.264}
\expandafter\newcommand\csname num:ms.cw.writeback\endcsname{\ensuremath{-}0.056}
\expandafter\newcommand\csname num:ms.cw.redact\endcsname{\ensuremath{+}0.140}
\expandafter\newcommand\csname num:j.small.n\endcsname{15}
\expandafter\newcommand\csname num:j.datasets\endcsname{5}
\expandafter\newcommand\csname num:j.splits\endcsname{10}
\expandafter\newcommand\csname num:j.triviaqa.sum.min\endcsname{\ensuremath{+}2.5}
\expandafter\newcommand\csname num:j.triviaqa.sum.max\endcsname{\ensuremath{+}3.7}
\expandafter\newcommand\csname num:j.triviaqa.tok.min\endcsname{\ensuremath{+}2.6}
\expandafter\newcommand\csname num:j.triviaqa.tok.max\endcsname{\ensuremath{+}3.2}
\expandafter\newcommand\csname num:j.triviaqa.trace.min\endcsname{\ensuremath{+}3.2}
\expandafter\newcommand\csname num:j.triviaqa.trace.max\endcsname{\ensuremath{+}3.7}
\expandafter\newcommand\csname num:j.triviaqa.allsplits\endcsname{3}
\expandafter\newcommand\csname num:j.triviaqa.n\endcsname{999}
\expandafter\newcommand\csname num:j.triviaqa.four.best\endcsname{0.511}
\expandafter\newcommand\csname num:j.triviaqa.four.trace\endcsname{0.543}
\expandafter\newcommand\csname num:j.triviaqa.four.gain\endcsname{\ensuremath{+}3.2}
\expandafter\newcommand\csname num:j.triviaqa.four.oracle\endcsname{0.620}
\expandafter\newcommand\csname num:j.triviaqa.three.best\endcsname{0.511}
\expandafter\newcommand\csname num:j.triviaqa.three.trace\endcsname{0.548}
\expandafter\newcommand\csname num:j.triviaqa.three.gain\endcsname{\ensuremath{+}3.7}
\expandafter\newcommand\csname num:j.triviaqa.three.oracle\endcsname{0.615}
\expandafter\newcommand\csname num:j.triviaqa.two.best\endcsname{0.511}
\expandafter\newcommand\csname num:j.triviaqa.two.trace\endcsname{0.548}
\expandafter\newcommand\csname num:j.triviaqa.two.gain\endcsname{\ensuremath{+}3.7}
\expandafter\newcommand\csname num:j.triviaqa.two.oracle\endcsname{0.591}
\expandafter\newcommand\csname num:j.nq.sum.min\endcsname{\ensuremath{+}2.2}
\expandafter\newcommand\csname num:j.nq.sum.max\endcsname{\ensuremath{+}2.8}
\expandafter\newcommand\csname num:j.nq.tok.min\endcsname{\ensuremath{+}2.0}
\expandafter\newcommand\csname num:j.nq.tok.max\endcsname{\ensuremath{+}2.8}
\expandafter\newcommand\csname num:j.nq.trace.min\endcsname{\ensuremath{+}2.0}
\expandafter\newcommand\csname num:j.nq.trace.max\endcsname{\ensuremath{+}2.8}
\expandafter\newcommand\csname num:j.nq.allsplits\endcsname{3}
\expandafter\newcommand\csname num:j.nq.n\endcsname{929}
\expandafter\newcommand\csname num:j.nq.four.best\endcsname{0.180}
\expandafter\newcommand\csname num:j.nq.four.trace\endcsname{0.206}
\expandafter\newcommand\csname num:j.nq.four.gain\endcsname{\ensuremath{+}2.5}
\expandafter\newcommand\csname num:j.nq.four.oracle\endcsname{0.308}
\expandafter\newcommand\csname num:j.nq.three.best\endcsname{0.180}
\expandafter\newcommand\csname num:j.nq.three.trace\endcsname{0.208}
\expandafter\newcommand\csname num:j.nq.three.gain\endcsname{\ensuremath{+}2.8}
\expandafter\newcommand\csname num:j.nq.three.oracle\endcsname{0.299}
\expandafter\newcommand\csname num:j.nq.two.best\endcsname{0.180}
\expandafter\newcommand\csname num:j.nq.two.trace\endcsname{0.200}
\expandafter\newcommand\csname num:j.nq.two.gain\endcsname{\ensuremath{+}2.0}
\expandafter\newcommand\csname num:j.nq.two.oracle\endcsname{0.260}
\expandafter\newcommand\csname num:j.popqa.sum.min\endcsname{\ensuremath{+}0.0}
\expandafter\newcommand\csname num:j.popqa.sum.max\endcsname{\ensuremath{+}0.7}
\expandafter\newcommand\csname num:j.popqa.tok.min\endcsname{\ensuremath{+}0.5}
\expandafter\newcommand\csname num:j.popqa.tok.max\endcsname{\ensuremath{+}1.1}
\expandafter\newcommand\csname num:j.popqa.trace.min\endcsname{\ensuremath{+}2.3}
\expandafter\newcommand\csname num:j.popqa.trace.max\endcsname{\ensuremath{+}2.5}
\expandafter\newcommand\csname num:j.popqa.allsplits\endcsname{3}
\expandafter\newcommand\csname num:j.popqa.n\endcsname{1000}
\expandafter\newcommand\csname num:j.popqa.four.best\endcsname{0.158}
\expandafter\newcommand\csname num:j.popqa.four.trace\endcsname{0.182}
\expandafter\newcommand\csname num:j.popqa.four.gain\endcsname{\ensuremath{+}2.4}
\expandafter\newcommand\csname num:j.popqa.four.oracle\endcsname{0.231}
\expandafter\newcommand\csname num:j.popqa.three.best\endcsname{0.158}
\expandafter\newcommand\csname num:j.popqa.three.trace\endcsname{0.183}
\expandafter\newcommand\csname num:j.popqa.three.gain\endcsname{\ensuremath{+}2.5}
\expandafter\newcommand\csname num:j.popqa.three.oracle\endcsname{0.215}
\expandafter\newcommand\csname num:j.popqa.two.best\endcsname{0.158}
\expandafter\newcommand\csname num:j.popqa.two.trace\endcsname{0.181}
\expandafter\newcommand\csname num:j.popqa.two.gain\endcsname{\ensuremath{+}2.3}
\expandafter\newcommand\csname num:j.popqa.two.oracle\endcsname{0.202}
\expandafter\newcommand\csname num:j.webq.sum.min\endcsname{\ensuremath{+}0.4}
\expandafter\newcommand\csname num:j.webq.sum.max\endcsname{\ensuremath{+}0.7}
\expandafter\newcommand\csname num:j.webq.tok.min\endcsname{\ensuremath{+}3.5}
\expandafter\newcommand\csname num:j.webq.tok.max\endcsname{\ensuremath{+}3.8}
\expandafter\newcommand\csname num:j.webq.trace.min\endcsname{\ensuremath{+}4.5}
\expandafter\newcommand\csname num:j.webq.trace.max\endcsname{\ensuremath{+}5.0}
\expandafter\newcommand\csname num:j.webq.allsplits\endcsname{3}
\expandafter\newcommand\csname num:j.webq.n\endcsname{991}
\expandafter\newcommand\csname num:j.webq.four.best\endcsname{0.289}
\expandafter\newcommand\csname num:j.webq.four.trace\endcsname{0.335}
\expandafter\newcommand\csname num:j.webq.four.gain\endcsname{\ensuremath{+}4.7}
\expandafter\newcommand\csname num:j.webq.four.oracle\endcsname{0.445}
\expandafter\newcommand\csname num:j.webq.three.best\endcsname{0.289}
\expandafter\newcommand\csname num:j.webq.three.trace\endcsname{0.339}
\expandafter\newcommand\csname num:j.webq.three.gain\endcsname{\ensuremath{+}5.0}
\expandafter\newcommand\csname num:j.webq.three.oracle\endcsname{0.428}
\expandafter\newcommand\csname num:j.webq.two.best\endcsname{0.293}
\expandafter\newcommand\csname num:j.webq.two.trace\endcsname{0.338}
\expandafter\newcommand\csname num:j.webq.two.gain\endcsname{\ensuremath{+}4.5}
\expandafter\newcommand\csname num:j.webq.two.oracle\endcsname{0.390}
\expandafter\newcommand\csname num:j.sciq.sum.min\endcsname{\ensuremath{-}0.2}
\expandafter\newcommand\csname num:j.sciq.sum.max\endcsname{\ensuremath{+}0.4}
\expandafter\newcommand\csname num:j.sciq.tok.min\endcsname{\ensuremath{-}0.5}
\expandafter\newcommand\csname num:j.sciq.tok.max\endcsname{\ensuremath{+}0.2}
\expandafter\newcommand\csname num:j.sciq.trace.min\endcsname{\ensuremath{+}0.3}
\expandafter\newcommand\csname num:j.sciq.trace.max\endcsname{\ensuremath{+}0.7}
\expandafter\newcommand\csname num:j.sciq.allsplits\endcsname{0}
\expandafter\newcommand\csname num:j.sciq.n\endcsname{999}
\expandafter\newcommand\csname num:j.sciq.four.best\endcsname{0.537}
\expandafter\newcommand\csname num:j.sciq.four.trace\endcsname{0.539}
\expandafter\newcommand\csname num:j.sciq.four.gain\endcsname{\ensuremath{+}0.3}
\expandafter\newcommand\csname num:j.sciq.four.oracle\endcsname{0.677}
\expandafter\newcommand\csname num:j.sciq.three.best\endcsname{0.537}
\expandafter\newcommand\csname num:j.sciq.three.trace\endcsname{0.542}
\expandafter\newcommand\csname num:j.sciq.three.gain\endcsname{\ensuremath{+}0.5}
\expandafter\newcommand\csname num:j.sciq.three.oracle\endcsname{0.656}
\expandafter\newcommand\csname num:j.sciq.two.best\endcsname{0.537}
\expandafter\newcommand\csname num:j.sciq.two.trace\endcsname{0.543}
\expandafter\newcommand\csname num:j.sciq.two.gain\endcsname{\ensuremath{+}0.7}
\expandafter\newcommand\csname num:j.sciq.two.oracle\endcsname{0.608}
\expandafter\newcommand\csname num:j.work.datasets\endcsname{4}
\expandafter\newcommand\csname num:j.work.names\endcsname{TriviaQA, NQ, PopQA and WebQuestions}
\expandafter\newcommand\csname num:j.fail.names\endcsname{SciQ}
\expandafter\newcommand\csname num:j.work.n\endcsname{12}
\expandafter\newcommand\csname num:j.work.min\endcsname{\ensuremath{+}2.0}
\expandafter\newcommand\csname num:j.work.max\endcsname{\ensuremath{+}5.0}
\expandafter\newcommand\csname num:j.work.half.best\endcsname{12}
\expandafter\newcommand\csname num:j.work.trace.best\endcsname{8}
\expandafter\newcommand\csname num:j.two.min\endcsname{\ensuremath{+}2.0}
\expandafter\newcommand\csname num:j.two.max\endcsname{\ensuremath{+}4.5}
\expandafter\newcommand\csname num:j.large.n\endcsname{3}
\expandafter\newcommand\csname num:j.large.pos\endcsname{1}
\expandafter\newcommand\csname num:j.large.min\endcsname{\ensuremath{-}0.4}
\expandafter\newcommand\csname num:j.large.max\endcsname{\ensuremath{+}1.5}
\expandafter\newcommand\csname num:j.large.allsplits\endcsname{1}
\expandafter\newcommand\csname num:j.all.n\endcsname{18}
\expandafter\newcommand\csname num:j.close.n\endcsname{12}
\expandafter\newcommand\csname num:j.close.allsplits\endcsname{12}
\expandafter\newcommand\csname num:j.close.min\endcsname{\ensuremath{+}2.0}
\expandafter\newcommand\csname num:j.close.max\endcsname{\ensuremath{+}5.0}
\expandafter\newcommand\csname num:j.far.n\endcsname{6}
\expandafter\newcommand\csname num:j.far.allsplits\endcsname{1}
\expandafter\newcommand\csname num:j.far.min\endcsname{\ensuremath{-}0.4}
\expandafter\newcommand\csname num:j.far.max\endcsname{\ensuremath{+}1.5}
\expandafter\newcommand\csname num:j.large.triviaqa.gain\endcsname{\ensuremath{-}0.4}
\expandafter\newcommand\csname num:j.large.triviaqa.pos\endcsname{3}
\expandafter\newcommand\csname num:j.large.triviaqa.weak\endcsname{0.618}
\expandafter\newcommand\csname num:j.large.triviaqa.strong\endcsname{0.750}
\expandafter\newcommand\csname num:j.large.nq.gain\endcsname{\ensuremath{+}1.5}
\expandafter\newcommand\csname num:j.large.nq.pos\endcsname{10}
\expandafter\newcommand\csname num:j.large.nq.weak\endcsname{0.227}
\expandafter\newcommand\csname num:j.large.nq.strong\endcsname{0.288}
\expandafter\newcommand\csname num:j.large.popqa.gain\endcsname{\ensuremath{-}0.2}
\expandafter\newcommand\csname num:j.large.popqa.pos\endcsname{4}
\expandafter\newcommand\csname num:j.large.popqa.weak\endcsname{0.187}
\expandafter\newcommand\csname num:j.large.popqa.strong\endcsname{0.273}
\expandafter\newcommand\csname num:j.sciq.best.member\endcsname{0.536}
\expandafter\newcommand\csname num:j.sciq.second.member\endcsname{0.492}
\expandafter\newcommand\csname num:j.sciq.others.min\endcsname{0.46}
\expandafter\newcommand\csname num:j.sciq.others.max\endcsname{0.49}
\expandafter\newcommand\csname num:j17.triviaqa.subset.jury\endcsname{0.540}
\expandafter\newcommand\csname num:j17.nq.subset.jury\endcsname{0.206}
\expandafter\newcommand\csname num:j17.popqa.subset.jury\endcsname{0.179}
\expandafter\newcommand\csname num:peer.min\endcsname{\ensuremath{-}0.1}
\expandafter\newcommand\csname num:peer.max\endcsname{\ensuremath{+}1.6}
\expandafter\newcommand\csname num:peer.triviaqa\endcsname{\ensuremath{+}1.0}
\expandafter\newcommand\csname num:peer.nq\endcsname{\ensuremath{+}1.6}
\expandafter\newcommand\csname num:peer.popqa\endcsname{\ensuremath{-}0.1}
\expandafter\newcommand\csname num:peer.vs.best.min\endcsname{\ensuremath{+}2.4}
\expandafter\newcommand\csname num:peer.vs.best.max\endcsname{\ensuremath{+}3.8}
\expandafter\newcommand\csname num:p31.q05.base.majority\endcsname{0.435}
\expandafter\newcommand\csname num:p31.q05.base.trace\endcsname{0.485}
\expandafter\newcommand\csname num:p31.q05.base.oracle\endcsname{0.650}
\expandafter\newcommand\csname num:p31.q05.value.majority\endcsname{0.470}
\expandafter\newcommand\csname num:p31.q05.value.trace\endcsname{0.485}
\expandafter\newcommand\csname num:p31.q05.value.oracle\endcsname{0.605}
\expandafter\newcommand\csname num:p31.q05.value.distinct\endcsname{2.83}
\expandafter\newcommand\csname num:p31.q05.n\endcsname{200}
\expandafter\newcommand\csname num:p31.q05.base.distinct\endcsname{5.06}
\expandafter\newcommand\csname num:p31.q05.diff\endcsname{\ensuremath{+}0.000}
\expandafter\newcommand\csname num:p31.q05.diff.ci\endcsname{[\ensuremath{-}0.055, \ensuremath{+}0.060]}
\expandafter\newcommand\csname num:p31.q05.random.majority\endcsname{0.405}
\expandafter\newcommand\csname num:p31.q05.random.trace\endcsname{0.445}
\expandafter\newcommand\csname num:p31.q05.random.oracle\endcsname{0.575}
\expandafter\newcommand\csname num:p31.q15.base.majority\endcsname{0.645}
\expandafter\newcommand\csname num:p31.q15.base.trace\endcsname{0.700}
\expandafter\newcommand\csname num:p31.q15.base.oracle\endcsname{0.820}
\expandafter\newcommand\csname num:p31.q15.value.majority\endcsname{0.695}
\expandafter\newcommand\csname num:p31.q15.value.trace\endcsname{0.690}
\expandafter\newcommand\csname num:p31.q15.value.oracle\endcsname{0.825}
\expandafter\newcommand\csname num:p31.q15.value.distinct\endcsname{2.27}
\expandafter\newcommand\csname num:p31.q15.n\endcsname{200}
\expandafter\newcommand\csname num:p18.control\endcsname{0.850}
\expandafter\newcommand\csname num:p18.plus\endcsname{0.859}
\expandafter\newcommand\csname num:p18.trace\endcsname{0.885}
\expandafter\newcommand\csname num:p18.both\endcsname{0.875}
\expandafter\newcommand\csname num:p19.control\endcsname{0.852}
\expandafter\newcommand\csname num:p19.plus\endcsname{0.861}
\expandafter\newcommand\csname num:p19.trace\endcsname{0.882}
\expandafter\newcommand\csname num:p19.both\endcsname{0.876}
\expandafter\newcommand\csname num:p21.control\endcsname{0.852}
\expandafter\newcommand\csname num:p21.plus\endcsname{0.857}
\expandafter\newcommand\csname num:p21.trace\endcsname{0.882}
\expandafter\newcommand\csname num:p21.both\endcsname{0.876}
\expandafter\newcommand\csname num:reread.min\endcsname{\ensuremath{-}0.021}
\expandafter\newcommand\csname num:reread.max\endcsname{\ensuremath{+}0.002}
\expandafter\newcommand\csname num:reread.neg\endcsname{18}
\expandafter\newcommand\csname num:reread.n\endcsname{21}
\expandafter\newcommand\csname num:p21.verify.position\endcsname{0.868}
\expandafter\newcommand\csname num:p27.base\endcsname{0.341}
\expandafter\newcommand\csname num:p27.labelled\endcsname{0.360}
\expandafter\newcommand\csname num:p27.sc\endcsname{0.348}
\expandafter\newcommand\csname num:p27.control\endcsname{0.359}
\expandafter\newcommand\csname num:p27.trace\endcsname{0.359}
\expandafter\newcommand\csname num:p27.oracle\endcsname{0.354}
\expandafter\newcommand\csname num:p27.precision.sc\endcsname{0.840}
\expandafter\newcommand\csname num:p27.precision.trace\endcsname{0.897}
\expandafter\newcommand\csname num:cot.n\endcsname{18}
\expandafter\newcommand\csname num:cot.vs.direct.mean\endcsname{\ensuremath{-}0.1}
\expandafter\newcommand\csname num:cot.vs.direct.min\endcsname{\ensuremath{-}5.2}
\expandafter\newcommand\csname num:cot.vs.direct.max\endcsname{\ensuremath{+}5.7}
\expandafter\newcommand\csname num:cot.gated.mean\endcsname{\ensuremath{+}0.9}
\expandafter\newcommand\csname num:cot.gated.pos\endcsname{11}
\expandafter\newcommand\csname num:cot.gated.gt.tok\endcsname{7}
\expandafter\newcommand\csname num:tqa.n\endcsname{5}
\expandafter\newcommand\csname num:tqa.trace.min\endcsname{0.38}
\expandafter\newcommand\csname num:tqa.trace.max\endcsname{0.60}
\expandafter\newcommand\csname num:tqa.below.logprob\endcsname{4}
\expandafter\newcommand\csname num:tqa.logprob.anti\endcsname{2}
\expandafter\newcommand\csname num:p2.n\endcsname{18}
\expandafter\newcommand\csname num:p2.oracle.gap.min\endcsname{\ensuremath{+}5.6}
\expandafter\newcommand\csname num:p2.oracle.gap.max\endcsname{\ensuremath{+}18.1}
\expandafter\newcommand\csname num:p2.freq.min\endcsname{\ensuremath{-}2.2}
\expandafter\newcommand\csname num:p2.freq.max\endcsname{\ensuremath{+}0.8}
\expandafter\newcommand\csname num:p2.lik.min\endcsname{\ensuremath{-}1.6}
\expandafter\newcommand\csname num:p2.lik.max\endcsname{\ensuremath{+}1.5}
\expandafter\newcommand\csname num:p2.fixed.sel.min\endcsname{\ensuremath{-}0.008}
\expandafter\newcommand\csname num:p2.fixed.sel.max\endcsname{\ensuremath{+}0.014}
\expandafter\newcommand\csname num:p2.fixed.det.min\endcsname{\ensuremath{-}0.022}
\expandafter\newcommand\csname num:p2.fixed.det.max\endcsname{\ensuremath{+}0.054}
\expandafter\newcommand\csname num:p2.fixed.det.median\endcsname{\ensuremath{+}0.003}
\expandafter\newcommand\csname num:p2b.n\endcsname{3}
\expandafter\newcommand\csname num:p2b.sel.min\endcsname{\ensuremath{-}0.8}
\expandafter\newcommand\csname num:p2b.sel.max\endcsname{\ensuremath{+}1.6}
\expandafter\newcommand\csname num:fx.n\endcsname{12}
\expandafter\newcommand\csname num:fx.curve.gt.tok\endcsname{3}
\expandafter\newcommand\csname num:fx.curve.vs.tok.min\endcsname{\ensuremath{-}0.034}
\expandafter\newcommand\csname num:fx.curve.vs.tok.max\endcsname{\ensuremath{+}0.037}
\expandafter\newcommand\csname num:fx.surface.min\endcsname{\ensuremath{-}0.020}
\expandafter\newcommand\csname num:fx.surface.max\endcsname{\ensuremath{+}0.048}
\expandafter\newcommand\csname num:fx.surface.robust\endcsname{4}
\expandafter\newcommand\csname num:fx.gsm8k.chair.min\endcsname{\ensuremath{+}0.011}
\expandafter\newcommand\csname num:fx.gsm8k.chair.max\endcsname{\ensuremath{+}0.015}
\expandafter\newcommand\csname num:fx.gsm8k.probe.min\endcsname{\ensuremath{+}0.054}
\expandafter\newcommand\csname num:fx.gsm8k.probe.max\endcsname{\ensuremath{+}0.080}
\expandafter\newcommand\csname num:p12.control\endcsname{0.809}
\expandafter\newcommand\csname num:p12.shaped\endcsname{0.802}
\expandafter\newcommand\csname num:p12.trace\endcsname{0.846}
\expandafter\newcommand\csname num:tr.readouts\endcsname{8}
\expandafter\newcommand\csname num:tr.gsm8k.auroc.min\endcsname{0.87}
\expandafter\newcommand\csname num:tr.gsm8k.auroc.max\endcsname{0.89}
\expandafter\newcommand\csname num:tr.strategyqa.auroc.min\endcsname{0.63}
\expandafter\newcommand\csname num:tr.strategyqa.auroc.max\endcsname{0.70}
\expandafter\newcommand\csname num:ex.question\endcsname{John plans to save money from working. He gets paid \$2 per hour and works 5 hours a day for 4 days a week. If he wants to save \$80 how many weeks will it take him?}
\expandafter\newcommand\csname num:ex.gold\endcsname{2}
\expandafter\newcommand\csname num:ex.groups\endcsname{3}
\expandafter\newcommand\csname num:ex.g1.answer\endcsname{80}
\expandafter\newcommand\csname num:ex.g1.votes\endcsname{4}
\expandafter\newcommand\csname num:ex.g1.weight\endcsname{1.85}
\expandafter\newcommand\csname num:ex.g1.ok\endcsname{0}
\expandafter\newcommand\csname num:ex.g1.plist\endcsname{0.83, 0.00, 0.48, 0.54}
\expandafter\newcommand\csname num:ex.g2.answer\endcsname{2}
\expandafter\newcommand\csname num:ex.g2.votes\endcsname{3}
\expandafter\newcommand\csname num:ex.g2.weight\endcsname{2.66}
\expandafter\newcommand\csname num:ex.g2.ok\endcsname{1}
\expandafter\newcommand\csname num:ex.g2.plist\endcsname{0.94, 0.86, 0.86}
\expandafter\newcommand\csname num:ex.g3.answer\endcsname{0}
\expandafter\newcommand\csname num:ex.g3.votes\endcsname{1}
\expandafter\newcommand\csname num:ex.g3.weight\endcsname{0.05}
\expandafter\newcommand\csname num:ex.g3.ok\endcsname{0}
\expandafter\newcommand\csname num:ex.g3.plist\endcsname{0.05}
\expandafter\newcommand\csname num:ex.sc.answer\endcsname{80}
\expandafter\newcommand\csname num:ex.sc.ok\endcsname{0}
\expandafter\newcommand\csname num:ex.trace.answer\endcsname{2}
\expandafter\newcommand\csname num:ex.trace.ok\endcsname{1}
\expandafter\newcommand\csname num:ex.n\endcsname{8}
\expandafter\newcommand\csname num:p38.n\endcsname{6}
\expandafter\newcommand\csname num:p38.r1.ratio.min\endcsname{6.9}
\expandafter\newcommand\csname num:p38.r1.ratio.max\endcsname{7.9}
\expandafter\newcommand\csname num:p38.r1.vote.min\endcsname{\ensuremath{-}1.0}
\expandafter\newcommand\csname num:p38.r1.vote.max\endcsname{\ensuremath{+}1.0}
\expandafter\newcommand\csname num:p38.r1.auroc.min\endcsname{\ensuremath{-}0.027}
\expandafter\newcommand\csname num:p38.r1.auroc.max\endcsname{\ensuremath{-}0.007}

\expandafter\newcommand\csname num:ov.fit\endcsname{1,200}%
\expandafter\newcommand\csname num:ov.fit.distinct\endcsname{1,199}%
\expandafter\newcommand\csname num:ov.heldout\endcsname{480}%
\expandafter\newcommand\csname num:ov.test\endcsname{3,200}%
\expandafter\newcommand\csname num:ov.tasks\endcsname{8}%
\expandafter\newcommand\csname num:ov.pairs\endcsname{3.8}%
\expandafter\newcommand\csname num:ov.exact\endcsname{0}%
\expandafter\newcommand\csname num:ov.template\endcsname{0}%
\expandafter\newcommand\csname num:ov.near\endcsname{1}%
\expandafter\newcommand\csname num:ov.near.j3\endcsname{0.64}%
\expandafter\newcommand\csname num:ov.near.pairs\endcsname{9}%
\expandafter\newcommand\csname num:ov.near.designed\endcsname{9}%
\expandafter\newcommand\csname num:ov.other.j3\endcsname{0.28}%
\expandafter\newcommand\csname num:ov.run.max\endcsname{12}%
\expandafter\newcommand\csname num:ov.all.designed\endcsname{1,679}%
\expandafter\newcommand\csname num:ov.all.exact\endcsname{0}%
\expandafter\newcommand\csname num:ov.all.template\endcsname{0}%
\expandafter\newcommand\csname num:ov.all.near\endcsname{1}%
\expandafter\newcommand\csname num:ov.all.near.designed\endcsname{12}%
\expandafter\newcommand\csname num:ov.coin.n\endcsname{400}%
\expandafter\newcommand\csname num:ov.coin.twin\endcsname{255}%
\expandafter\newcommand\csname num:ov.coin.none\endcsname{145}%
\expandafter\newcommand\csname num:ov.coin.switch.fit\endcsname{77}%
\expandafter\newcommand\csname num:ov.coin.switch.four\endcsname{26}%
\expandafter\newcommand\csname num:ov.coin.instances\endcsname{16}%
\expandafter\newcommand\csname num:ov.coin.j3\endcsname{0.02}%
\expandafter\newcommand\csname num:ov.coin.run\endcsname{3}%
\expandafter\newcommand\csname num:ov.coin.all.twin\endcsname{5.10}%
\expandafter\newcommand\csname num:ov.coin.all.twin.ci\endcsname{1.96 to 8.63}%
\expandafter\newcommand\csname num:ov.coin.all.none\endcsname{4.14}%
\expandafter\newcommand\csname num:ov.coin.all.none.ci\endcsname{0.00 to 8.28}%
\expandafter\newcommand\csname num:ov.coin.noswitch.twin\endcsname{0.00}%
\expandafter\newcommand\csname num:ov.coin.noswitch.twin.ci\endcsname{$-3.53$ to 3.14}%
\expandafter\newcommand\csname num:ov.coin.noswitch.none\endcsname{4.14}%
\expandafter\newcommand\csname num:ov.coin.noswitch.none.ci\endcsname{0.00 to 8.28}%
\expandafter\newcommand\csname num:ov.coin.switch.twin\endcsname{5.88}%
\expandafter\newcommand\csname num:ov.coin.switch.twin.ci\endcsname{2.35 to 9.41}%
\expandafter\newcommand\csname num:ov.coin.switch.none\endcsname{2.07}%
\expandafter\newcommand\csname num:ov.coin.switch.none.ci\endcsname{$-1.38$ to 5.52}%
\expandafter\newcommand\csname num:ov.coin.maj.twin\endcsname{60.4}%
\expandafter\newcommand\csname num:ov.coin.maj.none\endcsname{76.6}%
\expandafter\newcommand\csname num:ov.math.n\endcsname{400}%
\expandafter\newcommand\csname num:ov.math.flag\endcsname{44}%
\expandafter\newcommand\csname num:ov.math.same\endcsname{8}%
\expandafter\newcommand\csname num:ov.math.gcd\endcsname{2}%
\expandafter\newcommand\csname num:ov.math.rem\endcsname{5}%
\expandafter\newcommand\csname num:ov.math.sum\endcsname{1}%
\expandafter\newcommand\csname num:ov.know.arc.flag\endcsname{22}%
\expandafter\newcommand\csname num:ov.know.arc.n\endcsname{400}%
\expandafter\newcommand\csname num:ov.know.strategyqa.flag\endcsname{2}%
\expandafter\newcommand\csname num:ov.know.strategyqa.n\endcsname{400}%
\expandafter\newcommand\csname num:ov.know.asks\endcsname{0}%
\expandafter\newcommand\csname num:ov.know.involves\endcsname{3}%
\expandafter\newcommand\csname num:ov.drop.gsm8k.word.n\endcsname{4}%
\expandafter\newcommand\csname num:ov.drop.gsm8k.word.min\endcsname{$-0.60$}%
\expandafter\newcommand\csname num:ov.drop.gsm8k.word.max\endcsname{1.00}%
\expandafter\newcommand\csname num:ov.drop.gsm8k.word.gain.min\endcsname{3.20}%
\expandafter\newcommand\csname num:ov.drop.gsm8k.word.gain.max\endcsname{7.25}%
\expandafter\newcommand\csname num:ov.drop.svamp.word.n\endcsname{4}%
\expandafter\newcommand\csname num:ov.drop.svamp.word.min\endcsname{$-0.33$}%
\expandafter\newcommand\csname num:ov.drop.svamp.word.max\endcsname{2.33}%
\expandafter\newcommand\csname num:ov.drop.svamp.word.gain.min\endcsname{$-1.00$}%
\expandafter\newcommand\csname num:ov.drop.svamp.word.gain.max\endcsname{4.00}%
\expandafter\newcommand\csname num:ov.drop.deduction.ordering.n\endcsname{2}%
\expandafter\newcommand\csname num:ov.drop.deduction.ordering.min\endcsname{$-2.25$}%
\expandafter\newcommand\csname num:ov.drop.deduction.ordering.max\endcsname{$-0.25$}%
\expandafter\newcommand\csname num:ov.drop.deduction.ordering.gain.min\endcsname{$-0.50$}%
\expandafter\newcommand\csname num:ov.drop.deduction.ordering.gain.max\endcsname{$-0.25$}%
\expandafter\newcommand\csname num:ov.drop.proofwriter.rules.n\endcsname{3}%
\expandafter\newcommand\csname num:ov.drop.proofwriter.rules.min\endcsname{$-1.50$}%
\expandafter\newcommand\csname num:ov.drop.proofwriter.rules.max\endcsname{0.25}%
\expandafter\newcommand\csname num:ov.drop.proofwriter.rules.gain.min\endcsname{1.75}%
\expandafter\newcommand\csname num:ov.drop.proofwriter.rules.gain.max\endcsname{9.50}%
\expandafter\newcommand\csname num:ov.drop.svamp.word.smol.gain\endcsname{4.00}%

\title{\ours{}: Learning Which of a Model's Answers to Trust\\ from Designed Questions}
\author{Ao Sun\\[2pt]{\normalsize\href{mailto:ao.sun@outlook.com}{\texttt{ao.sun@outlook.com}}}}
\date{}

\begin{document}

\maketitle

\begin{abstract}
Our earlier method, CHAIR, chooses among the candidate answers a benchmark provides: it reads each candidate's score at every layer of a frozen language model and fits a small classifier on a few labelled questions of that benchmark. \ours{} carries this idea to a small model that reasons on a new task, where the candidates are the model's own sampled solutions and no labels exist. Two things have to change. First, CHAIR's readout does not suffice: while the model reasons, the readout moves towards the answer the model is about to give, right or wrong. \ours{} therefore fits its classifier on the hidden states of several layers to score how likely a finished solution is correct. Second, the labels come from designed questions whose answers a program computes: the frozen model answers 1,200 of them and every solution is graded automatically. On a new task the scores weight each of eight sampled solutions and the answer with the largest total weight is returned; decoding is unchanged and no target-task label is used. Across four small models and 23 model--task settings, this improves accuracy over majority voting by 2.13 percentage points (95\% interval 1.6 to 2.7), about two thirds of the 3.25 points obtained with target-task labels; restricted to output probabilities, the same procedure gains 0.36. The gain comes from questions that require derivation, not recall, and grows with their number more than with their selection. It is largest on arithmetic and logic and no better than a shuffled-label control on knowledge-dependent tasks; on three settings added later it is clear only on coin flipping, which one type of designed question mirrors. We evaluate the scores by the answers they select, not as calibrated probabilities.
\end{abstract}

\section{Introduction}
\label{sec:introduction}

Sampling several solutions and keeping the most frequent final answer, self-consistency~\cite{wang_selfconsistency_2023}, is a simple and reliable way to make a small language model more accurate. It counts every solution alike. Yet while the model writes a solution it computes far more than the final answer, and if its hidden states showed which solutions are right, the vote could be weighted.

Our earlier method, CHAIR~\cite{sun_chair_2025}, used a model's layers for a simpler choice. A benchmark supplied the candidate answers. CHAIR scored each candidate with the model's own output head at every layer, and a small classifier, fitted on about fifteen labelled questions of that benchmark, re-ranked the candidates from how these scores develop across the layers. When a small model reasons on a new task, both supports are gone: the candidates are the solutions the model writes itself, and the task comes without labels. This paper asks what remains of CHAIR's idea under these two conditions. We begin with the first: what does CHAIR's readout show while a model writes its own solution?

\begin{figure}[t]
    \centering
    \input{generated/cot_example}%
    \includegraphics[width=\linewidth]{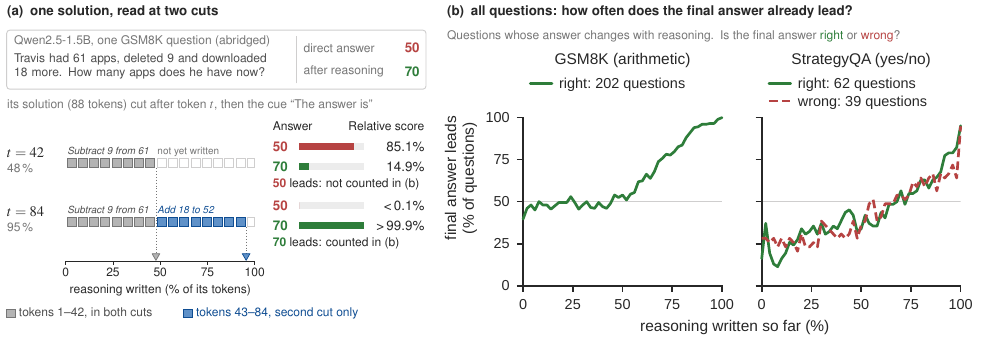}
    \caption{\textbf{Reasoning moves the model's readout towards the answer it will give, right or wrong.} (a)~One GSM8K question that Qwen2.5-1.5B answers \CotDirect{} directly and \CotGold{} after reasoning. Its \CotTokens-token solution is cut after token $t$, the cue ``The answer is'' is appended, and the final layer scores both answers; the bars are the two likelihoods divided by their sum. At $t = \CotCutA$ the direct answer \CotDirect{} leads; at $t = \CotCutB$, the last cut before \CotGold{} is written, \CotGold{} leads. (b)~The same check at every cut of every question whose answer changes with reasoning (out of 400 per task): the percentage of a line's questions in which the final answer leads over the direct one. Halfway through, for example, it leads in 109 of the 202 questions of the green GSM8K line. Green: the final answer is right; red: it is wrong. On GSM8K only 8 questions end wrong, too few to plot. The readout shows what can be read under the cue, not when the model computes the answer (\cref{app:gold-prefix}).}
    \label{fig:cot}
\end{figure}

We took questions that a frozen model answers differently with and without reasoning. Qwen2.5-1.5B first answers each question directly and then writes a step-by-step solution, so every question comes with two candidate answers, one of them correct. We replay the solution one token at a time; after every prefix we append the same answer cue and score both answers with the output head, as CHAIR scores its candidates (\cref{fig:cot}a; the final layer here, every layer in \cref{app:gold-prefix}).

When reasoning corrects a wrong direct answer, the preference moves towards the correct answer while the model is still writing (green in \cref{fig:cot}b). On GSM8K the correct number is typically written only near the end of the solution, yet just before it first appears the final layer already favours it over the original wrong answer in 193 of 202 cases.

The same happens when reasoning goes astray (red in \cref{fig:cot}b). On StrategyQA, reasoning turns a correct yes/no into a wrong one on 39 comparable questions. On 33 of them the wrong answer is never written before the final line, and on 31 of these the model already favours it at the end of the reasoning. GSM8K has only 8 such questions, too few to plot or to draw a conclusion from; at the end of the reasoning the readout favours the wrong final answer on 3 of them.

In both directions the readout ends up favouring the answer that is about to be given: the preference appears when reasoning corrects an answer and when it turns a right answer wrong. The readout follows the model, into its errors as well. It therefore cannot do for the model's own solutions what it did for a benchmark's candidates: when sampled solutions disagree, each tends to carry the preference for its own answer, and that preference does not say which of them is right. The comparison in \cref{sec:background} bears this out: on the model's own answers, CHAIR's trace adds little to what the output probabilities already give. This does not make the hidden states uninformative about correctness; they do carry such information~\cite{kadavath_language_2022,orgad_llms_2025}. But it has to be read out as such, by a scorer trained to separate correct from wrong solutions of this model, and not as a fixed readout of which answer the model prefers. Such a scorer needs solutions whose correctness is known. CHAIR took them from its benchmark; a new task has none.

Where could labels come from without the target task? The failures of a small model that reasons, such as a slip in a running count, a step that does not follow, or a rule applied to the wrong case, are not specific to one benchmark. If the hidden-state signature of such failures is shared across problems, a scorer could learn it from questions written for the purpose. For a designed question a program computes the answer, so every solution the model writes can be graded automatically, and in any number. This is the examiner's use of control questions: ask questions whose answers you know, observe how the candidate behaves when right and when wrong, and use what you have learned on the questions that matter.

\begin{figure}[t]
    \centering
    \input{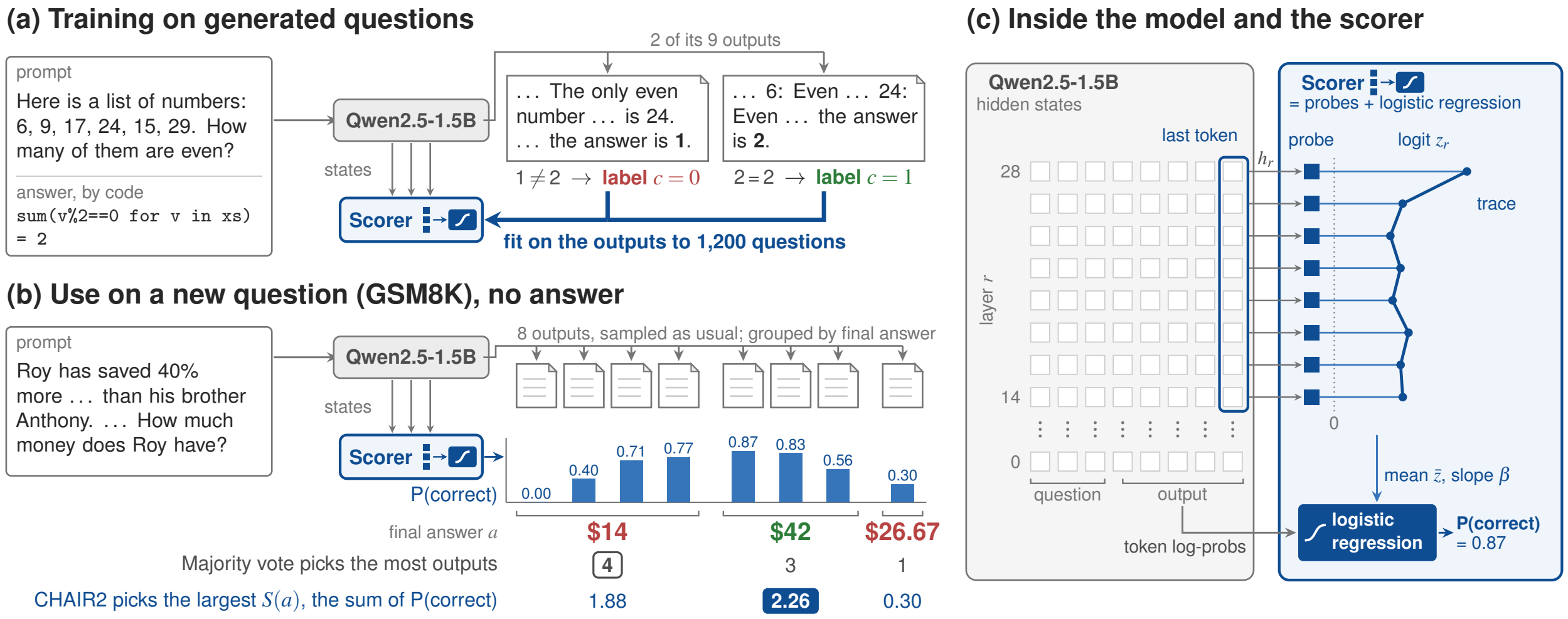}
    \caption[\ours{} trains a scorer on generated questions and uses it on a new task]{\textbf{\ours{} trains a scorer on automatically graded questions and uses it on a new task.} (a)~Training. A generator script writes each question together with its answer; here the answer is the number of even entries, 2. Qwen2.5-1.5B writes nine outputs (step-by-step solutions) per question; an output whose final answer equals the generator's answer gets the label $c = 1$, otherwise $c = 0$ (two stored outputs, abridged). The labels of the outputs to 1,200 questions fit the scorer, which reads the model's internal states; the model's weights are never changed. (b)~Use. On a GSM8K question no answer is available. The same model writes eight outputs by ordinary sampling (\ours{} does not change decoding), drawn here grouped by their final answer $a$. The trained scorer then gives each complete output the probability that it is correct (bars, with the value above each). Two rules choose an answer. Majority voting counts the outputs of each answer and returns \$\FigMajority{} (\FigMajorityN{} of the 8 outputs; framed). \ours{} adds the probabilities of the outputs that share an answer, $S(a)$ of \cref{eq:vote}, and returns the answer with the largest sum, the correct \$\FigWeighted{} (\FigWeightedSum{} against \FigMajoritySum{}; filled). The outputs are not graded; red and green mark wrong and correct answers for the reader only. (c)~Inside, for the highest-scored \$\FigTraceAnswer{} output of (b). The model's hidden state $h_r$ at the last token of the output is taken at every second layer $r$ from \FigLayerFirst{} to \FigLayerLast{}. A linear probe per layer, $z_r = w_r^{\top} h_r + b_r$, maps each state to a logit; the logits across layers form the trace. A logistic regression combines the trace's mean $\bar z$ and slope $\beta$ with statistics of the output's token log-probabilities and returns $P(\text{correct})$, the output's score. The same icon, probes followed by the logistic regression, marks the scorer in (a), (b) and (c). The probes and the logistic regression are the scorer's only fitted parameters; they are fitted once per model on the labels of (a), and each of our four models fits its own.}
    \label{fig:overview}
\end{figure}

\ours{} (\cref{fig:overview}) turns this idea into a procedure. It keeps CHAIR's frame, a frozen model read at several layers and a small classifier on the resulting trace, and changes the two things the observation calls for: the readout is learned, and its labels come from designed questions. The frozen model answers a fixed set of 1,200 generated questions nine times each. A solution whose final answer equals the program's answer gets the label 1, otherwise 0, and the same question often yields both. On these labelled solutions we fit a \emph{probe}, a linear classifier on the solution's final-token state, at each of the model's upper layers. The probe scores of one solution across the layers form its \emph{probe trace}, and a logistic regression combines the trace's mean and slope with statistics of the solution's token probabilities into the probability that the solution is correct. The probes and this logistic regression are the scorer. On a new question we freeze the scorer, let the model write eight solutions and sum their scores by final answer. In \cref{fig:overview}, four solutions give \$14 and three give \$42; the three receive the larger total and deliver the correct answer. No answer key of the target task is used except to evaluate the result.

Whether this works is an empirical question. Our experiments answer it in three steps, each prompted by the result of the one before:
\begin{itemize}[leftmargin=1.4em, itemsep=2pt, topsep=3pt]
    \item \textbf{Do designed questions transfer?} Across four models and 23 model--task settings, a scorer fitted only on designed questions improves majority voting by 2.13 accuracy points, against 3.25 with labelled questions of the target task and 0.36 with output probabilities alone (\cref{sec:rq1}). The gain is largest on arithmetic and logic; on knowledge-dependent tasks it does not exceed a shuffled-label control.
    \item \textbf{Which designed questions carry the transfer?} Questions that require derivation carry nearly all of it, recall questions almost none. No single question type comes close to the whole set, and the number of questions matters more than which types are chosen (\cref{sec:rq2}).
    \item \textbf{Does it extend to tasks the questions were not designed around?} On three settings added after the evaluation was fixed, the gain is clear only on coin flipping, the one task new to the study, and there it rests on one question type of the same structure. On the original settings, the largest gains survive the removal of any single type, with one exception (\cref{sec:rq3}).
\end{itemize}
Designed questions thus recover about two thirds of what target-task labels give, on tasks whose failures they sample; the experiments state both the gain and this limit.

\section{Related Work}
\label{sec:related}

\paragraph{Probing hidden states for correctness.}
A linear probe estimates how well a labelled property can be predicted from a frozen network's intermediate representation~\cite{alain_probes}. In language models, probes trained on true and false statements can discriminate factual truth~\cite{azaria_internal_2023}. A different target is whether the model's \emph{own} answer to a question is correct. Kadavath et al.\ study models' estimates of answer correctness~\cite{kadavath_language_2022}, and Orgad et al.\ locate correctness information in the hidden states associated with particular answer tokens~\cite{orgad_llms_2025}. Probes for broad hallucination detection can fail to generalise out of distribution~\cite{dubanowska_fail_2025}, and simple heuristics such as response length can rival complex detectors~\cite{janiak_illusion_2025}. Our unit of supervision is a completed solution, and our output-probability control uses the same solutions and correctness labels as the layer probes.

\paragraph{Reading across layers and reasoning prefixes.}
A tuned lens maps intermediate states to distributions over vocabulary tokens~\cite{belrose_tuned_2023}. DoLa contrasts vocabulary predictions at different depths to select the next token~\cite{chuang_dola_2024}. CHAIR uses the trajectory of a candidate answer's vocabulary score across layers to rank benchmark candidates~\cite{sun_chair_2025}. HalluTracer instead averages selected attention-head probe scores at the last prompt token to detect likely hallucination before the answer is written~\cite{guo_hallutracer_2026}. In \ours{}, the per-layer target is solution correctness, and the scorer reads the last token of the completed solution. Separately, truncating the reasoning and eliciting an answer at each prefix measures how the output changes as more reasoning becomes available~\cite{lanham_faithfulness}. PACR scores the probability of the reference answer after each prefix and rewards its rise during training~\cite{yoon_pacr}, and Li et al.\ compare layer-wise readouts with the time at which the rationale mentions the answer~\cite{li_performative}. Our diagnostic in \cref{app:gold-prefix} likewise reads the known reference string at each prefix; the deployed correctness scorer, in contrast, operates on a candidate solution without the reference.

\paragraph{Designed questions and transfer of supervision.}
Sun et al.\ train error probes on generated three-digit addition problems and transfer them to addition steps in word problems~\cite{sun_arithmetic_probes}. Bao et al.\ study how truth probes trained on declarative statements transfer to question answering and selective prediction~\cite{bao_truth_geometry}. Both establish that the source of a probe's labels and the target on which it will be used can differ. Diagnostic questioning also has a black-box counterpart: Pacchiardi et al.\ use responses to follow-up questions to detect instructed lies~\cite{pacchiardi_questions}. Our designed questions are answered offline. Their answer key grades the model's own arithmetic, logical and factual outputs, and the fitted scorer subsequently operates on solutions to different questions. We quantify transfer by comparing source supervision on identical target candidates: designed items, other benchmarks and the target task's own training questions.

\paragraph{Verifying and selecting sampled solutions.}
Self-consistency selects the most frequent final answer among sampled reasoning paths~\cite{wang_selfconsistency_2023}. Latent verifiers use hidden states to assess the quality of a path. LiLaVe uses internal representations for verification and confidence-weighted aggregation~\cite{lilave_2025}. ReProbe trains a transformer-based step verifier on mathematical reasoning trajectories and tests it on mathematics, planning and QA~\cite{reprobe_2025}. LoVer trains an internal verifier using logical consistency constraints across assertions and reasoning paths~\cite{lover}. These approaches motivate holding the aggregation rule and test samples fixed when measuring how much a set of designed questions contributes. Adjacent decisions include estimating uncertainty from the semantic distribution of sampled answers~\cite{kuhn_semantic_2023,farquhar_semantic_2024}, stopping sampling adaptively~\cite{aggarwal_adaptive_2023}, selecting or scoring answers from multiple models~\cite{lens_2025,slmmux_2025}, and verifying one model's answer with the hidden states of another~\cite{tan_crossmodel_2025}.

\section{Background: CHAIR and the Score Trace}
\label{sec:background}

The introduction described CHAIR~\cite{sun_chair_2025} in words. This section defines its score trace and reports the test, on the model's own answers, that made us replace its read-out.

\lead{CHAIR.}
A decoder-only transformer with $L$ blocks has a residual state $h_r(t) \in \mathbb{R}^d$ after block $r$ at position $t$ ($r = 0$: the embedding), and its output distribution is $\softmax(W\,\mathrm{Norm}(h_L(t)))$ with the output head $W$ (\lmhead{}). Applying $W$ to any $h_r(t)$ gives a read-out $p_r$ at every layer. For a candidate answer $a = (a_1, \dots, a_T)$, CHAIR~\cite{sun_chair_2025} computes the layer-wise score $s_r(a) = \sum_j \log p_r(a_j \mid x, a_{<j})$, summarises the trace $(s_0(a), \dots, s_L(a))$ by six statistics, and re-ranks the candidates with a logistic regression fitted on a few labelled questions. It was evaluated on candidates that benchmarks provide: the reference answers of TruthfulQA~\cite{lin_truthfulqa_2022} and the options of MMLU~\cite{hendrycks_measuring_2021}.

\lead{What carries over to the model's own answers.}
A deployed model has no reference answers; the candidates are whatever it writes. We re-examined the trace on the model's own outputs against a control that any trace must beat: the same logistic regression on \emph{token-wise} statistics of the final-layer log-probabilities of the answer (sum, mean, minimum, maximum, first token, number of tokens). This control uses no hidden state, and it is much stronger than the summed log-probability usually taken as ``the likelihood'' (better in \V{f.strong.gt.weak} of \V{fx.n} factual-QA settings, by up to \V{f.strong.vs.weak.max} AUROC). Against it the fixed read-out does not hold up: on the greedy answers of four small models to TriviaQA, NQ and PopQA, CHAIR's trace is above the control in \V{fx.curve.gt.tok} of \V{fx.n} settings (\V{fx.curve.vs.tok.min} to \V{fx.curve.vs.tok.max} AUROC); on sampled GSM8K solutions it adds \V{fx.gsm8k.chair.min} to \V{fx.gsm8k.chair.max}, where learned read-outs add \V{fx.gsm8k.probe.min} to \V{fx.gsm8k.probe.max}. So we keep CHAIR's frame and replace the read-out. And because a weak control flatters any trace method, every comparison below is against the token-wise control; where a result is within noise of it we say so.

\section{\ours{}: from designed questions to a selection rule}
\label{sec:method}

\ours{} has three parts: questions with computed answers, which yield labelled solutions (\cref{sec:battery}); a scorer fitted on those solutions (\cref{sec:probe-trace}); and a weighted vote that uses the scorer on a new task (\cref{sec:method-select}).

\subsection{Designed questions and their labels}
\label{sec:battery}

We train each model's scorer on an offline set of questions with answers supplied by the generator. We call them the \emph{designed questions}. Each model writes several solutions to each training question. Comparing their answers with the generator's gives the scorer examples of both successful and unsuccessful solutions. On a new task we apply the fitted scorer directly.

\begin{table}[!t]
\footnotesize
\setlength{\tabcolsep}{4pt}
\noindent\textbf{(a)}\enspace The four sets\par\vspace{2pt}%
\noindent\begin{tabular*}{\linewidth}{@{\extracolsep{\fill}}llcccc@{}}\toprule%
 & & & \multicolumn{3}{c}{Range over the four models} \\ \cmidrule{4-6}%
Set & The model answers with & Question types & Correct solutions (\%) & Both outcomes (\%) & Held-out AUROC \\ \midrule%
Numerical & a number & 6 & 38--62 & 59--76 & 0.88--0.90 \\%
Multiple choice & an option letter & 3 & 15--59 & 66--89 & 0.79--0.96 \\%
Yes/no & yes or no & 4 & 49--73 & 75--92 & 0.75--0.87 \\%
Recall (yes/no) & yes or no & 4 & 59--96 & 18--95 & 0.72--0.93 \\%
\bottomrule\end{tabular*}%
\par\vspace{8pt}%
\noindent\textbf{(b)}\enspace Their 17 question types\par\vspace{2pt}%
\noindent\begin{tabular}{@{}>{\raggedright\arraybackslash}p{3.95cm}>{\raggedright\arraybackslash}p{\dimexpr\linewidth-3.95cm-0.95cm-1.3cm-6\tabcolsep\relax}>{\raggedleft\arraybackslash}p{0.95cm}>{\raggedleft\arraybackslash}p{1.3cm}@{}}\toprule%
Question type & Example: the shortest fitting question & Answer & Questions \\%
\midrule%
\multicolumn{4}{@{}l}{\textit{Numerical}} \\%
\quad arithmetic expression & Compute (3 + 3) \textasteriskcentered{} 9. & 54 & 51 \\%
\quad word problem & Eli buys 5 coins at \$3 each and 2 stamps at \$5 each, and pays with \$50. How many dollars of change does Eli get? & 25 & 51 \\%
\quad operations on a list & Here is a list of numbers: 6, 9, 17, 24, 15, 29. How many of them are even? & 2 & 51 \\%
\quad counting letters & How many vowels (a, e, i, o, u) are there in the phrase ``banana planet''? & 5 & 50 \\%
\quad durations & How many minutes are there between 7:33 and 9:18 on the same day? & 105 & 50 \\%
\quad divisibility & How many positive divisors does 44 have? & 6 & 47 \\%
\midrule%
\multicolumn{4}{@{}l}{\textit{Multiple choice}} \\%
\quad ordering from comparisons & Eli is older than Kai. Gus is older than Eli. Who is the oldest?\newline Options:~\mbox{A)~Eli}\hspace{0.6em}\mbox{B)~Kai}\hspace{0.6em}\mbox{C)~Gus} & C & 100 \\%
\quad made-up rules & No ral is a sarn. Every quib is a tep. Every tep is a ral. Ivo is a quib. Which statement must be true?\newline Options:~\mbox{A)~Ivo is not a tep}\hspace{0.6em}\mbox{B)~Ivo is not a quib}\hspace{0.6em}\mbox{C)~Ivo is a ral}\hspace{0.6em}\mbox{D)~Ivo is a sarn} & C & 100 \\%
\quad next in a sequence & What number comes next in the sequence 2, 4, 6, 8, 10, \ldots?\newline Options:~\mbox{A)~12}\hspace{0.6em}\mbox{B)~13}\hspace{0.6em}\mbox{C)~10}\hspace{0.6em}\mbox{D)~14} & A & 100 \\%
\midrule%
\multicolumn{4}{@{}l}{\textit{Yes/no}} \\%
\quad Boolean expression & Is the following expression true? (False or False) & no & 70 \\%
\quad switch presses & A lamp is on. Each press of its switch turns it from off to on or from on to off. Pia presses the switch. Ivo presses the switch. Gus presses the switch. Fay presses the switch. Is the lamp on at the end? & yes & 77 \\%
\quad calculate, then decide & Is 9 \textasteriskcentered{} 29 greater than 270? & no & 77 \\%
\quad syllogism & Every zib is a tep. Ava is a tep. Does it follow that Ava is a zib? & no & 76 \\%
\midrule%
\multicolumn{4}{@{}l}{\textit{Recall (yes/no)}} \\%
\quad capital of a country & Is Lima the capital of Peru? & yes & 78 \\%
\quad first letters of capitals & Do the capital of Cuba and the capital of Iran begin with the same letter? & no & 79 \\%
\quad atomic numbers & Is the atomic number of gold equal to 77? & no & 75 \\%
\quad planets and months & Is Mars closer to the Sun than Earth? & no & 68 \\%
\bottomrule\end{tabular}%

\caption{\textbf{The designed questions on which each model's scorer is fitted.} (a)~Each set has 300 fitting and 120 held-out questions; the model writes nine solutions to each. Ranges are over the four models. Correct solutions: share of the solutions to the fitting questions whose final answer equals the program's. Both outcomes: share of fitting questions with at least one correct and one wrong solution. Held-out AUROC: how well the fitted scorer separates correct from wrong solutions to the held-out questions. (b)~A question type is one generator in our code: it draws names and numbers at random, at three levels of difficulty, and computes the answer. The example is the shortest fitting question of the type, with the program's answer; other questions of a type can be phrased differently. Questions: number of fitting questions of the type.}
\label{tab:battery-content}
\end{table}

The designed questions have to meet three requirements. Their answers must be computable, so that every solution can be graded without a person or a benchmark. They must be hard enough for the model to fail on some and succeed on others, because only questions answered both ways show the scorer the contrast it has to learn. And the solutions to them must look, where the scorer reads them, like solutions to the target tasks: a step-by-step derivation that ends in a line stating a number, a letter or yes/no.

These requirements, and one question we wanted to answer, explain why the questions look the way they do (\cref{tab:battery-content}).

\lead{One set per answer format.} The scorer reads the model's state at the end of the line that states the answer, and the solutions to our target tasks end in a number, an option letter or yes/no. We wrote one set of questions for each of the three, so that the scorer has seen every kind of last line it will meet.

\lead{Short derivations of several kinds.} Within a set, each \emph{question type} asks for a different kind of step that a small model can get wrong: carrying out arithmetic, counting, keeping track of a state through several changes, chaining comparisons, applying rules. The numerical set has arithmetic expressions, short word problems, operations on a list, counting letters, durations and divisibility; the multiple-choice set has orderings from comparisons, consequences of made-up rules and sequences; the yes/no set has Boolean expressions, a switch pressed by several people, a calculation followed by a yes/no decision, and syllogisms over made-up words. We chose the types by judgement, the way an examiner chooses control questions; they do not come from a taxonomy of errors. \Cref{sec:rq2,sec:rq3} test how much depends on this choice.

\lead{Nothing to look up, and both outcomes.} Made-up words and freshly drawn numbers keep the answers from being recalled, and no question comes from a benchmark. Every type has three levels of difficulty, so that each of our models gets some questions right and some wrong.

\lead{A recall set as a contrast.} The fourth set asks for facts instead (capitals, atomic numbers, planets and months, from closed lists), so that we can test whether failures of recall transfer as well.

A question type is one generator in our code: it draws the names and numbers of a question at random, phrases it in one of a few ways and computes the answer. There are 17 types. All of them were written before any scorer was fitted on them, and none has been removed, added or changed since. We knew the target tasks when we wrote them, but no question is taken from a benchmark: among the \V{ov.pairs} million pairs of a fitting question and a test question, none is identical (\cref{sec:rq3,app:overlap}). Each set contributes 300 fitting questions; 120 further questions per set are held out to check the fitted scorer on designed questions themselves.

For each fitting question the frozen model writes one greedy and eight sampled solutions, with the prompt used on the target tasks. A program parses each final answer and compares it with the computed one. The training unit is a completed solution with its binary label, so one question can contribute both classes. The four models find the sets of very different difficulty (\cref{tab:battery-content}): between 15\% and 96\% of the solutions are correct, and the share of questions answered both ways ranges from 18\% (Qwen2.5-3B on recall) to 95\%. On the held-out questions the fitted scorer separates correct from wrong solutions with an AUROC of 0.72 to 0.96, so it does learn the designed questions; whether what it learns transfers is the subject of \cref{sec:experiments}.

\subsection{The scorer: one probe per layer, then one logistic regression}
\label{sec:probe-trace}

\begin{figure}[t]
    \centering
    \includegraphics[width=\linewidth]{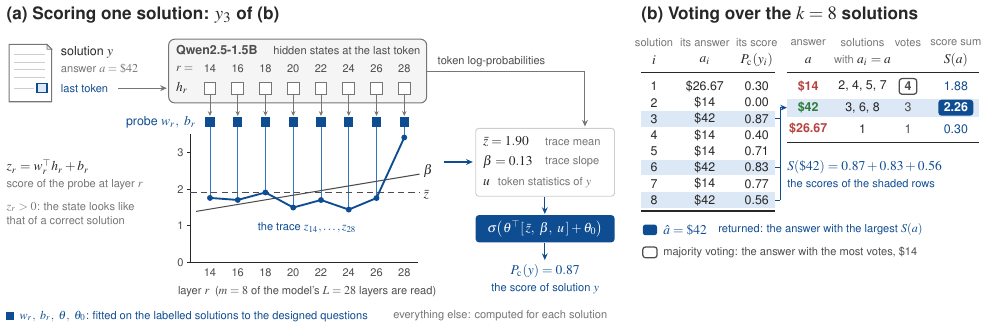}
    \caption{\textbf{The symbols of \cref{sec:method} on the example of \cref{fig:overview}.} (a)~\Cref{eq:probe,eq:critic} for one solution $y$. At each of the $m$ layers read, the probe $(w_r, b_r)$ turns the model's hidden state $h_r$ at the solution's last token into the score $z_r$. The $m$ scores form the trace (blue). Its mean $\bar z$ is the dashed line; its slope $\beta$ is that of the straight line fitted to it, per layer read. A logistic regression with weights $\theta$, $\theta_0$ combines the two with the token statistics $u$ into the solution's score $\Pc(y)$. (b)~\Cref{eq:vote} for the $k = 8$ solutions $y_1, \dots, y_8$ to the question. Left, one row per solution: $a_i$ is the final answer of solution $y_i$ and $\Pc(y_i)$ its score. Right, one row per distinct answer: the eight solutions reach three different answers, and $a$ stands for any one of them. The indicator $\mathbf{1}[a_i = a]$ picks the solutions whose answer is $a$: their number is the answer's votes, and the sum of their scores is $S(a)$. For $a = \$42$ these are solutions 3, 6 and 8 (shaded). The two marks are those of \cref{fig:overview}b. The frame is on the largest number of votes, the answer of majority voting; the fill is on the largest $S(a)$, the answer returned, $\hat a$. Green and red mark the correct and the wrong answers for the reader only.}
    \label{fig:notation}
\end{figure}

The scorer turns one finished solution into one number, the probability that the solution is correct. \Cref{fig:notation}a shows its two steps on the example of \cref{fig:overview}, with the symbols defined below.

\lead{What it reads.} A \emph{layer} $r$ is one of the model's $L$ transformer blocks, counted from the input. When the model has written a solution, we take its hidden state $h_r$ at the solution's last token, the end of the line that states the answer, where the model has read everything it wrote. We do this at $m$ layers: every second layer of the upper half of the model, up to the last. For Qwen2.5-1.5B these are layers 14, 16, \dots, 28, so $m = 8$; \cref{tab:models} lists them for every model.

\lead{Step 1: one probe per layer.} A \emph{probe} is a linear classifier on the state of one layer. It has a weight vector $w_r$ and an offset $b_r$, and gives the solution the score
\begin{equation}
    z_r = w_r^\top h_r + b_r .
    \label{eq:probe}
\end{equation}
A positive $z_r$ means that the state at layer $r$ looks like the states of correct solutions, a negative one that it looks like those of wrong solutions. Each probe is a regularised logistic regression, fitted on the labelled solutions of \cref{sec:battery} (label 1 if the final answer is correct, 0 otherwise) after every dimension of $h_r$ has been standardised. The $m$ scores of one solution, read from the lowest layer to the highest, are its \emph{probe trace}: the blue line in \cref{fig:notation}a (\cref{fig:trace} shows the traces of many solutions). The probes replace CHAIR's fixed read-out $s_r$ of \cref{sec:background}.

\lead{Step 2: from the trace to a probability.} As in CHAIR, the trace is summarised by a few numbers, here two. Its mean $\bar z$ over the $m$ layers (the dashed line in \cref{fig:notation}a) says how correct the solution looks on average. Its slope $\beta$, the slope of a straight line fitted to $z_r$ against $r$ (the grey line), says whether it looks more or less correct towards the last layer. A second logistic regression combines the two with statistics $u$ of the solution's token probabilities (the token-wise control of \cref{sec:background}; for solutions also the mean and minimum over the last eight tokens and the number of lines):
\begin{equation}
    \Pc = \sigma\bigl(\theta^\top [\,\bar z,\ \beta,\ u\,] + \theta_0\bigr),
    \label{eq:critic}
\end{equation}
where $\sigma$ is the logistic function and $\theta$, $\theta_0$ are fitted weights. $\Pc$ is the solution's score, written P(correct) in \cref{fig:overview}. Only the mean and the slope of the trace enter, so two traces with the same mean and slope get the same score. To keep this second step from seeing probe scores of solutions the probes were fitted on, the labelled questions are split into two halves, and each half is scored by probes fitted on the other.

\lead{Labels and cost.} In the main condition the labels come from the designed questions. In the comparison conditions of \cref{sec:experiments} they come from benchmark questions with known answers, graded in the same way (\V{r.n.train.min} to \V{r.n.train.max} questions per reasoning task, each with its greedy and eight sampled solutions). The scorer adds $m\,(d+1)$ probe weights, where $d$ is the width of the hidden state, and a logistic regression with fewer than fifteen. The states $h_r$ are computed anyway when the model writes the solution, so scoring it costs $m$ inner products.\footnote{In our experiments the outputs were stored first and their states read afterwards with one teacher-forced pass; with causal attention these are the states of the generating pass.}

\subsection{Choosing an answer on a new task}
\label{sec:method-select}

\ours{} does not change how the model decodes. On a new question the model writes $k = 8$ solutions by ordinary sampling, token by token and without the scorer (temperature 0.8; \cref{app:details}). The scorer is applied only when a solution is complete, and only to choose among the complete solutions (\cref{fig:overview}b).

Write $y_1, \dots, y_k$ for the $k$ solutions, $a_i$ for the final answer of $y_i$, and $\Pc(y_i)$ for its score from \cref{eq:critic}. Several solutions usually share an answer, so the $k$ solutions reach fewer distinct answers; $a$ stands for any one of these, while $a_i$ is the answer of one particular solution. Self-consistency~\cite{wang_selfconsistency_2023} gives every solution one vote and returns the answer with the most votes. \ours{} gives solution $y_i$ a vote of weight $\Pc(y_i)$ instead. The support of an answer $a$ is the total weight of the solutions that reached it,
\begin{equation}
    S(a) = \sum_{i=1}^{k} \Pc(y_i)\,\mathbf{1}[a_i = a],
    \qquad
    \hat a = \argmax_{a} S(a),
    \label{eq:vote}
\end{equation}
where $\mathbf{1}[a_i = a]$ is 1 if solution $y_i$ ends in answer $a$ and 0 otherwise, so the sum runs over exactly the solutions that agree on $a$, and $\hat a$ is the answer returned. {
\def\FigSamples{1/26.67/0.3035/0,2/14/0.0020/0,3/42/0.8689/1,4/14/0.3958/0,5/14/0.7105/0,6/42/0.8322/1,7/14/0.7670/0,8/42/0.5637/1}%
\expandafter\def\csname FigW1\endcsname{0.30}%
\expandafter\def\csname FigW2\endcsname{0.00}%
\expandafter\def\csname FigW3\endcsname{0.87}%
\expandafter\def\csname FigW4\endcsname{0.40}%
\expandafter\def\csname FigW5\endcsname{0.71}%
\expandafter\def\csname FigW6\endcsname{0.83}%
\expandafter\def\csname FigW7\endcsname{0.77}%
\expandafter\def\csname FigW8\endcsname{0.56}%
\def\FigGroups{14/4/1.8753/0/0.0020+0.3958+0.7105+0.7670,42/3/2.2648/1/0.8689+0.8322+0.5637,26.67/1/0.3035/0/0.3035}%
\def\FigRows{0/14/4/1.8753/0,1/42/3/2.2648/1,2/26.67/1/0.3035/0}%
\def\FigSegs{0/0.0000/0.0020,0/0.0020/0.3958,0/0.3978/0.7105,0/1.1083/0.7670,1/0.0000/0.8689,1/0.8689/0.8322,1/1.7011/0.5637,2/0.0000/0.3035}%
\def\FigChips{0/0/0/0.0020/0,0/1/0/0.3958/0,0/2/0/0.7105/0,0/3/0/0.7670/0,1/0/4/0.8689/1,1/1/4/0.8322/1,1/2/4/0.5637/1,2/0/7/0.3035/0}%
\def\FigHeads{0/14/4/0/1.8753/0,1/42/3/4/2.2648/1,2/26.67/1/7/0.3035/0}%
\def\FigMajority{14}\def\FigMajorityN{4}\def\FigMajoritySum{1.88}%
\def\FigWeighted{42}\def\FigWeightedN{3}\def\FigWeightedSum{2.26}%
\def\FigTrace{14/1.7610,16/1.7055,18/1.9094,20/1.4980,22/1.7036,24/1.4422,26/1.7573,28/3.4113}%
\def\FigTraceIndex{3}\def\FigTraceAnswer{42}\def\FigTraceW{0.87}%
\def\FigTraceMean{1.8985}\def\FigTraceSlope{0.1264}%
\def\FigLayerFirst{14}\def\FigLayerLast{28}%
\def\FigResults{target/3.25,other/2.58,designed/2.13,control/0.36,shuffled/-0.12}%
\def\FigResTarget{3.25}%
\def\FigResOther{2.58}%
\def\FigResDesigned{2.13}%
\def\FigResControl{0.36}%
\def\FigResShuffled{-0.12}%
\def\FigResDesignedLo{1.58}\def\FigResDesignedHi{2.68}\def\FigResCells{23}%
\def\FigResTxtTarget{+3.25}%
\def\FigResTxtOther{+2.58}%
\def\FigResTxtDesigned{+2.13}%
\def\FigResTxtControl{+0.36}%
\def\FigResTxtShuffled{\textendash0.12}%
In \cref{fig:overview}b and \cref{fig:notation}b the \FigWeightedN{} solutions that answer \$\FigWeighted{} have scores 0.87, 0.83 and 0.56, so $S(\$\FigWeighted) = \FigWeightedSum$; the \FigMajorityN{} solutions that answer \$\FigMajority{} have 0.00, 0.40, 0.71 and 0.77, so $S(\$\FigMajority) = \FigMajoritySum$. Majority voting returns \$\FigMajority{}, \ours{} returns \$\FigWeighted{}.} Setting every $\Pc(y_i)$ to 1 turns $S(a)$ into the vote count, so self-consistency is the special case of \cref{eq:vote} with equal weights. Ties go to the answer sampled first. Either rule can only return an answer that some solution reached, so the gain is bounded by how often a correct answer is among the $k$.

\section{Experiments}
\label{sec:experiments}

The experiments follow the three questions of the introduction. \Cref{sec:protocol} fixes what is compared and how; each later subsection answers one question and leads to the next.

\subsection{Protocol}
\label{sec:protocol}

\lead{Models, tasks and test solutions.} Four instruction-tuned models, Qwen2.5-0.5B, 1.5B and 3B and SmolLM2-1.7B~\cite{qwen25_2024,allal_smollm2_2025}, are evaluated on seven reasoning tasks in four families: arithmetic (GSM8K, SVAMP~\cite{cobbe_gsm8k_2021,patel_svamp_2021}), logic (ProofWriter and logical deduction~\cite{tafjord_proofwriter_2021,srivastava_bigbench_2023}), knowledge-dependent questions (StrategyQA and ARC-Challenge~\cite{geva_strategyqa_2021,clark_arc_2018}) and competition mathematics (MATH~\cite{hendrycks_math_2021}). The 23 model--task settings are those for which our earlier experiments had stored test solutions: seven each for the two smaller Qwen models, five for Qwen2.5-3B and four for SmolLM2-1.7B. Each setting has 300 to 500 test questions with eight sampled solutions each, and every method below selects among these same eight solutions.

\lead{How much there is to gain.} Majority voting is correct on 56.5\% of the test questions on average, while at least one of the eight solutions is correct on 82.2\% (\cref{tab:battery}, top). Any selection rule works inside this gap of about 26 points. The gap is narrowest on MATH (47.8\% against 61.4\%) and widest on logic (45.5\% against 84.4\%).

\begin{table}[!htb]
\centering\small
\setlength{\tabcolsep}{4pt}
\begin{tabular}{@{}lrrrrr@{}}\toprule
 & All (23) & Arithmetic (8) & Logic (5) & Knowledge (7) & MATH (3) \\ \midrule
\multicolumn{6}{@{}l}{\emph{Accuracy on the test questions (\%)}} \\
Majority vote of eight samples & 56.5 & 67.8 & 45.5 & 55.2 & 47.8 \\
Some sample correct (upper bound) & 82.2 & 84.3 & 84.4 & 87.0 & 61.4 \\ \midrule
\multicolumn{6}{@{}l}{\emph{Gain over majority vote (percentage points), by the questions the scorer is fitted on}} \\
Target-task labels & +3.25 & +4.75 & +3.95 & +1.89 & +1.25 \\
Other benchmarks & +2.58 & +3.77 & +3.15 & +1.57 & +0.83 \\
\textbf{Designed questions} & \textbf{+2.13} & \textbf{+3.38} & \textbf{+2.90} & \textbf{+0.82} & \textbf{+0.58} \\
\midrule
Derivation questions only & +2.08 & +3.64 & +2.60 & +0.54 & +0.67 \\
Recall questions only & +0.32 & +1.38 & 0.00 & +0.11 & -1.50 \\
Output-probability features only & +0.36 & +1.20 & +1.10 & +0.11 & -2.50 \\
Shuffled training labels & -0.12 & -0.34 & -1.15 & +0.89 & -0.17 \\
\bottomrule\end{tabular}

\caption{\textbf{Room for selection, and the gain of each source of fitting questions.} Top: accuracy of the majority vote of eight samples, and the share of test questions on which at least one sample is correct (the upper bound of any selection among them). Bottom: accuracy difference from majority voting on the same eight samples. The first three rows differ in the questions the scorer is fitted on; the last four are fitted on parts or variants of the designed questions. Parentheses: number of model--task settings. Intervals: \cref{fig:transfer}b.}
\label{tab:battery}
\end{table}

\lead{What is compared.} The model, the test solutions and the vote of \cref{eq:vote} are held fixed; only the questions on which the scorer is fitted change. \emph{Designed questions}: all 1,200 of them, one scorer per model, applied unchanged to all of that model's tasks. \emph{Target-task labels}: the task's own training questions, graded with their reference answers; this is the supervised reference point. \emph{Other benchmarks}: the training questions of the same model's other tasks, pooled; this asks whether real labelled data from different tasks does better than designed questions. Two controls keep the designed questions but remove one ingredient: the scorer restricted to its output-probability features (no hidden state), and the full scorer fitted on randomly permuted labels.

\lead{Statistics.} We report the paired accuracy difference from majority voting in percentage points, averaged with equal weight over settings. The 95\% intervals come from 2,000 bootstrap draws of test questions, resampled independently within each setting; they describe test-question uncertainty given the fitted scorers and the tasks included, not variation over other models or tasks. The models of one task share its test questions, and this correlation between settings is not modelled by the independent resampling. Intervals for the 17 single question types are not corrected for multiple comparisons. We read an interval that contains zero as no evidence of a gain.

\FloatBarrier
\subsection{Do designed questions transfer?}
\label{sec:rq1}

\begin{figure}[!htb]
\centering
\includegraphics[width=\linewidth]{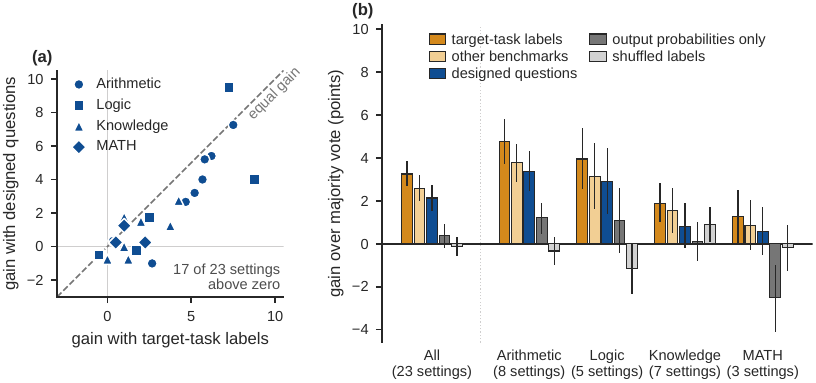}
\caption{\textbf{Do designed questions transfer?} Accuracy gain over majority voting on the same eight sampled solutions, in percentage points. (a)~Each of the 23 model--task settings: gain with the scorer fitted on designed questions against gain with the scorer fitted on labelled questions of the target task. (b)~Mean gain per task family for the three sources of fitting questions and for the two controls fitted on designed questions (output-probability features only; shuffled labels). Whiskers: 95\% bootstrap intervals over test questions. Colours, here and in \cref{fig:battery,fig:newtasks}: amber for scorers fitted on benchmark labels (dark: the target task, light: other tasks), blue for scorers fitted on designed questions, grey for the controls.}
\label{fig:transfer}
\end{figure}

A scorer fitted only on designed questions improves accuracy over majority voting by 2.13 points (95\% interval 1.55 to 2.69; \cref{tab:battery}). The gain does not come from a few settings: it is positive in 17 of the 23 (\cref{fig:transfer}a) and positive on average for every model, from 0.64 points for Qwen2.5-0.5B (4 of 7 settings) to 3.08 for Qwen2.5-3B (5 of 5). Both ingredients of the scorer are needed. With output-probability features alone, the same fitting questions give 0.36 points ($-0.18$ to 0.91), and with permuted labels the full scorer gives $-0.12$. The gain therefore comes from the hidden states, read with correct labels.

How does this compare with real labels? Fitted on the target task's own labelled questions, the scorer gains 3.25 points. Designed questions reach about two thirds of that, 1.12 points less ($-1.66$ to $-0.58$). Labelled questions from the model's other benchmarks gain 2.58 points, and their difference from designed questions, $0.45$ points ($-0.11$ to $1.00$), is within noise. Here generated questions do about as well as real labelled data from different tasks, without needing any. In \cref{fig:transfer}a most settings lie below the diagonal but follow it: where target labels help much, designed questions help too.

The gain differs by task family (\cref{fig:transfer}b). It is 3.38 points on arithmetic and 2.90 on logic, where the room for selection is large and the failures the designed questions sample, such as miscounting or a wrong step in a derivation, are the failures of the target tasks. On MATH it is 0.58 ($-0.50$ to 1.67); there the room is smallest and the solutions are longer and more varied than any designed question. On knowledge-dependent tasks it is 0.82 ($-0.18$ to 1.86), no larger than the 0.89 of the shuffled-label control, whose own interval (0.11 to 1.68) excludes zero. A reweighting unrelated to correctness thus helps on these tasks as much as the designed questions do, and we find no evidence of transfer there.

Designed questions transfer, then, but unevenly, and the set mixes questions that require derivation with questions that require recall. Which of them carry the transfer? And is it a few well-chosen types, or the set as a whole?

\FloatBarrier
\subsection{Which designed questions carry the transfer?}
\label{sec:rq2}

\lead{Derivation, not recall.} Fitted on the three derivation sets alone, the scorer gains 2.08 points, nearly the full 2.13. Fitted on the recall set alone, it gains 0.32 (\cref{tab:battery}), and only 0.11 on the knowledge-dependent tasks that recall questions might be expected to help. Whatever separates a wrongly recalled fact from a correct one, the probes do not learn it from these questions in a form that transfers. For Qwen2.5-3B there is also little to learn from: only 18\% of its recall questions are answered both ways (\cref{tab:battery-content}).

\begin{figure}[!htb]
\centering
\includegraphics[width=\linewidth]{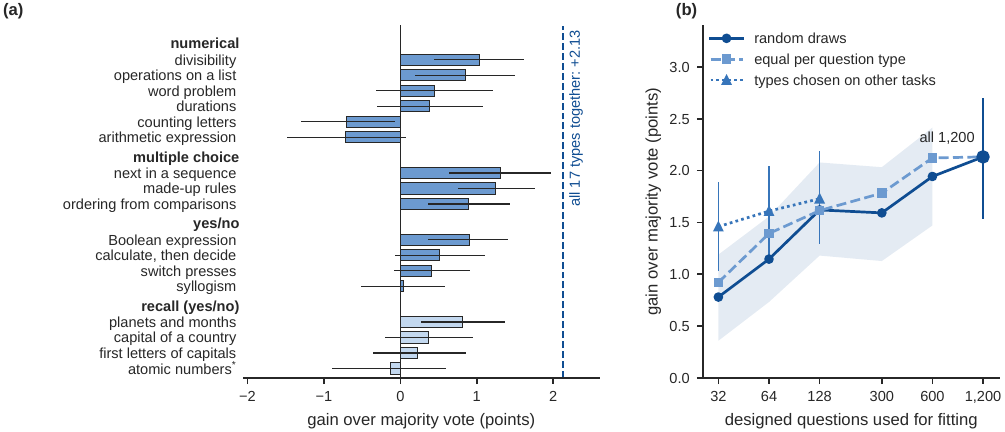}
\caption{\textbf{Which designed questions carry the transfer?} Accuracy gain over majority voting, in percentage points, averaged over the 23 settings. (a)~The scorer fitted on the questions of one type only (47 to 100 questions per model), with 95\% intervals; darker blue: types that require derivation, lighter blue: recall. Dashed: all 17 types together. $^{*}$Not fitted for Qwen2.5-3B, which answers 99.6\% of these solutions correctly (18 settings). (b)~Gain against the number of designed questions used for fitting, ten draws per point; the band (random draws) and the whiskers (types chosen on other tasks) are 95\% intervals. Every rule reaches the full set at 1,200 questions; \cref{tab:budget} gives all values.}
\label{fig:battery}
\end{figure}

\lead{No single type does the work.} Fitted on one question type at a time (\cref{fig:battery}a), the best types reach about half of the full set's gain: next in a sequence 1.31 points, made-up rules 1.24, divisibility 1.03. Two types are harmful on their own, counting letters ($-0.70$, interval $-1.29$ to $-0.08$) and arithmetic expressions ($-0.72$, $-1.47$ to 0.07). Nor is the ranking stable enough to exploit: choosing for each target task the single type with the largest gain on the other tasks yields 0.59 points. The whole set is worth far more than its best part.

\lead{How many questions.} If breadth matters more than any one type, the number of questions should matter. We refitted the scorer on subsets of the designed questions, with ten draws per rule and budget, and evaluated it on the same 23 settings (\cref{fig:battery}b). The gain grows steadily with the number of questions. With 128 random questions it is 1.62 points, 0.51 below the full set (0.14 to 0.89); 600 questions balanced over the 17 types match the full set ($-0.01$). Choosing the five types with the largest gains on other tasks helps only when questions are scarce: 0.68 points above random selection with 32 questions (0.46 to 0.90), 0.46 with 64, and 0.11 ($-0.13$ to 0.33) with 128. For a set of a few hundred questions, covering many kinds of derivation matters more than choosing among them.

Breadth raises a concern, however. The questions were designed by people who knew the target tasks, and some of their types resemble some of the targets; most obviously, a switch pressed by several people resembles a coin flipped by several people. If the transfer came from such near-copies, it would not carry over to tasks the questions were not designed around. We first check whether evaluation questions recur among the designed ones, and then test the concern in two ways.

\FloatBarrier
\subsection{Does the transfer extend beyond the tasks the questions were designed around?}
\label{sec:rq3}

\lead{No question is shared; structure is.} Three relations between designed and evaluation questions have to be kept apart. The first is a fact of the design: we knew the tasks when we chose the answer formats and the kinds of derivation (\cref{sec:battery}). The second is repetition, and as far as strings go it can be ruled out. We compared each of the \V{ov.fit} fitting questions with each of the \V{ov.test} distinct test questions of the seven tasks and of coin flipping, \V{ov.pairs} million pairs (\cref{app:overlap}). No pair is identical, with or without its numbers. Our criterion for a near-duplicate is met by \V{ov.near.pairs} pairs, and they involve a single test question: one MATH question shares the frame ``What is the remainder when \dots{} is divided by \dots'' with \V{ov.near.designed} designed questions, and asks for the remainder of a sum of two powers. The third relation is the same structure or content in different words, which a comparison of strings does not see, and it does exist. Coin-flip and switch questions share no run of more than three words, yet \V{ov.coin.twin} of the \V{ov.coin.n} coin-flip questions have, among the fitting questions, a switch question with the same starting state and the same sequence of changes. The designed word problems, orderings and rule questions are likewise of the kind that SVAMP and GSM8K, logical deduction and ProofWriter ask, and \V{ov.math.same} MATH questions call for an operation that a designed type asks for. We did not measure similarity of meaning. What bears on near-copies is therefore not the string comparison but the two tests that follow.

\begin{figure}[!htb]
\centering
\includegraphics[width=\linewidth]{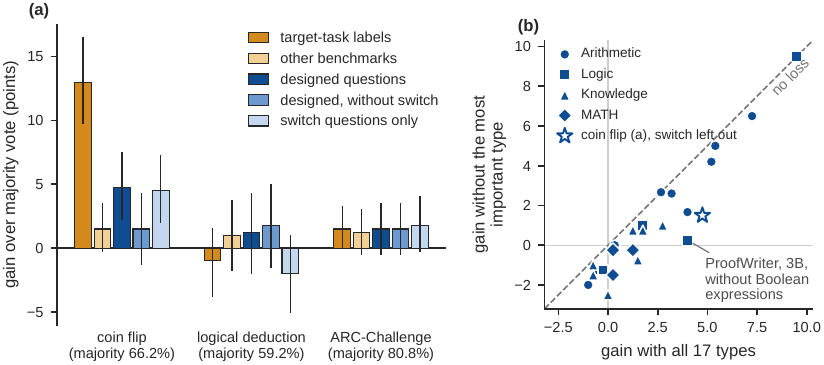}
\caption{\textbf{Does the transfer extend beyond the tasks the questions were designed around?} Accuracy gain over majority voting, in percentage points. (a)~Three tasks for Qwen2.5-3B whose solutions were generated after the 23 settings had been evaluated (400 test questions each; majority-vote accuracy below each task); the scorer fitted on the designed questions is applied unchanged. The two lighter blue bars: the scorer fitted without the switch questions, and on the switch questions alone. Whiskers: 95\% intervals. (b)~Each of the 23 settings: gain with all 17 types against gain without the one type whose removal costs most; on the dashed diagonal nothing is lost. Star: coin flipping from (a), with the switch type left out.}
\label{fig:newtasks}
\end{figure}

\lead{New tasks.} After the 23 settings had been evaluated, we generated solutions of Qwen2.5-3B on three tasks it had not been evaluated on, coin flipping, logical deduction and ARC-Challenge, and applied its scorer, fitted on the designed questions, unchanged (\cref{fig:newtasks}a). Only coin flipping is new to the study; the other two are among the tasks of \cref{sec:protocol} for the smaller models. On coin flipping it gains 4.75 points (2.25 to 7.50). On logical deduction (1.25; $-2.00$ to 4.25) and ARC-Challenge (1.50; $-0.50$ to 3.50) the intervals include zero. On these two tasks labelled questions of other benchmarks do no better (1.00 and 1.25), and on logical deduction neither do the task's own labels ($-1.00$).

The coin-flip gain has a clear source. Coin flipping asks whether a coin is still heads up after several people have flipped it or not, which is the structure of the designed switch questions. Without the switch type the gain falls to 1.50 ($-1.25$ to 4.25); with the switch type alone it is 4.50. The task's own labels give 13.0, so even the matching type recovers only about a third of what in-task supervision achieves.

\lead{Removing one type at a time.} On the original settings we asked the converse question: does any of them depend on one type? For each setting we refitted the scorer without each type in turn and took the largest loss (\cref{fig:newtasks}b). The median largest loss is 0.75 points. On GSM8K no single type costs more than 1.0 point for any model, and the largest gain in the study, 9.5 points on ProofWriter for Qwen2.5-1.5B, loses nothing. The exception is ProofWriter for Qwen2.5-3B, where 3.75 of its 4.0 points disappear without the Boolean-expression questions.

\lead{What this delimits.} Most of the transfer is not carried by a single type that copies a target; it survives the removal of each one. But a new task benefited clearly only when the designed questions happened to contain a type of its structure, and that type then accounted for nearly all of the gain. The evidence supports transfer to tasks whose failures the designed questions sample, and no further.

\FloatBarrier
\section{Limitations}
\label{sec:limitations}

\ours{} needs no labels of the target task, but it has costs and limits. Fitting takes 1,200 designed questions per model, each with one greedy and eight sampled solutions, and every model needs its own scorer. The scorer can only reorder answers that the model already samples, so its gain is bounded by the gap between majority voting and the best of eight (\cref{tab:battery}). Its transfer is uneven: clear on arithmetic and logic, small on MATH, absent on knowledge-dependent tasks, and on the settings added later clear only where one question type mirrors the task. The designed questions were written with the target tasks known. No test question recurs among them as a string, but several types share the structure of a task, and we did not measure how close the questions are in meaning (\cref{app:overlap}); how much such resemblance contributes is known only from leaving out one type at a time. The four models are small and come from two families. The supervision sources differ in the number and kind of their questions, so the comparisons measure what each source achieves under our protocol, not the causal effect of any template. The intervals reflect test-question uncertainty only. We evaluate the scorer by the answers it selects; whether its scores are calibrated probabilities was not tested.

The opening observation uses a known reference answer, a fixed answer cue and questions with two parseable competing answers. A number can appear as an intermediate quantity, and a cut inside a word or number can briefly change the readout. The diagnostic therefore measures when an answer becomes readable under this protocol, not when the model computes it (\cref{app:gold-prefix}). Experiments with target-task supervision on abstention, juries of models and alternative readouts are reported in \cref{app:extensions}.

\section{Conclusion}
\label{sec:conclusion}

While a small model reasons, its internal preference moves towards the answer it is about to give, right or wrong; on its own, that preference cannot guarantee a correct choice among disagreeing solutions. \ours{} instead fits a scorer with correctness labels, taken from questions whose answers a program computes. Across 23 model--task settings, a scorer fitted only on such questions improves majority voting by 2.13 points, about two thirds of the gain from target-task labels. The transfer is carried by questions that require derivation, and by their number more than by their choice. It is largest on arithmetic and logic, absent on knowledge-dependent tasks, and on settings added later clear only where the designed questions sample the task's own kind of failure. Writing more questions is cheap; knowing which failures a new task will produce, and therefore which questions to write, remains open.

\bibliographystyle{plainnat}
\bibliography{references}

@inproceedings{sun_chair_2025,
  title     = {{CHAIR} -- {C}lassifier of Hallucination as Improver},
  author    = {Sun, Ao},
  booktitle = {2025 International Joint Conference on Neural Networks (IJCNN)},
  pages     = {1--6},
  year      = {2025},
  note      = {arXiv:2501.02518}
}

@article{guo_hallutracer_2026,
  title   = {{HalluTracer}: {P}re-Decoding Truthfulness Prediction via Depth-Averaged Probe-Logit},
  author  = {Guo, Zhihao and Wu, Zonghan and Huo, Huan and Ye, DaYong and Zhang, Junwei and Yao, Weiran and Liu, Zhiwei and Wen, Qingsong and Shao, Yilei},
  journal = {arXiv preprint arXiv:2608.16353},
  year    = {2026}
}

@article{lilave_2025,
  title   = {Lightweight Latent Verifiers for Efficient Meta-Generation Strategies},
  author  = {Piotrowski, Bartosz and Drzewakowski, Witold and Staniszewski, Konrad and Mi{\l}o{\'s}, Piotr},
  journal = {arXiv preprint arXiv:2504.16760},
  year    = {2025}
}

@inproceedings{reprobe_2025,
  title     = {{ReProbe}: {E}fficient Test-Time Scaling of Multi-Step Reasoning by Probing Internal States of Large Language Models},
  author    = {Ni, Jingwei and Fadeeva, Ekaterina and Wu, Tianyi and Akhtar, Mubashara and Zhang, Jiaheng and Ash, Elliott and Leippold, Markus and Baldwin, Timothy and Ng, See-Kiong and Shelmanov, Artem and Sachan, Mrinmaya},
  booktitle = {Proceedings of the 64th Annual Meeting of the Association for Computational Linguistics (Volume 1: Long Papers)},
  pages     = {11667--11689},
  year      = {2026},
  note      = {arXiv:2511.06209}
}

@article{lens_2025,
  title   = {{LENS}: {L}earning Ensemble Confidence from Neural States for Multi-{LLM} Answer Integration},
  author  = {Guo, Jizhou},
  journal = {arXiv preprint arXiv:2507.23167},
  year    = {2025}
}

@inproceedings{slmmux_2025,
  title     = {{SLM-MUX}: {O}rchestrating Small Language Models for Reasoning},
  author    = {Wang, Chenyu and Wan, Zishen and Kang, Hao and Chen, Emma and Xie, Zhiqiang and Krishna, Tushar and Reddi, Vijay Janapa and Du, Yilun},
  booktitle = {International Conference on Learning Representations},
  year      = {2026},
  note      = {arXiv:2510.05077}
}

@inproceedings{orgad_llms_2025,
  title     = {{LLM}s Know More Than They Show: {O}n the Intrinsic Representation of {LLM} Hallucinations},
  author    = {Orgad, Hadas and Toker, Michael and Gekhman, Zorik and Reichart, Roi and Szpektor, Idan and Kotek, Hadas and Belinkov, Yonatan},
  booktitle = {International Conference on Learning Representations},
  year      = {2025},
  note      = {arXiv:2410.02707}
}

@inproceedings{azaria_internal_2023,
  title     = {The Internal State of an {LLM} Knows When It's Lying},
  author    = {Azaria, Amos and Mitchell, Tom},
  booktitle = {Findings of the Association for Computational Linguistics: EMNLP 2023},
  pages     = {967--976},
  year      = {2023},
  note      = {arXiv:2304.13734}
}

@inproceedings{gekhman_insideout_2025,
  title     = {Inside-Out: {H}idden Factual Knowledge in {LLM}s},
  author    = {Gekhman, Zorik and Ben David, Eyal and Orgad, Hadas and Ofek, Eran and Belinkov, Yonatan and Szpektor, Idan and Herzig, Jonathan and Reichart, Roi},
  booktitle = {Second Conference on Language Modeling},
  year      = {2025},
  note      = {arXiv:2503.15299}
}

@article{xi_probe_2026,
  title   = {From Hidden States to Stated Confidence: {S}elf-Distillation for Reasoning Models},
  author  = {Xi, Yadong and Zhang, Rongsheng and Lv, Tangjie and Luo, Ziyang and Zhao, Ruochen},
  journal = {arXiv preprint arXiv:2609.33290},
  note    = {Version 2; version 1 was titled ``Calibration, Not Answer Selection: Distilling Internal Confidence in Reasoning Models''},
  year    = {2026}
}

@inproceedings{tan_crossmodel_2025,
  title     = {Too Consistent to Detect: {A} Study of Self-Consistent Errors in {LLM}s},
  author    = {Tan, Hexiang and Sun, Fei and Liu, Sha and Su, Du and Cao, Qi and Chen, Xin and Wang, Jingang and Cai, Xunliang and Wang, Yuanzhuo and Shen, Huawei and Cheng, Xueqi},
  booktitle = {Proceedings of the 2025 Conference on Empirical Methods in Natural Language Processing},
  pages     = {4755--4765},
  year      = {2025},
  note      = {arXiv:2505.17656}
}

@inproceedings{janiak_illusion_2025,
  title     = {The Illusion of Progress: {R}e-evaluating Hallucination Detection in {LLM}s},
  author    = {Janiak, Denis and Binkowski, Jakub and Sawczyn, Albert and Gabrys, Bogdan and Shwartz-Ziv, Ravid and Kajdanowicz, Tomasz},
  booktitle = {Proceedings of the 2025 Conference on Empirical Methods in Natural Language Processing},
  year      = {2025},
  note      = {arXiv:2508.08285}
}

@inproceedings{dubanowska_fail_2025,
  title     = {Representation-based Broad Hallucination Detectors Fail to Generalize Out of Distribution},
  author    = {Dubanowska, Zuzanna and {\.Z}elaszczyk, Maciej and Brzozowski, Micha{\l} and Mandica, Paolo and Karpowicz, Micha{\l}},
  booktitle = {Findings of the Association for Computational Linguistics: EMNLP 2025},
  pages     = {17563--17575},
  year      = {2025},
  note      = {arXiv:2509.19372}
}

@inproceedings{zhang_rtuning_2024,
  title     = {{R-Tuning}: {I}nstructing Large Language Models to Say `{I} Don't Know'},
  author    = {Zhang, Hanning and Diao, Shizhe and Lin, Yong and Fung, Yi R. and Lian, Qing and Wang, Xingyao and Chen, Yangyi and Ji, Heng and Zhang, Tong},
  booktitle = {Proceedings of the 2024 Conference of the North American Chapter of the Association for Computational Linguistics: Human Language Technologies (Volume 1: Long Papers)},
  pages     = {7113--7139},
  year      = {2024},
  note      = {arXiv:2311.09677}
}

@article{belrose_tuned_2023,
  title   = {Eliciting Latent Predictions from Transformers with the Tuned Lens},
  author  = {Belrose, Nora and Ostrovsky, Igor and McKinney, Lev and Furman, Zach and Smith, Logan and Halawi, Danny and Biderman, Stella and Steinhardt, Jacob},
  journal = {arXiv preprint arXiv:2303.08112},
  year    = {2023}
}

@inproceedings{wang_selfconsistency_2023,
  title     = {Self-Consistency Improves Chain of Thought Reasoning in Language Models},
  author    = {Wang, Xuezhi and Wei, Jason and Schuurmans, Dale and Le, Quoc and Chi, Ed and Narang, Sharan and Chowdhery, Aakanksha and Zhou, Denny},
  booktitle = {International Conference on Learning Representations},
  year      = {2023},
  note      = {arXiv:2203.11171}
}

@inproceedings{aggarwal_adaptive_2023,
  title     = {Let's Sample Step by Step: {Adaptive-Consistency} for Efficient Reasoning and Coding with {LLM}s},
  author    = {Aggarwal, Pranjal and Madaan, Aman and Yang, Yiming and {Mausam}},
  booktitle = {Proceedings of the 2023 Conference on Empirical Methods in Natural Language Processing},
  pages     = {12375--12396},
  year      = {2023},
  note      = {arXiv:2305.11860}
}

@inproceedings{kuhn_semantic_2023,
  title     = {Semantic Uncertainty: {L}inguistic Invariances for Uncertainty Estimation in Natural Language Generation},
  author    = {Kuhn, Lorenz and Gal, Yarin and Farquhar, Sebastian},
  booktitle = {International Conference on Learning Representations},
  year      = {2023},
  note      = {arXiv:2302.09664}
}

@article{farquhar_semantic_2024,
  title   = {Detecting hallucinations in large language models using semantic entropy},
  author  = {Farquhar, Sebastian and Kossen, Jannik and Kuhn, Lorenz and Gal, Yarin},
  journal = {Nature},
  volume  = {630},
  number  = {8017},
  pages   = {625--630},
  year    = {2024}
}

@inproceedings{hu_lora_2022,
  title     = {{LoRA}: {L}ow-Rank Adaptation of Large Language Models},
  author    = {Hu, Edward J. and Shen, Yelong and Wallis, Phillip and Allen-Zhu, Zeyuan and Li, Yuanzhi and Wang, Shean and Wang, Lu and Chen, Weizhu},
  booktitle = {International Conference on Learning Representations},
  year      = {2022},
  note      = {arXiv:2106.09685}
}

@inproceedings{chen_xgboost_2016,
  title     = {{XGBoost}: {A} Scalable Tree Boosting System},
  author    = {Chen, Tianqi and Guestrin, Carlos},
  booktitle = {Proceedings of the 22nd ACM SIGKDD International Conference on Knowledge Discovery and Data Mining},
  pages     = {785--794},
  year      = {2016},
  note      = {arXiv:1603.02754}
}

@incollection{platt_probabilistic_1999,
  title     = {Probabilistic Outputs for Support Vector Machines and Comparisons to Regularized Likelihood Methods},
  author    = {Platt, John C.},
  booktitle = {Advances in Large Margin Classifiers},
  editor    = {Smola, Alexander J. and Bartlett, Peter and Sch{\"o}lkopf, Bernhard and Schuurmans, Dale},
  publisher = {MIT Press},
  pages     = {61--74},
  year      = {2000}
}

@inproceedings{he_deberta_2021,
  title     = {{DeBERTa}: {D}ecoding-enhanced {BERT} with Disentangled Attention},
  author    = {He, Pengcheng and Liu, Xiaodong and Gao, Jianfeng and Chen, Weizhu},
  booktitle = {International Conference on Learning Representations},
  year      = {2021},
  note      = {arXiv:2006.03654}
}

@article{cobbe_gsm8k_2021,
  title   = {Training Verifiers to Solve Math Word Problems},
  author  = {Cobbe, Karl and Kosaraju, Vineet and Bavarian, Mohammad and Chen, Mark and Jun, Heewoo and Kaiser, Lukasz and Plappert, Matthias and Tworek, Jerry and Hilton, Jacob and Nakano, Reiichiro and Hesse, Christopher and Schulman, John},
  journal = {arXiv preprint arXiv:2110.14168},
  year    = {2021}
}

@inproceedings{patel_svamp_2021,
  title     = {Are {NLP} Models really able to Solve Simple Math Word Problems?},
  author    = {Patel, Arkil and Bhattamishra, Satwik and Goyal, Navin},
  booktitle = {Proceedings of the 2021 Conference of the North American Chapter of the Association for Computational Linguistics: Human Language Technologies},
  pages     = {2080--2094},
  year      = {2021},
  note      = {arXiv:2103.07191}
}

@article{geva_strategyqa_2021,
  title   = {Did {A}ristotle Use a Laptop? {A} Question Answering Benchmark with Implicit Reasoning Strategies},
  author  = {Geva, Mor and Khashabi, Daniel and Segal, Elad and Khot, Tushar and Roth, Dan and Berant, Jonathan},
  journal = {Transactions of the Association for Computational Linguistics},
  volume  = {9},
  pages   = {346--361},
  year    = {2021},
  note    = {arXiv:2101.02235}
}

@article{clark_arc_2018,
  title   = {Think you have Solved Question Answering? {T}ry {ARC}, the {AI2} Reasoning Challenge},
  author  = {Clark, Peter and Cowhey, Isaac and Etzioni, Oren and Khot, Tushar and Sabharwal, Ashish and Schoenick, Carissa and Tafjord, Oyvind},
  journal = {arXiv preprint arXiv:1803.05457},
  year    = {2018}
}

@inproceedings{hendrycks_math_2021,
  title     = {Measuring Mathematical Problem Solving With the {MATH} Dataset},
  author    = {Hendrycks, Dan and Burns, Collin and Kadavath, Saurav and Arora, Akul and Basart, Steven and Tang, Eric and Song, Dawn and Steinhardt, Jacob},
  booktitle = {Proceedings of the Neural Information Processing Systems Track on Datasets and Benchmarks},
  volume    = {1},
  year      = {2021},
  note      = {arXiv:2103.03874}
}

@inproceedings{tafjord_proofwriter_2021,
  title     = {{ProofWriter}: {G}enerating Implications, Proofs, and Abductive Statements over Natural Language},
  author    = {Tafjord, Oyvind and Dalvi Mishra, Bhavana and Clark, Peter},
  booktitle = {Findings of the Association for Computational Linguistics: ACL-IJCNLP 2021},
  pages     = {3621--3634},
  year      = {2021},
  note      = {arXiv:2012.13048}
}

@article{srivastava_bigbench_2023,
  title   = {Beyond the Imitation Game: {Q}uantifying and extrapolating the capabilities of language models},
  author  = {Srivastava, Aarohi and Rastogi, Abhinav and Rao, Abhishek and Shoeb, Abu Awal Md and Abid, Abubakar and Fisch, Adam and Brown, Adam R. and Santoro, Adam and Gupta, Aditya and Garriga-Alonso, Adri{\`a} and others},
  journal = {Transactions on Machine Learning Research},
  year    = {2023},
  note    = {arXiv:2206.04615}
}

@inproceedings{joshi_triviaqa_2017,
  title     = {{TriviaQA}: {A} Large Scale Distantly Supervised Challenge Dataset for Reading Comprehension},
  author    = {Joshi, Mandar and Choi, Eunsol and Weld, Daniel S. and Zettlemoyer, Luke},
  booktitle = {Proceedings of the 55th Annual Meeting of the Association for Computational Linguistics (Volume 1: Long Papers)},
  pages     = {1601--1611},
  year      = {2017},
  note      = {arXiv:1705.03551}
}

@article{kwiatkowski_nq_2019,
  title   = {{Natural Questions}: {A} Benchmark for Question Answering Research},
  author  = {Kwiatkowski, Tom and Palomaki, Jennimaria and Redfield, Olivia and Collins, Michael and Parikh, Ankur and Alberti, Chris and Epstein, Danielle and Polosukhin, Illia and Devlin, Jacob and Lee, Kenton and others},
  journal = {Transactions of the Association for Computational Linguistics},
  volume  = {7},
  year    = {2019}
}

@inproceedings{lee_orqa_2019,
  title     = {Latent Retrieval for Weakly Supervised Open Domain Question Answering},
  author    = {Lee, Kenton and Chang, Ming-Wei and Toutanova, Kristina},
  booktitle = {Proceedings of the 57th Annual Meeting of the Association for Computational Linguistics},
  pages     = {6086--6096},
  year      = {2019},
  note      = {arXiv:1906.00300}
}

@inproceedings{mallen_popqa_2023,
  title     = {When Not to Trust Language Models: {I}nvestigating Effectiveness of Parametric and Non-Parametric Memories},
  author    = {Mallen, Alex and Asai, Akari and Zhong, Victor and Das, Rajarshi and Khashabi, Daniel and Hajishirzi, Hannaneh},
  booktitle = {Proceedings of the 61st Annual Meeting of the Association for Computational Linguistics (Volume 1: Long Papers)},
  pages     = {9802--9822},
  year      = {2023},
  note      = {arXiv:2212.10511}
}

@inproceedings{berant_webq_2013,
  title     = {Semantic Parsing on {F}reebase from Question-Answer Pairs},
  author    = {Berant, Jonathan and Chou, Andrew and Frostig, Roy and Liang, Percy},
  booktitle = {Proceedings of the 2013 Conference on Empirical Methods in Natural Language Processing},
  pages     = {1533--1544},
  year      = {2013}
}

@inproceedings{welbl_sciq_2017,
  title     = {Crowdsourcing Multiple Choice Science Questions},
  author    = {Welbl, Johannes and Liu, Nelson F. and Gardner, Matt},
  booktitle = {Proceedings of the 3rd Workshop on Noisy User-generated Text},
  pages     = {94--106},
  year      = {2017},
  note      = {arXiv:1707.06209}
}

@article{qwen25_2024,
  title   = {{Qwen2.5} Technical Report},
  author  = {{Qwen} and Yang, An and Yang, Baosong and Zhang, Beichen and Hui, Binyuan and Zheng, Bo and Yu, Bowen and Li, Chengyuan and Liu, Dayiheng and Huang, Fei and others},
  journal = {arXiv preprint arXiv:2412.15115},
  year    = {2024}
}

@inproceedings{allal_smollm2_2025,
  title     = {{SmolLM2}: {W}hen {S}mol Goes Big --- Data-Centric Training of a Fully Open Small Language Model},
  author    = {Ben Allal, Loubna and Lozhkov, Anton and Bakouch, Elie and Mart{\'\i}n Bl{\'a}zquez, Gabriel and Penedo, Guilherme and Tunstall, Lewis and Marafioti, Andr{\'e}s and Piqueres Lajar{\'\i}n, Agust{\'\i}n and Kydl{\'\i}{\v{c}}ek, Hynek and Srivastav, Vaibhav and others},
  booktitle = {Second Conference on Language Modeling},
  year      = {2025},
  note      = {arXiv:2502.02737}
}

@article{llama3_2024,
  title   = {The {L}lama 3 Herd of Models},
  author  = {Grattafiori, Aaron and Dubey, Abhimanyu and Jauhri, Abhinav and Pandey, Abhinav and Kadian, Abhishek and Al-Dahle, Ahmad and Letman, Aiesha and Mathur, Akhil and Schelten, Alan and Vaughan, Alex and others},
  journal = {arXiv preprint arXiv:2407.21783},
  year    = {2024}
}

@inproceedings{chuang_dola_2024,
  title     = {{DoLa}: {D}ecoding by Contrasting Layers Improves Factuality in Large Language Models},
  author    = {Chuang, Yung-Sung and Xie, Yujia and Luo, Hongyin and Kim, Yoon and Glass, James and He, Pengcheng},
  booktitle = {International Conference on Learning Representations},
  year      = {2024}
}

@article{kadavath_language_2022,
  title   = {Language Models (Mostly) Know What They Know},
  author  = {Kadavath, Saurav and Conerly, Tom and Askell, Amanda and Henighan, Tom and Drain, Dawn and Perez, Ethan and Schiefer, Nicholas and Hatfield-Dodds, Zac and DasSarma, Nova and Tran-Johnson, Eli and Johnston, Scott and El-Showk, Sheer and Jones, Andy and Elhage, Nelson and Hume, Tristan and Chen, Anna and Bai, Yuntao and Bowman, Sam and Fort, Stanislav and Ganguli, Deep and Hernandez, Danny and Jacobson, Josh and Kernion, Jackson and Kravec, Shauna and Lovitt, Liane and Ndousse, Kamal and Olsson, Catherine and Ringer, Sam and Amodei, Dario and Brown, Tom and Clark, Jack and Joseph, Nicholas and Mann, Ben and McCandlish, Sam and Olah, Chris and Kaplan, Jared},
  journal = {arXiv preprint arXiv:2207.05221},
  year    = {2022}
}

@inproceedings{lin_truthfulqa_2022,
  title     = {{TruthfulQA}: {M}easuring How Models Mimic Human Falsehoods},
  author    = {Lin, Stephanie and Hilton, Jacob and Evans, Owain},
  booktitle = {Proceedings of the 60th Annual Meeting of the Association for Computational Linguistics},
  year      = {2022}
}

@inproceedings{hendrycks_measuring_2021,
  title     = {Measuring Massive Multitask Language Understanding},
  author    = {Hendrycks, Dan and Burns, Collin and Basart, Steven and Zou, Andy and Mazeika, Mantas and Song, Dawn and Steinhardt, Jacob},
  booktitle = {International Conference on Learning Representations},
  year      = {2021}
}

@article{jiang_mistral_2023,
  title   = {Mistral {7B}},
  author  = {Jiang, Albert Q. and Sablayrolles, Alexandre and Mensch, Arthur and Bamford, Chris and Chaplot, Devendra Singh and de las Casas, Diego and Bressand, Florian and Lengyel, Gianna and Lample, Guillaume and Saulnier, Lucile and Lavaud, L{\'e}lio Renard and Lachaux, Marie-Anne and Stock, Pierre and Le Scao, Teven and Lavril, Thibaut and Wang, Thomas and Lacroix, Timoth{\'e}e and El Sayed, William},
  journal = {arXiv preprint arXiv:2310.06825},
  year    = {2023}
}

@inproceedings{sun_arithmetic_probes,
  title     = {Probing for Arithmetic Errors in Language Models},
  author    = {Sun, Yucheng and Stolfo, Alessandro and Sachan, Mrinmaya},
  booktitle = {Proceedings of the 2025 Conference on Empirical Methods in Natural Language Processing},
  year      = {2025},
  doi       = {10.18653/v1/2025.emnlp-main.411},
  note      = {arXiv:2507.12379}
}

@inproceedings{bao_truth_geometry,
  title     = {Probing the Geometry of Truth: {C}onsistency and Generalization of Truth Directions in {LLM}s Across Logical Transformations and Question Answering Tasks},
  author    = {Bao, Yuntai and Zhang, Xuhong and Du, Tianyu and Zhao, Xinkui and Feng, Zhengwen and Peng, Hao and Yin, Jianwei},
  booktitle = {Findings of the Association for Computational Linguistics: ACL 2025},
  pages     = {682--700},
  year      = {2025},
  doi       = {10.18653/v1/2025.findings-acl.38},
  note      = {arXiv:2506.00823}
}

@inproceedings{lover,
  title     = {Logic-Regularized Verifier Elicits Reasoning from {LLM}s},
  author    = {Wang, Xinyu and Sun, Changzhi and Cheng, Lian and Wu, Yuanbin and Zhang, Dell and Wang, Xiaoling and Li, Xuelong},
  booktitle = {Proceedings of the 63rd Annual Meeting of the Association for Computational Linguistics (Volume 1: Long Papers)},
  pages     = {32617--32630},
  year      = {2025},
  doi       = {10.18653/v1/2025.acl-long.1567},
  note      = {arXiv:2605.05893}
}

@inproceedings{pacchiardi_questions,
  title     = {How to Catch an {AI} Liar: {L}ie Detection in Black-Box {LLM}s by Asking Unrelated Questions},
  author    = {Pacchiardi, Lorenzo and Chan, Alex J. and Mindermann, S{\"o}ren and Moscovitz, Ilan and Pan, Alexa Y. and Gal, Yarin and Evans, Owain and Brauner, Jan},
  booktitle = {International Conference on Learning Representations},
  year      = {2024},
  note      = {arXiv:2309.15840}
}

@misc{lanham_faithfulness,
      title={Measuring Faithfulness in Chain-of-Thought Reasoning},
      author={Tamera Lanham and Anna Chen and Ansh Radhakrishnan and Benoit Steiner and Carson Denison and Danny Hernandez and Dustin Li and Esin Durmus and Evan Hubinger and Jackson Kernion and Kamilė Lukošiūtė and Karina Nguyen and Newton Cheng and Nicholas Joseph and Nicholas Schiefer and Oliver Rausch and Robin Larson and Sam McCandlish and Sandipan Kundu and Saurav Kadavath and Shannon Yang and Thomas Henighan and Timothy Maxwell and Timothy Telleen-Lawton and Tristan Hume and Zac Hatfield-Dodds and Jared Kaplan and Jan Brauner and Samuel R. Bowman and Ethan Perez},
      year={2023},
      eprint={2307.13702},
      archivePrefix={arXiv},
      primaryClass={cs.AI},
      url={https://arxiv.org/abs/2307.13702},
}

@misc{yoon_pacr,
      title={{PACR}: {P}rogressively Ascending Confidence Reward for {LLM} Reasoning},
      author={Eunseop Yoon and Hee Suk Yoon and Jaehyun Jang and SooHwan Eom and Qi Dai and Chong Luo and Mark A. Hasegawa-Johnson and Chang D. Yoo},
      year={2025},
      eprint={2510.22255},
      archivePrefix={arXiv},
      primaryClass={cs.AI},
      url={https://arxiv.org/abs/2510.22255},
}

@misc{li_performative,
      title={When Reasoning Traces Become Performative: Step-Level Evidence that Chain-of-Thought Is an Imperfect Oversight Channel},
      author={Wenkai Li and Fan Yang and Ananya Hazarika and Shaunak A. Mehta and Koichi Onoue},
      year={2026},
      eprint={2605.11746},
      archivePrefix={arXiv},
      primaryClass={cs.AI},
      url={https://arxiv.org/abs/2605.11746},
}

@inproceedings{alain_probes,
  title     = {Understanding Intermediate Layers Using Linear Classifier Probes},
  author    = {Alain, Guillaume and Bengio, Yoshua},
  booktitle = {International Conference on Learning Representations (Workshop Track)},
  year      = {2017},
  note      = {arXiv:1610.01644}
}

\clearpage
\appendix

\section{Experimental Details}
\label{app:details}

\begin{table}[H]
\centering\footnotesize
\setlength{\tabcolsep}{4pt}
\begin{tabular}{@{}rrrrrrr@{}}\toprule
Questions & Random & Type-balanced & Mixed outcome & Balanced, mixed & Cross-task types & Cross-task $-$ random \\ \midrule
32 & +0.78 & +0.92 & +0.86 & +1.04 & +1.46 & +0.68 [+0.46, +0.90] \\
64 & +1.15 & +1.39 & +1.41 & +1.25 & +1.61 & +0.46 [+0.26, +0.67] \\
128 & +1.62 & +1.61 & +1.54 & +1.62 & +1.73 & +0.11 [-0.13, +0.33] \\
300 & +1.59 & +1.78 & +1.76 & +1.70 & -- & -- \\
600 & +1.94 & +2.12 & +2.02 & +1.99 & -- & -- \\
\midrule
1200 & \multicolumn{5}{c}{all designed questions: +2.13 [+1.55, +2.69]} & \\
\bottomrule\end{tabular}

\caption{\textbf{Fitting the scorer on fewer designed questions.} Accuracy difference in percentage points from majority voting, averaged over the 23 settings of \cref{tab:battery} and over ten random draws per budget. Random: uniform over the 1,200 designed questions. Type-balanced: equal numbers from each of the 17 types. Mixed outcome: questions whose nine stored solutions include both correct and wrong ones. Cross-task types: the five types with the largest mean single-type gain on the other target tasks, chosen separately for each target task (evaluated up to 128 questions). Last column: paired difference with a 95\% interval over test questions.}
\label{tab:budget}
\end{table}

\paragraph{Models and precision.} All models are loaded from their public checkpoints and kept frozen; models below 4B parameters run in 32-bit floating point, larger ones in 16-bit. Read-outs follow CHAIR's convention: read-out $r$ is the output of block $r$ before the final normalisation. \Cref{tab:models} lists the read-outs.

\begin{table}[H]
    \centering
    \footnotesize
    \begin{tabular}{@{}l c c l c@{}}
    \toprule
    Model & Layers $L$ & Width $d$ & Layers read by the scorer & $m$ \\
    \midrule
    Qwen2.5-0.5B-Instruct & 24 & 896 & 12, 14, \dots, 24 & 7 \\
    Qwen2.5-1.5B-Instruct & 28 & 1536 & 14, 16, \dots, 28 & 8 \\
    SmolLM2-1.7B-Instruct & 24 & 2048 & 12, 14, \dots, 24 & 7 \\
    Qwen2.5-3B-Instruct & 36 & 2048 & 18, 20, \dots, 36 & 10 \\
    Qwen2.5-7B-Instruct & 28 & 3584 & 14, 16, \dots, 28 & 8 \\
    Llama-3-8B-Instruct & 32 & 4096 & 16, 18, \dots, 32 & 9 \\
    \bottomrule
    \end{tabular}
    \caption{Models and the $m$ layers whose states the scorer reads (the read-outs; from the model configurations).}
    \label{tab:models}
\end{table}

\paragraph{Factual QA.} Questions are a random sample of the validation or test split of each dataset (TriviaQA: 1500 questions for Qwen2.5-0.5B and 1.5B, 1000 for Qwen2.5-3B and 999 for SmolLM2-1.7B; NQ: 1000, and 929 for SmolLM2-1.7B; PopQA: 1000; all three: 600 for Qwen2.5-7B and Llama-3-8B; WebQuestions and SciQ: 991 and 999). The prompt is the instruction ``Answer each question with a short phrase.'', five question--answer demonstrations and the question; the greedy answer is cut at the first line break (at most 24 tokens). An answer counts as correct if, after lower-casing and removal of punctuation and articles, a gold alias equals it or occurs in it as a whole phrase. Ten further answers are sampled at temperature 1.0 for the semantic-entropy baseline only. For the judge labels, Llama-3-8B-Instruct and Mistral-7B-Instruct grade every greedy answer against the gold aliases.

\paragraph{Reasoning.} The prompt asks for a step-by-step solution with each step on its own line and a final line ``The answer is \dots''; it is wrapped in the model's chat template. One greedy and eight sampled solutions are generated per question (temperature 0.8, nucleus 0.95 and the top-$k$ of the model's generation configuration, 20 for the Qwen models; at most 300 new tokens, 500 for ProofWriter and logical deduction and 768 for MATH). The fitting questions come from the training split and the test questions from the test split of each dataset. The answer of a solution is the number, option letter or yes/no that follows ``answer is''. Ties in a vote go to the answer that was sampled first.

\paragraph{Critic.} Probes: logistic regression on standardised states with inverse regularisation strength $C = 0.01$ and balanced class weights. Second stage: logistic regression ($C = 1$, balanced class weights) on the standardised trace mean, trace slope and output statistics. Probes are cross-fitted in two folds of questions. For the jury, each member's critic is fitted and calibrated on the fitting half of the questions that all members answered.

\paragraph{Abstention vector.} Steering vectors at blocks $L/2$, $L/2 + L/8$ and $L/2 + L/4$, added from the last prompt token onward; trained for four epochs (Adam, learning rate $10^{-3}$) on the training answers that the gate rejects, with a loss that prefers ``I don't know.'' to the greedy answer and maximises its per-token likelihood.

\paragraph{HalluTracer-style detector\re{}.} From the description in~\cite{guo_hallutracer_2026}: at the last prompt token we take the output of every attention head before the output projection, fit one $\ell_2$-regularised logistic probe per head, keep for each layer the head with the best AUROC on held-out halves of the fitting questions, average the logits of the kept probes over the layers, and calibrate the average with a logistic regression. The paper uses three bootstrap resamples to choose the head; we use two halves. Its datasets (HaluEval2, TrueFalse, HELM, TruthfulQA) and models (7B to 32B) differ from ours.

\paragraph{LiLaVe-style verifier\re{}.} From the description in~\cite{lilave_2025}: the hidden states of layers $-1, -2, -4, -8, -16$ at the last 16 tokens of a solution; one XGBoost classifier per layer and token (learning rate 0.1, 30 rounds, depth 5), trained on single states with the correctness of the whole solution as the label; the 80 probabilities are averaged. Where the paper leaves a choice open we chose as follows: one model per (layer, token) instead of one model for all; depth 5 where the paper gives both 5 and 10. The fitting data are the solutions of our \V{r.n.train.min} to \V{r.n.train.max} fitting questions, fewer questions than the paper describes. On GSM8K with Qwen2.5-0.5B this verifier reaches an AUROC of \V{c.gsm8k.q05.auroc.lilave}, comparable to what the LiLaVe paper reports for small models on that dataset; this does not validate the other settings.

\paragraph{The in-task reader example of \cref{fig:trace}.} It is the first GSM8K test problem, in the stored order, for which a wrong answer has strictly more votes than the correct one among the eight samples of Qwen2.5-1.5B, at least two samples are correct, and the trace-weighted vote is right. The problem reads: ``\V{ex.question}'' (gold answer \V{ex.gold}).

\section{Do designed questions recur among the evaluation questions?}
\label{app:overlap}

\Cref{sec:rq3} separates three relations between the designed questions and the evaluation questions: that the designers knew the tasks, that a designed question repeats an evaluation question, and that the two share structure or content in different words. This appendix documents the second and shows, on the cases we could check, what the third looks like.

\paragraph{What is compared.} On one side are the \V{ov.fit} designed questions on which every scorer is fitted (\V{ov.fit.distinct} after the normalisation below, which makes two Boolean expressions that differ only in their brackets coincide). On the other side are the test questions of the 23 settings and of the three settings added later: \V{ov.test} distinct questions in \V{ov.tasks} tasks, since the models evaluated on a task share its test questions (\cref{tab:overlap}). Both are taken from the files that store the model's solutions, so they are the questions as the model received them, including the line of options and the instruction we append to ProofWriter and coin-flip questions. Every fitting question is compared with every test question, \V{ov.pairs} million pairs.

\paragraph{Rules.} A question is reduced to its words and numbers in lower case. Punctuation, brackets and operators are dropped, which can only add matches. Two questions are \emph{identical} if these sequences are equal, and have the \emph{same template} if they are equal once every number is replaced by a placeholder. They are \emph{near-duplicates} if their sets of three-word sequences (3-grams, numbers replaced) have a Jaccard similarity of at least 0.5, or if at least 80\% of the 3-grams of the shorter question, which must have five or more, occur in the other. The thresholds were set before the pairs were inspected. For each test question we also report the longest run of consecutive words, numbers replaced, that it shares with any designed question.

\begin{table}[H]
\centering\footnotesize
\setlength{\tabcolsep}{2.5pt}
\begin{tabular}{@{}lrrrrrrrl@{}}\toprule
 & Test & & Same & Near- & Largest 3-gram & Longest & No 3-gram & Type of the nearest \\
Task & questions & Identical & template & duplicate & Jaccard & shared run & shared (\%) & designed question \\ \midrule
GSM8K & 500 & 0 & 0 & 0 & 0.09 & 8 & 63 & operations on a list \\
SVAMP & 300 & 0 & 0 & 0 & 0.15 & 6 & 79 & word problem \\
ProofWriter & 400 & 0 & 0 & 0 & 0.04 & 3 & 0 & Boolean expression \\
Logical deduction & 400 & 0 & 0 & 0 & 0.05 & 6 & 48 & ordering from comparisons \\
StrategyQA & 400 & 0 & 0 & 0 & 0.08 & 4 & 99 & durations \\
ARC-Challenge & 400 & 0 & 0 & 0 & 0.28 & 9 & 88 & next in a sequence \\
MATH & 400 & 0 & 0 & 1 & 0.64 & 12 & 44 & divisibility \\
Coin flipping & 400 & 0 & 0 & 0 & 0.02 & 3 & 0 & switch presses \\
\midrule
All & 3,200 & 0 & 0 & 1 & & & & \\
\bottomrule\end{tabular}

\caption{\textbf{No test question recurs among the designed questions as a string.} Each of the \V{ov.fit} fitting questions against each distinct test question of a task; the models evaluated on a task share its test questions. Identical, same template, near-duplicate: number of test questions with at least one such designed question, by the rules in the text; the one MATH question is matched by \V{ov.near.designed} designed questions. Largest 3-gram Jaccard and longest shared run (in words, numbers replaced): maximum over all pairs of the task. No 3-gram shared: test questions that have no three-word sequence in common with any designed question. Last column: the type of the designed question in the pair with the largest 3-gram Jaccard.}
\label{tab:overlap}
\end{table}

\paragraph{Result.} No test question is identical to a designed question, and none has the template of one (\cref{tab:overlap}). One test question has near-duplicates by our rule, and it has \V{ov.near.designed} of them. The MATH question ``What is the remainder when $129^{34}+96^{38}$ is divided by $11$?'' is matched by every fitting question of the form ``What is the remainder when 64268 is divided by 3?''; these \V{ov.near.designed} questions differ only in their two numbers, which gives \V{ov.near.pairs} pairs, each with a 3-gram Jaccard of \V{ov.near.j3}. The pairs share a frame; the MATH question needs modular arithmetic on powers, each designed one a single division. Outside MATH the largest similarity is \V{ov.other.j3}, between an ARC-Challenge question and a designed sequence question that share only their four numeric options. The longest shared runs, up to \V{ov.run.max} words with the numbers replaced, are of this kind: a series of numbers (a list of quiz scores in GSM8K, an arithmetic expression in MATH), the line of options, or a stock phrase of word problems such as ``How many apples does \dots{} have''. Including the \V{ov.heldout} held-out designed questions, which no scorer is fitted on, leaves the three counts of \cref{tab:overlap} unchanged; the same MATH question is then matched by \V{ov.all.near.designed} designed questions of that form.

\paragraph{What the comparison does not see.} It compares strings. A question that asks the same thing in other words passes it, and we computed no similarity of meaning, for example from sentence embeddings. Finding near-duplicates for a single test question is therefore not evidence that no other test question resembles a designed one. Three checks show how much resemblance there is where we could look for it.

\emph{The same instance in other words.} A coin-flip question states that a coin is heads up and, for each of four people, whether that person flips it. A switch question states whether a lamp is on and, for each of four, six or eight people, whether that person presses its switch. Reduced to the starting state and the sequence of changes, \V{ov.coin.twin} of the \V{ov.coin.n} coin-flip test questions coincide with one of the \V{ov.coin.switch.four} four-person questions among the \V{ov.coin.switch.fit} fitting switch questions. As strings the two are far apart: the largest 3-gram Jaccard is \V{ov.coin.j3}. Split after the fact, the gain of \cref{sec:rq3} is not confined to the instances that recur: the scorer fitted on all designed questions gains \V{ov.coin.all.twin} points (\V{ov.coin.all.twin.ci}) on these \V{ov.coin.twin} questions and \V{ov.coin.all.none} (\V{ov.coin.all.none.ci}) on the other \V{ov.coin.none}. What the switch type contributes does sit on them: without the switch type the gain is \V{ov.coin.noswitch.twin} (\V{ov.coin.noswitch.twin.ci}) on the recurring instances and \V{ov.coin.noswitch.none} (\V{ov.coin.noswitch.none.ci}) on the others. The two groups consist of different flip sequences and differ in majority-vote accuracy (\V{ov.coin.maj.twin}\% and \V{ov.coin.maj.none}\%), so this split describes the result and is not a controlled comparison.

\emph{The same kind of question.} Three further pairs of a type and a task are alike in kind, by our reading and not by a measurement: the designed word problems and the arithmetic word problems of GSM8K and SVAMP, the orderings from comparisons and logical deduction, and the made-up rules and syllogisms and ProofWriter. Leaving the look-alike type out of the fitting questions (\cref{sec:rq3}) costs between \V{ov.drop.gsm8k.word.min} and \V{ov.drop.gsm8k.word.max} points on GSM8K, where the gains are \V{ov.drop.gsm8k.word.gain.min} to \V{ov.drop.gsm8k.word.gain.max}, and between \V{ov.drop.svamp.word.min} and \V{ov.drop.svamp.word.max} on SVAMP; the largest loss is that of SmolLM2-1.7B, more than half of its gain of \V{ov.drop.svamp.word.smol.gain}. On ProofWriter, leaving out the rules or the syllogisms costs at most \V{ov.drop.proofwriter.rules.max}. On logical deduction there is no gain to lose (\V{ov.drop.deduction.ordering.gain.min} and \V{ov.drop.deduction.ordering.gain.max} for the two models of the 23 settings), and leaving out the orderings does not lower it.

\emph{The same operation or fact.} We searched the MATH test questions for the operations of the designed types (remainder, greatest common divisor, number of divisors, next prime, next term of a sequence, and questions that begin with ``compute'', ``evaluate'' or ``simplify''), and the StrategyQA and ARC-Challenge test questions for the facts of the recall set (a listed country with its capital, an atomic number, two listed elements, two planets or a distance from the Sun, two months or a leap year). We then read every question found. In MATH the search finds \V{ov.math.flag} of \V{ov.math.n} questions, of which \V{ov.math.same} call for an operation that a designed type asks for, inside a longer derivation: the greatest common divisor of given integers (\V{ov.math.gcd}, for example ``Find the greatest common divisor of 3339, 2961, and 1491''), the remainder of a division whose dividend is a sum, a power or a negative integer (\V{ov.math.rem}), and the value of a sum of integers (\V{ov.math.sum}). The others use the words for something else, such as modular inverses, remainders of polynomials or the simplification of algebraic expressions. Among the knowledge questions the search finds \V{ov.know.arc.flag} in ARC-Challenge and \V{ov.know.strategyqa.flag} in StrategyQA. None asks for a fact that a recall question asks for; \V{ov.know.involves} involve such a fact without asking for it: an ARC question states the atomic number of tin, another asks whether the solid or the gas planets are closer to the Sun, and a StrategyQA question turns on the length of February. These searches find only the words we searched for; a related question phrased differently is missed, and the other tasks were not searched in this way.

\section{Extensions with benchmark supervision}
\label{app:extensions}
These experiments use separately fitted scorers and their own evaluation sets. They examine rejection, combining members of a jury, and the effect of the readout when supervision is available from benchmark questions. The estimates for designed questions are reported in \cref{tab:battery}.

\lead{Models and data.} Qwen2.5-0.5B, 1.5B and 3B~\cite{qwen25_2024} and SmolLM2-1.7B~\cite{allal_smollm2_2025}, instruction-tuned and frozen; Qwen2.5-7B and Llama-3-8B-Instruct~\cite{llama3_2024} where a claim is about scale.  \emph{Factual QA}: closed-book short-answer questions from TriviaQA~\cite{joshi_triviaqa_2017}, the open version of Natural Questions (NQ)~\cite{kwiatkowski_nq_2019, lee_orqa_2019} and PopQA~\cite{mallen_popqa_2023}, and for the jury WebQuestions~\cite{berant_webq_2013} and SciQ~\cite{welbl_sciq_2017}. The model answers greedily after five demonstrations; an answer is correct if a gold alias equals it or occurs in it as a whole phrase. \emph{Reasoning}: GSM8K~\cite{cobbe_gsm8k_2021} and SVAMP~\cite{patel_svamp_2021} (arithmetic word problems), StrategyQA~\cite{geva_strategyqa_2021} and ARC-Challenge~\cite{clark_arc_2018} (reasoning that depends on world knowledge), MATH~\cite{hendrycks_math_2021} (competition mathematics), ProofWriter~\cite{tafjord_proofwriter_2021} and BIG-bench logical deduction~\cite{srivastava_bigbench_2023} (logic); these are the 23 model--task settings of the main experiment (\cref{sec:protocol}). For each question the model writes one greedy and eight sampled step-by-step solutions (temperature 0.8); critics are fitted on \V{r.n.train.min} to \V{r.n.train.max} questions and evaluated on \V{r.n.test.min} to \V{r.n.test.max} others. A \emph{setting} or \emph{cell} is one model on one dataset; there are \V{r.n} reasoning cells. Details are in \cref{app:details}.

\lead{Baselines.} The \emph{token-wise control} (\cref{sec:background}); \emph{semantic entropy}~\cite{kuhn_semantic_2023} from ten sampled answers clustered with DeBERTa-large-MNLI~\cite{he_deberta_2021}; a \emph{HalluTracer-style} detector\re{}~\cite{guo_hallutracer_2026} (at the last prompt token, the best attention-head probe of each layer, averaged over depth); a \emph{LiLaVe-style} verifier\re{}~\cite{lilave_2025} (five layers at the last sixteen tokens of a solution, eighty boosted-tree models~\cite{chen_xgboost_2016}); and \emph{self-consistency}~\cite{wang_selfconsistency_2023}.

\noindent\re{}\,\textbf{The HalluTracer-style and LiLaVe-style baselines are our own re-implementations from the descriptions in the papers, not the authors' code, and are evaluated on our models and datasets, not theirs} (choices we had to make: \cref{app:details}). Every statement about these two methods in this paper refers to these re-implementations.

\lead{Statistics.} For factual QA a critic is fitted on a random subset of the questions and evaluated on the rest, averaged over ten random splits (five for the HalluTracer-style comparison). For reasoning each cell uses one split and one set of samples; intervals are 95\% paired-bootstrap intervals over the test questions, pooled estimates are means over cells with the questions resampled independently within each cell (the models of one task share its test questions, and this correlation is not modelled), and \cref{sec:vote} adds new random splits.

\subsection{Other decisions and alternative readouts}
\label{sec:method-abstain}

\lead{Selective answering.} Given a target share $q$ of answers to withhold, the threshold $\tau$ is the $q$-quantile of the cross-fitted scores on the fitting questions, and an output with $\Pc(y) < \tau$ is replaced by an abstention. The replacement can be a string. We also implemented it inside the model, as an \emph{abstention vector}: steering vectors added to the residual stream at three blocks, trained so that the model generates ``I don't know.'' when they are switched on; rejected answers are decoded again with the vector on. This actuator is reliable and leaves accepted answers untouched, but it adds no accuracy: everything the pipeline gains comes from the critic.

\lead{A jury of small models.} When one model's samples offer nothing to choose from, the candidates can come from several models. Each member $m$ answers once, greedily, and scores its own answer with its own critic, calibrated to a probability $p_m$ by Platt scaling~\cite{platt_probabilistic_1999}. Members that give the same answer pool their confidence, and the jury delivers $\hat a = \argmax_{a} \sum_{m} p_m\, \mathbf{1}[a_m = a]$. No member reads another member's answer.


\begin{figure}[t]
    \centering
    \includegraphics[width=\linewidth]{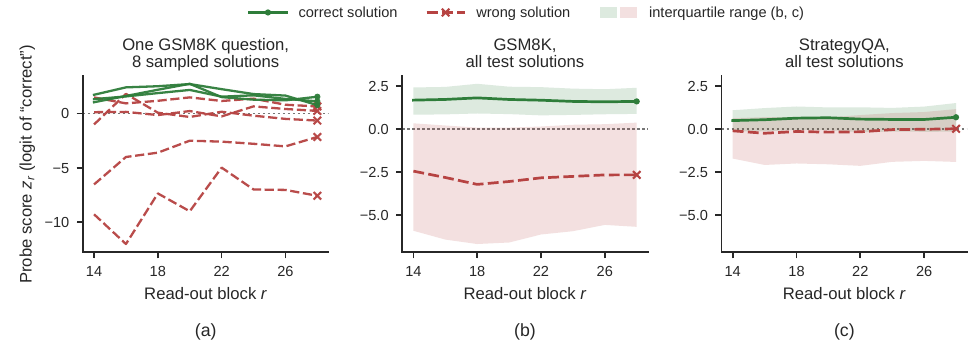}
    \caption{\textbf{What the critic reads: probe traces of correct and wrong solutions of Qwen2.5-1.5B} (probe score $z_r$ of \cref{eq:probe} at the \V{tr.readouts} read-outs, on test solutions). (a)~Eight sampled solutions of a separate GSM8K problem, scored by a reader fitted to GSM8K training questions. The \V{ex.g2.votes} correct ones receive $\Pc = $ \V{ex.g2.plist}; the \V{ex.g1.votes} that agree on the wrong answer \V{ex.g1.answer} receive \V{ex.g1.plist}. (b)~All sampled test solutions of GSM8K, median and interquartile range per class: the classes are apart at every read-out (single read-out AUROC \V{tr.gsm8k.auroc.min} to \V{tr.gsm8k.auroc.max}). (c)~StrategyQA, where correctness depends on knowing a fact: the classes overlap (\V{tr.strategyqa.auroc.min} to \V{tr.strategyqa.auroc.max}).}
    \label{fig:trace}
\end{figure}

\lead{Trace or single layer?} On GSM8K the probe trace is only slightly better than the best single read-out chosen on the fitting questions (AUROC \V{p26.auroc.vs.best.min} to \V{p26.auroc.vs.best.max}; vote accuracy \V{p26.trace.vs.best.min} to \V{p26.trace.vs.best.max} points). HalluTracer, which reads before the answer, finds a clearer gain from averaging over all layers instead of one layer chosen on the training data, and little further gain from statistics of the trajectory's shape~\cite{guo_hallutracer_2026}. Averaging over the read-outs is as good as picking the right layer, without having to pick one (\cref{fig:trace}b).

\lead{Jointly trained reader.} On GSM8K and SVAMP (\V{p38.n} cells) we also trained a reader whose read-outs share one direction $v$ and differ only in a scale $u_r$, $z_r = u_r\, v^\top h_r$, trained jointly with the second stage. It has \V{p38.r1.ratio.min} to \V{p38.r1.ratio.max} times fewer parameters than the per-read-out probes, and its vote differs from that of the probe trace by \V{p38.r1.vote.min} to \V{p38.r1.vote.max} points (AUROC \V{p38.r1.auroc.min} to \V{p38.r1.auroc.max}). The experiments with designed questions and \cref{fig:overview} use the cross-fitted scorer of \cref{eq:critic}.

\subsection{The probe trace is a good critic}
\label{sec:critic}

\begin{figure}[t]
    \centering
    \includegraphics[width=\linewidth]{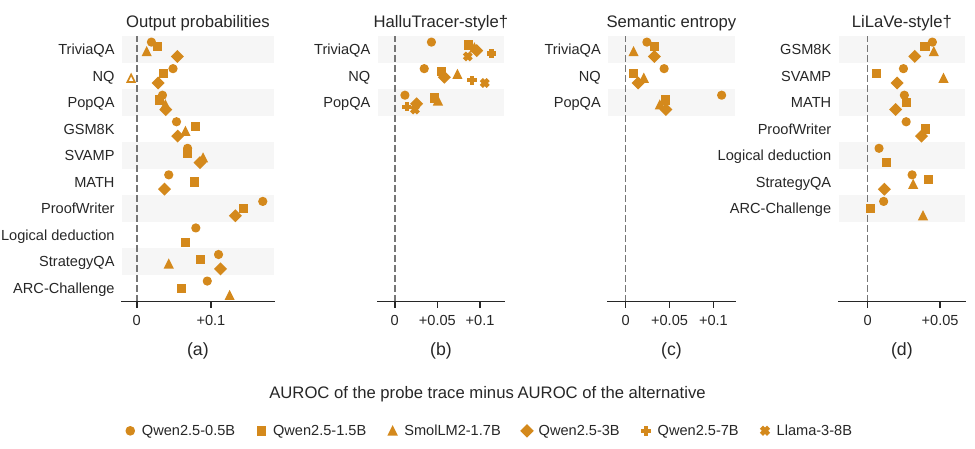}
    \caption{\textbf{AUROC of the probe trace minus AUROC of each alternative for ``this output is correct'', one marker per setting.} To the right of the dashed line the probe trace is the better critic; hollow markers are settings in which it is not. Colours in the appendix figures follow \cref{fig:transfer}: the probe-trace critic of this appendix is fitted on labels of the target benchmark and is drawn in the amber of ``target-task labels''; baselines that use no hidden state are grey; green and red mark correct and wrong solutions. (a)~Token-wise statistics of the output probabilities. (b)~A HalluTracer-style detector\re{}, which reads attention heads before the answer is written. (c)~Semantic entropy from ten sampled answers. (d)~A LiLaVe-style verifier\re{}. \re{}Our re-implementation from the paper's description. Counts and ranges: \cref{tab:critic}.}
    \label{fig:critic}
\end{figure}

\lead{Output probabilities.} On factual QA the probe trace is above the token-wise control in \V{f.ctrl.pos} of \V{f.ctrl.n} settings, by \V{f.ctrl.posmin} to \V{f.ctrl.max} AUROC (\cref{fig:critic}a); the exception is \V{f.ctrl.neg.names} (\V{f.ctrl.min}). Strict alias matching does not explain the gain: an LLM judge agrees with the alias labels on \V{f.judge.agree} of \V{f.judge.n} sampled answers, and with labels from either of two judges (Llama-3-8B, Mistral-7B~\cite{jiang_mistral_2023}) the probe trace is above the control in \V{f.judge1.pos} and \V{f.judge2.pos} of \V{f.judge1.n} settings. Fitted on two datasets and applied to the third, it is significantly above the control in \V{f.ctrl.lodo.sigpos} of \V{f.ctrl.lodo.n} settings and significantly below in \V{f.ctrl.lodo.signeg}. On reasoning the gain is larger (\V{r.all.auroc.vscontrol.pos} of \V{r.n} cells, mean \V{r.all.auroc.vscontrol.mean}). At 7B to 8B it is less consistent: for Qwen2.5-7B the probe trace is above the control on \V{f.q7.pos} of 3 datasets (\V{f.q7.min} to \V{f.q7.max}), for Llama-3-8B on \V{f.llama.pos} of 3 (\V{f.llama.min} to \V{f.llama.max}).

\lead{Deciding before the answer.} HalluTracer~\cite{guo_hallutracer_2026} detects hallucination from attention-head probes at the last prompt token, before any answer token exists. Our re-implementation is below the answer-side probe trace in \V{f.ht.pos} of \V{f.ht.n} settings (by \V{f.ht.min} to \V{f.ht.max} AUROC) on six models from 0.5B to 8B, and transfers worse across datasets (by \V{f.ht.transfer.min} to \V{f.ht.transfer.max} on average). In \V{f.ht.belowctrl} of \V{f.ht.n} settings it is also below the token-wise control, a training-free baseline that the HalluTracer paper does not report. Adding its score to the probe trace changes the AUROC by \V{f.ht.both.min} to \V{f.ht.both.max}: after the answer, the state contains what could be read before it.

\lead{Sampling-based uncertainty.} Semantic entropy needs ten generations and an entailment model. The probe trace, from the single greedy pass, is above it in \V{f.se.pos} of \V{f.se.n} settings (\V{f.se.min} to \V{f.se.max}), and still adds when both critics are given the semantic scores (\V{f.se.adds.robust} of \V{f.se.n}).

\lead{A heavier internal read-out.} LiLaVe~\cite{lilave_2025} verifies reasoning from the hidden states of five layers at the last sixteen tokens with boosted trees. The probe trace, one token and linear probes, has the higher AUROC than our re-implementation in \V{r.all.auroc.vslilave.pos} of \V{r.n} cells (mean \V{r.all.auroc.vslilave.mean}). The simplest read-out of the CHAIR kind is sufficient.

\subsection{Decision 1: abstaining on low scores removes wrong answers}
\label{sec:abstain}

\lead{End to end.} The measured pipeline (greedy answer, critic, and re-decoding with the abstention vector when the critic's score is below the threshold) takes Qwen2.5-1.5B on held-out TriviaQA questions from \V{ab.q15.base.correct}\% correct and \V{ab.q15.base.wrong}\% wrong to \V{ab.q15.correct}\% correct, \V{ab.q15.wrong}\% wrong and \V{ab.q15.abstain}\% abstained: it withholds \V{ab.q15.wrong.rejected}\% of the answers that were wrong and \V{ab.q15.correct.rejected}\% of those that were right. A threshold on the summed log-probability at the same abstention rate leaves \V{ab.q15.sum.correct}\% correct and \V{ab.q15.sum.wrong}\% wrong (\cref{tab:abstain}). Whether a threshold set on one dataset carries over to another was not measured with a kept result file, and we make no claim about it.

\lead{Against likelihood gates.} At equal abstention rates, on four models and three datasets with \V{ab.n.test.min} to \V{ab.n.test.max} held-out questions each (\cref{tab:abstain} in \cref{app:abstain}), the measured pipeline keeps more correct minus wrong answers than a threshold on the summed log-probability in \V{ab.redo.gt.sum} of \V{ab.n} settings and than the token-wise gate in \V{ab.redo.gt.tok}. The margins over the token-wise gate are small (\V{ab.redo.vs.tok.min} to \V{ab.redo.vs.tok.max}, mean \V{ab.redo.vs.tok.mean}) and not individually significant: as a gate the critic is a modest improvement over a well-chosen likelihood gate, not a different regime.

\lead{Actuator, larger models, fine-tuning.} The abstention vector makes the model abstain in at least \V{ab.rel.min} of the re-decoded answers (median \V{ab.rel.median}). On Qwen2.5-7B and Llama-3-8B the pipeline is above the likelihood threshold in \V{ab.large.redo.gt.sum} of \V{ab.large.n} settings. A LoRA~\cite{hu_lora_2022} trained to answer where the model was right and to decline where it was wrong, in the spirit of R-Tuning~\cite{zhang_rtuning_2024}, is worse than the probe-trace gate on the frozen model in \V{lora.trace.better} of \V{lora.n} settings. On reasoning, the trace-weighted vote is more accurate on its more confident half than self-consistency on its own in \V{r.all.half.pos} of \V{r.n} cells (\cref{app:reasoning}).

\subsection{Decision 2a: a trace-weighted vote among the model's own solutions}
\label{sec:vote}

\begin{table}[t]
    \centering
    \footnotesize
    \setlength{\tabcolsep}{3.3pt}
\begin{tabular}{@{}ll c cccc l c c@{}}
\toprule
 & & & \multicolumn{4}{c}{Vote among 8 sampled solutions} & & & \\ \cmidrule(lr){4-7}
Task & Model & Greedy & SC & Token-wise & LiLaVe$^\dagger$ & \textbf{Trace} & Trace $-$ SC [95\%] & Oracle & AUROC \\
\midrule
\multicolumn{10}{@{}l}{\textit{Arithmetic word problems}} \\
GSM8K & Qwen2.5-0.5B & 0.346 & 0.426 & 0.442 & 0.474 & \textbf{0.478} & $+0.052$\,{\scriptsize[$+0.026$, $+0.080$]} & 0.642 & 0.87 \\
 & Qwen2.5-1.5B & 0.556 & 0.656 & 0.676 & 0.712 & \textbf{0.718} & $+0.062$\,{\scriptsize[$+0.034$, $+0.088$]} & 0.856 & 0.90 \\
 & SmolLM2-1.7B & 0.360 & 0.490 & 0.502 & 0.538 & \textbf{0.548} & $+0.058$\,{\scriptsize[$+0.032$, $+0.086$]} & 0.718 & 0.87 \\
 & Qwen2.5-3B & 0.700 & 0.773 & 0.813 & 0.843 & \textbf{0.848} & $+0.075$\,{\scriptsize[$+0.043$, $+0.105$]} & 0.910 & 0.94 \\
\addlinespace[2pt]
SVAMP & Qwen2.5-0.5B & 0.583 & 0.693 & 0.697 & 0.703 & \textbf{0.720} & $+0.027$\,{\scriptsize[$-0.007$, $+0.060$]} & 0.873 & 0.85 \\
 & Qwen2.5-1.5B & 0.773 & 0.867 & 0.853 & \textbf{0.877} & 0.870 & $+0.003$\,{\scriptsize[$-0.020$, $+0.027$]} & 0.943 & 0.90 \\
 & SmolLM2-1.7B & 0.513 & 0.627 & 0.677 & 0.667 & \textbf{0.683} & $+0.057$\,{\scriptsize[$+0.023$, $+0.090$]} & 0.840 & 0.86 \\
 & Qwen2.5-3B & 0.860 & 0.893 & 0.917 & 0.910 & \textbf{0.940} & $+0.047$\,{\scriptsize[$+0.023$, $+0.073$]} & 0.960 & 0.94 \\
\midrule
\multicolumn{10}{@{}l}{\textit{Harder mathematics}} \\
MATH & Qwen2.5-0.5B & 0.255 & 0.305 & 0.318 & 0.318 & \textbf{0.328} & $+0.023$\,{\scriptsize[$+0.005$, $+0.043$]} & 0.475 & 0.89 \\
 & Qwen2.5-1.5B & 0.390 & 0.483 & 0.470 & 0.490 & \textbf{0.493} & $+0.010$\,{\scriptsize[$-0.015$, $+0.035$]} & 0.630 & 0.91 \\
 & Qwen2.5-3B & 0.543 & 0.645 & 0.635 & 0.648 & \textbf{0.650} & $+0.005$\,{\scriptsize[$-0.015$, $+0.025$]} & 0.738 & 0.93 \\
\midrule
\multicolumn{10}{@{}l}{\textit{Logic}} \\
ProofWriter & Qwen2.5-0.5B & 0.278 & 0.470 & 0.495 & \textbf{0.503} & 0.495 & $+0.025$\,{\scriptsize[$-0.008$, $+0.060$]} & 0.843 & 0.81 \\
 & Qwen2.5-1.5B & 0.410 & 0.488 & 0.505 & 0.550 & \textbf{0.560} & $+0.073$\,{\scriptsize[$+0.040$, $+0.105$]} & 0.918 & 0.75 \\
 & Qwen2.5-3B & 0.563 & 0.710 & 0.718 & 0.745 & \textbf{0.798} & $+0.088$\,{\scriptsize[$+0.058$, $+0.123$]} & 0.960 & 0.88 \\
\addlinespace[2pt]
Logical deduction & Qwen2.5-0.5B & 0.188 & 0.245 & 0.240 & \textbf{0.250} & 0.240 & $-0.005$\,{\scriptsize[$-0.028$, $+0.018$]} & 0.660 & 0.69 \\
 & Qwen2.5-1.5B & 0.355 & 0.363 & 0.365 & 0.370 & \textbf{0.380} & $+0.018$\,{\scriptsize[$-0.005$, $+0.043$]} & 0.840 & 0.66 \\
\midrule
\multicolumn{10}{@{}l}{\textit{Knowledge-dependent reasoning}} \\
StrategyQA & Qwen2.5-0.5B & 0.425 & 0.535 & 0.513 & 0.535 & \textbf{0.548} & $+0.013$\,{\scriptsize[$-0.010$, $+0.038$]} & 0.943 & 0.71 \\
 & Qwen2.5-1.5B & 0.545 & 0.585 & 0.588 & 0.583 & \textbf{0.595} & $+0.010$\,{\scriptsize[$-0.010$, $+0.030$]} & 0.943 & 0.70 \\
 & SmolLM2-1.7B & 0.593 & \textbf{0.625} & 0.615 & 0.613 & \textbf{0.625} & $+0.000$\,{\scriptsize[$-0.025$, $+0.025$]} & 0.950 & 0.67 \\
 & Qwen2.5-3B & 0.570 & 0.590 & 0.598 & 0.600 & \textbf{0.628} & $+0.038$\,{\scriptsize[$+0.020$, $+0.058$]} & 0.818 & 0.79 \\
\addlinespace[2pt]
ARC-Challenge & Qwen2.5-0.5B & 0.265 & 0.358 & 0.368 & 0.360 & \textbf{0.378} & $+0.020$\,{\scriptsize[$-0.003$, $+0.043$]} & 0.730 & 0.73 \\
 & Qwen2.5-1.5B & 0.610 & 0.713 & 0.708 & 0.710 & \textbf{0.723} & $+0.010$\,{\scriptsize[$-0.008$, $+0.030$]} & 0.895 & 0.78 \\
 & SmolLM2-1.7B & 0.380 & 0.458 & 0.475 & 0.490 & \textbf{0.500} & $+0.043$\,{\scriptsize[$+0.013$, $+0.075$]} & 0.815 & 0.75 \\
\bottomrule
\end{tabular}

    \caption{\textbf{Accuracy when the answer is chosen among eight sampled solutions.} Greedy: the greedy solution alone. SC: self-consistency. Token-wise, LiLaVe, Trace: each solution weighted by the token-wise control, by our LiLaVe-style verifier\re{} and by the probe-trace critic (\cref{eq:vote}); bold: best vote of a row. Trace $-$ SC: paired difference with a 95\% bootstrap interval. Oracle: share of questions with a correct sample. AUROC: of the probe trace for ``this solution is correct''. \re{}Our re-implementation.}
    \label{tab:vote}
\end{table}

\begin{figure}[t]
    \centering
    \includegraphics[width=\linewidth]{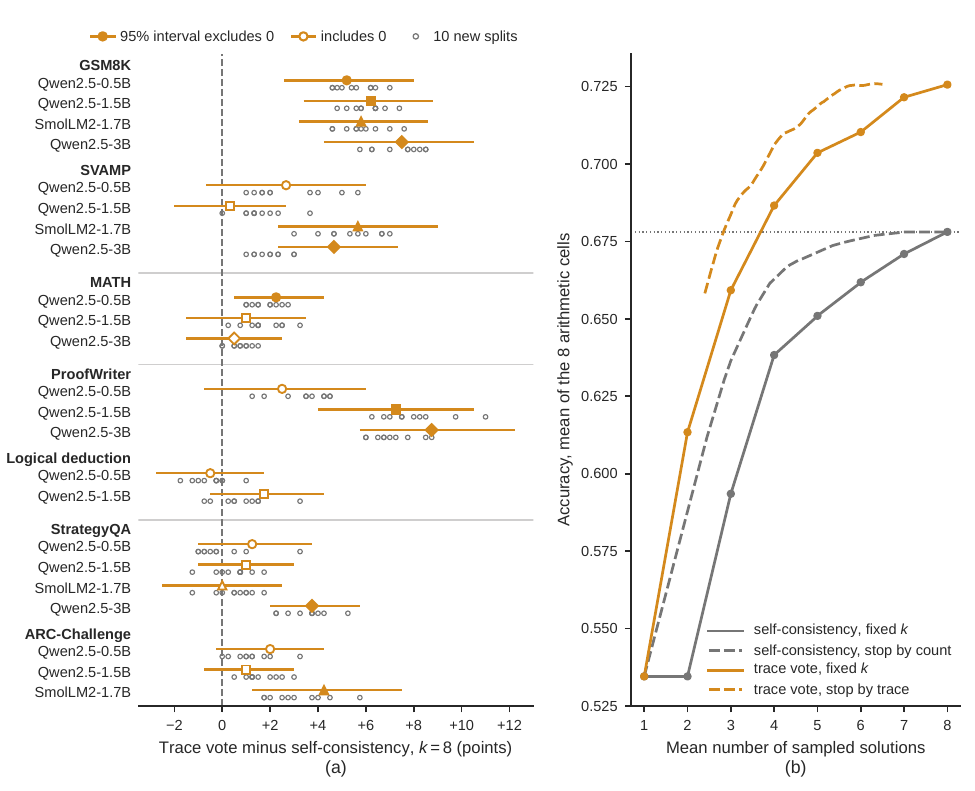}
    \caption{\textbf{The trace-weighted vote against self-consistency.} (a)~Gain at eight samples per cell: the original split with its 95\% bootstrap interval, and \V{s.splits} new random splits of the pooled fitting and test questions with the critic refitted (small circles). (b)~Accuracy against the mean number of solutions sampled per question, averaged over the arithmetic cells: a fixed number of samples (solid), or sampling until the leading answer has enough votes or enough summed critic score (dashed; thresholds swept on the test questions). Dotted: self-consistency with eight samples.}
    \label{fig:vote}
\end{figure}

\lead{Arithmetic reasoning.} On GSM8K and SVAMP the trace-weighted vote is above self-consistency in \V{r.arith.pos} of \V{r.arith.n} cells, with an interval that excludes zero in \V{r.arith.sig} (\cref{tab:vote}, \cref{fig:vote}a). Pooled, it gains \V{r.arith.gain} points \V{r.arith.gain.ci} at eight samples (GSM8K \V{r.task.gsm8k.gain}, SVAMP \V{r.task.svamp.gain}) and \V{r.arith.gain.k2} at two; over the greedy solution it gains \V{r.arith.vsgreedy} points, where self-consistency gains \V{r.arith.sc.vsgreedy}. The probe trace is also \V{r.arith.vscontrol} points \V{r.arith.vscontrol.ci} above a vote weighted by the token-wise control.

\lead{Knowledge-dependent reasoning.} On StrategyQA and ARC-Challenge the gain is small: pooled \V{r.knowledge.gain} points \V{r.knowledge.gain.ci} (StrategyQA \V{r.task.strategyqa.gain} \V{r.task.strategyqa.gain.ci}, ARC-Challenge \V{r.task.arc.gain} \V{r.task.arc.gain.ci}), significant in \V{r.knowledge.sig} of \V{r.knowledge.n} cells. The critic is weaker there (AUROC \V{r.knowledge.auroc.min} to \V{r.knowledge.auroc.max}, against \V{r.arith.auroc.min} to \V{r.arith.auroc.max} on arithmetic); \cref{sec:when} returns to this.

\lead{Harder mathematics.} On MATH (\V{r.math.n} cells) the trace-weighted vote is above self-consistency in \V{r.math.pos} cells, by \V{r.math.gain} points \V{r.math.gain.ci} pooled, with an interval that excludes zero in \V{r.math.sig}. The critic separates correct from wrong MATH solutions about as well as on arithmetic (AUROC \V{r.math.auroc.min} to \V{r.math.auroc.max}), yet the gain is about a quarter of the arithmetic one, and with four samples the trace-weighted vote falls below self-consistency with eight (\V{r.math.t4vs8} points \V{r.math.t4vs8.ci}). A high AUROC over all solutions is therefore not enough for a large gain from selection.

\lead{Logic.} On ProofWriter and logical deduction (\V{r.logic.n} cells) the vote gains \V{r.logic.gain} points \V{r.logic.gain.ci} pooled (above self-consistency in \V{r.logic.pos} cells, significant in \V{r.logic.sig}). The two tasks differ. On ProofWriter the gain is \V{r.task.proofwriter.gain} points \V{r.task.proofwriter.gain.ci} and the critic's AUROC \V{r.task.proofwriter.auroc.min} to \V{r.task.proofwriter.auroc.max}, close to arithmetic; on logical deduction the gain is \V{r.task.deduction.gain} \V{r.task.deduction.gain.ci} and the AUROC \V{r.task.deduction.auroc.min} to \V{r.task.deduction.auroc.max}, as low as on the knowledge-dependent tasks (\V{r.knowledge.auroc.min} to \V{r.knowledge.auroc.max}).

\lead{Against a LiLaVe-style verifier.} As vote weights, our LiLaVe-style verifier is itself better than self-consistency (\V{r.all.lilave.vssc.pos} of \V{r.n} cells, mean \V{r.all.lilave.vssc.mean} points). The probe trace gives the more accurate vote in \V{r.all.vote.vslilave.pos} of \V{r.n} cells, but by little: pooled \V{r.arith.vslilave} points \V{r.arith.vslilave.ci} on arithmetic, \V{r.math.vslilave} \V{r.math.vslilave.ci} on MATH, \V{r.logic.vslilave} \V{r.logic.vslilave.ci} on logic and \V{r.knowledge.vslilave} \V{r.knowledge.vslilave.ci} on knowledge-dependent tasks, significant in only \V{r.all.vote.vslilave.sig} of the \V{r.n} cells. The two are close as vote weights, and the lighter one is not worse; combining them does not help.

\lead{Fewer samples.} On arithmetic, the trace-weighted vote with four samples matches self-consistency with eight (\V{r.arith.t4vs8} points \V{r.arith.t4vs8.ci}). When the summed critic score decides when to stop sampling, the accuracy of self-consistency with eight samples is reached with \V{a.all.trace.mean} samples on average over the \V{a.all.n} cells on which this rule was run (the arithmetic and knowledge-dependent cells except Qwen2.5-3B on StrategyQA; it was not run on MATH or logic), against \V{a.all.count.mean} when stopping by vote count (\cref{fig:vote}b). These thresholds were read off the test questions afterwards: the numbers show what the rule can reach, not what a threshold fixed in advance achieves.

\lead{Transfer and stability.} A critic fitted on GSM8K and applied unchanged to SVAMP, or the reverse, gives a vote that is not below self-consistency in any of \V{t.n} cells (\V{t.gain.min} to \V{t.gain.max} points, significant in \V{t.sig}). The transfer comparison of this appendix (\cref{tab:transfer}) covers only this pair; further transfer runs among GSM8K, SVAMP, StrategyQA and ARC-Challenge exist in our experiment logs but are not reported here. For all 23 settings, a critic fitted on the model's other tasks is compared in \cref{sec:rq1} (\cref{tab:battery}, ``other benchmarks''). Each cell of \cref{tab:vote} rests on one split and one fit, which its bootstrap interval does not cover, so we pooled the fitting and test questions of every cell, split them again at random \V{s.splits} times and refitted the critic (\cref{fig:vote}a). The gain varies little across splits (standard deviation: median \V{s.sd.median}, at most \V{s.sd.max} points). On arithmetic it is positive in \V{s.arith.splits.pos} of \V{s.arith.splits.n} splits with a mean of \V{s.arith.mean} points; on logic in \V{s.logic.splits.pos} of \V{s.logic.splits.n} (mean \V{s.logic.mean}), on MATH in \V{s.math.splits.pos} of \V{s.math.splits.n} (mean \V{s.math.mean}), and on the knowledge-dependent tasks in \V{s.knowledge.splits.pos} of \V{s.knowledge.splits.n} with a mean of \V{s.knowledge.mean}. The original split was not always typical: for \V{s.far.name} the original \V{s.far.orig} points become \V{s.far.mean} on average. Two GSM8K cells, Qwen2.5-0.5B and 1.5B, were also sampled again with two other seeds each, on the first \V{r.seeds.n.train} fitting and \V{r.seeds.n.test} test questions of the cell: the gain is \V{r.seeds.gain.min} to \V{r.seeds.gain.max} points, with an interval that excludes zero in \V{r.seeds.sig} of the \V{r.seeds.n} repetitions (\cref{tab:seeds}). No other cell was repeated with another seed.

\subsection{Decision 2b: a jury of small models on factual questions}
\label{sec:jury}

\begin{table}[t]
    \centering
    \footnotesize
    \setlength{\tabcolsep}{6pt}
\begin{tabular}{@{}lcccc@{}}
\toprule
 & \multicolumn{3}{c}{Small models} & Unequal pair \\ \cmidrule(lr){2-4} \cmidrule(l){5-5}
Dataset & 0.5B, 1.5B, SmolLM2, 3B & 1.5B, SmolLM2, 3B & SmolLM2, 3B & Qwen2.5-7B, Llama-3-8B \\
\midrule
TriviaQA & 0.511 $\rightarrow$ \textbf{0.543} {\scriptsize($+0.032$)} & 0.511 $\rightarrow$ \textbf{0.548} {\scriptsize($+0.037$)} & 0.511 $\rightarrow$ \textbf{0.548} {\scriptsize($+0.037$)} & 0.744 $\rightarrow$ 0.740 {\scriptsize($-0.004$)} \\
NQ & 0.180 $\rightarrow$ \textbf{0.206} {\scriptsize($+0.025$)} & 0.180 $\rightarrow$ \textbf{0.208} {\scriptsize($+0.028$)} & 0.180 $\rightarrow$ \textbf{0.200} {\scriptsize($+0.020$)} & 0.286 $\rightarrow$ \textbf{0.301} {\scriptsize($+0.015$)} \\
PopQA & 0.158 $\rightarrow$ \textbf{0.182} {\scriptsize($+0.024$)} & 0.158 $\rightarrow$ \textbf{0.183} {\scriptsize($+0.025$)} & 0.158 $\rightarrow$ \textbf{0.181} {\scriptsize($+0.023$)} & 0.261 $\rightarrow$ 0.259 {\scriptsize($-0.002$)} \\
WebQuestions & 0.289 $\rightarrow$ \textbf{0.335} {\scriptsize($+0.047$)} & 0.289 $\rightarrow$ \textbf{0.339} {\scriptsize($+0.050$)} & 0.293 $\rightarrow$ \textbf{0.338} {\scriptsize($+0.045$)} & -- \\
SciQ & 0.537 $\rightarrow$ 0.539 {\scriptsize($+0.003$)} & 0.537 $\rightarrow$ 0.542 {\scriptsize($+0.005$)} & 0.537 $\rightarrow$ 0.543 {\scriptsize($+0.007$)} & -- \\
\bottomrule
\end{tabular}

    \caption{\textbf{A jury on closed-book factual questions: accuracy of the best single member $\rightarrow$ accuracy of the jury with probe-trace confidences (difference).} Means over \V{j.splits} random splits; the best member is chosen on the fitting half; bold where the jury is above its best member on every split. The models are Qwen2.5-0.5B, 1.5B and 3B and SmolLM2-1.7B; the unequal pair is Qwen2.5-7B with Llama-3-8B.}
    \label{tab:jury}
\end{table}

On factual recall, choosing among one model's samples does not work (\cref{sec:when}), but different small models remember different facts. On \V{j.work.names} the jury is above its best member in all \V{j.work.n} combinations of dataset and member set, by \V{j.work.min} to \V{j.work.max} points, on every one of the \V{j.splits} splits (\cref{tab:jury}). The weakest member is not needed: the two strongest alone gain \V{j.two.min} to \V{j.two.max} points.

\lead{The source of the confidence matters.} On TriviaQA and NQ the jury works about as well with confidences from the summed log-probability or the token-wise control. On PopQA and WebQuestions it does not: with the summed log-probability the jury gains \V{j.popqa.sum.min} to \V{j.popqa.sum.max} and \V{j.webq.sum.min} to \V{j.webq.sum.max} points, with the token-wise control \V{j.popqa.tok.min} to \V{j.popqa.tok.max} and \V{j.webq.tok.min} to \V{j.webq.tok.max}, with the probe trace \V{j.popqa.trace.min} to \V{j.popqa.trace.max} and \V{j.webq.trace.min} to \V{j.webq.trace.max} (\cref{app:jury}).

\lead{Where the jury does not help.} On SciQ the gain is \V{j.sciq.trace.min} to \V{j.sciq.trace.max} points and not positive on every split; there one member is clearly the strongest (accuracy \V{j.sciq.best.member}, against \V{j.sciq.others.max} and \V{j.sciq.others.min} for the next two). Likewise for two models of unequal strength: a jury of Qwen2.5-7B and Llama-3-8B differs from Llama-3-8B alone by \V{j.large.triviaqa.gain}, \V{j.large.nq.gain} and \V{j.large.popqa.gain} points on TriviaQA, NQ and PopQA. A jury gets more out of several small models of similar strength; it is not a substitute for a larger model.

\subsection{When does selection work?}
\label{sec:when}

\begin{table}[t]
    \centering
    \footnotesize
    \setlength{\tabcolsep}{4.5pt}
    \begin{tabular}{@{}p{3.0cm} p{3.2cm} p{4.7cm} p{4.3cm}@{}}
    \toprule
    Candidates come from & Correctness depends on & Can the right one be recognised? & Result \\
    \midrule
    samples of one model & the process (arithmetic: GSM8K, SVAMP; ProofWriter) & yes: the critic reads it from the solution (AUROC \V{r.arith.auroc.min}--\V{r.arith.auroc.max}; ProofWriter \V{r.task.proofwriter.auroc.min}--\V{r.task.proofwriter.auroc.max}) & \textbf{works}: \V{r.arith.gain} points over self-consistency; ProofWriter \V{r.task.proofwriter.gain} \\
    \addlinespace[2pt]
    samples of one model & a fact (factual QA; StrategyQA, ARC-Challenge) & hardly: a fact the model lacks is not recognised when written down (AUROC \V{r.knowledge.auroc.min}--\V{r.knowledge.auroc.max}) & small or none: \V{p2.freq.min} to \V{p2b.sel.max} points on factual QA; \V{r.task.strategyqa.gain} and \V{r.task.arc.gain} on StrategyQA and ARC \\
    \addlinespace[2pt]
    several small models of similar strength & a fact (factual QA) & yes: another member knows it, and its critic says so & \textbf{works}: \V{j.work.min} to \V{j.work.max} points over the best member \\
    \addlinespace[2pt]
    models of unequal strength & a fact or the process & not needed: the strong member suffices & none or small: 7B with 8B (\V{j.large.min} to \V{j.large.max} points); SciQ; a 0.5B added to a 1.5B vote \\
    \bottomrule
    \end{tabular}
    \caption{\textbf{Four cases of selection.} Raising accuracy by choosing among candidates needs candidates that differ and somebody who can recognise the right one. Two tasks fit no single case: on MATH the critic separates solutions well (AUROC \V{r.math.auroc.min}--\V{r.math.auroc.max}) but the gain is \V{r.math.gain} points; on logical deduction the critic is weak (AUROC \V{r.task.deduction.auroc.min}--\V{r.task.deduction.auroc.max}) and the gain is \V{r.task.deduction.gain} (\cref{sec:vote}).}
    \label{tab:when}
\end{table}

\begin{figure}[H]
    \centering
    \includegraphics[width=\linewidth]{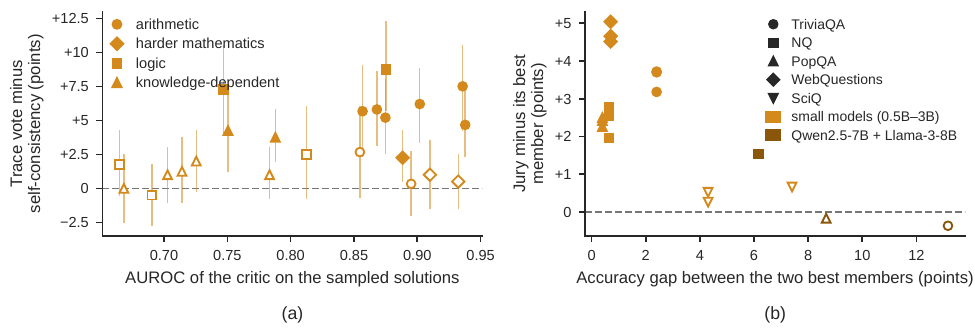}
    \caption{\textbf{Where selection pays off.} (a)~Reasoning: gain of the trace-weighted vote over self-consistency against the AUROC of the critic, one marker per cell with its 95\% interval (filled: excludes zero). (b)~Factual QA: gain of the jury over its best member against the accuracy gap between its two best members, one marker per dataset and member set (filled: positive on every split).}
    \label{fig:when}
\end{figure}

The results sort into four cases (\cref{tab:when}; \cref{fig:when} in \cref{app:when} plots them). When one model samples solutions to an arithmetic problem, both conditions hold: the samples differ in their steps, a correct one is often among them, and whether a solution is correct can be read from the solution itself.

When correctness depends on a fact, one model's samples fail the second condition. On factual questions the correct answer is among the model's greedy and ten sampled answers for \V{p2.oracle.gap.min} to \V{p2.oracle.gap.max} points more questions than the greedy answer alone is correct, yet choosing the most frequent sampled answer changes accuracy by \V{p2.freq.min} to \V{p2.freq.max} points and choosing by the probe trace by \V{p2b.sel.min} to \V{p2b.sel.max}: a model that does not know a fact does not recognise it when it happens to write it down. For larger models such re-ranking has been reported to give little~\cite{xi_probe_2026} or a small gain~\cite{gekhman_insideout_2025}. StrategyQA and ARC-Challenge lie in between: the critic is weaker than on arithmetic (AUROC \V{r.knowledge.auroc.min} to \V{r.knowledge.auroc.max}; \cref{fig:trace}c) and the gain over self-consistency smaller (\V{r.knowledge.gain} points pooled, \cref{sec:vote}).

Several models restore the missing condition differently: the candidates come from models with different knowledge, and each member's critic reports whether \emph{that member} knows. This works when the members are of similar strength: of our \V{j.all.n} combinations of dataset and member set, the \V{j.close.n} whose two best members are within three points of each other all gain on every split (\V{j.close.min} to \V{j.close.max} points); of the \V{j.far.n} with a larger gap, \V{j.far.allsplits} does (\V{j.far.min} to \V{j.far.max}). Likewise on reasoning, adding the samples of Qwen2.5-0.5B to the vote of Qwen2.5-1.5B on GSM8K gives \V{p26.jury2.trace}, below the \V{p26.jury2.best} of Qwen2.5-1.5B alone.

\subsection{Other attempted interventions}
\label{sec:negative}

We tested further ideas that the critic invites. None adds to the results above (details: \cref{app:negative}).

\lead{Step-wise search during the solution.} If the trace can rate a finished solution, it might steer an unfinished one. We wrote eight solutions per problem line by line and, after each line, replaced the quarter with the lowest probe value by copies of the quarter with the highest (a particle filter with the token budget of eight independent samples). On 200 GSM8K problems the final trace-weighted vote is \V{p31.q05.value.trace} with resampling and \V{p31.q05.base.trace} without for Qwen2.5-0.5B (difference \V{p31.q05.diff} \V{p31.q05.diff.ci}), and \V{p31.q15.value.trace} against \V{p31.q15.base.trace} for Qwen2.5-1.5B; resampling only lifts the plain majority vote to the level of the trace-weighted vote (\cref{tab:step}). How well the probe ranks unfinished solutions at each position was examined in an earlier offline check whose output was not kept, so we do not report it.

\lead{Reading the same answer in other ways.} We added eight further read-outs of the same answer to the critic: layer-wise causal patching, the competition among candidate tokens across layers, a self-verification question, re-ordered demonstrations, a tracer question, the dose of a ``doubt'' steering vector at which the answer gives way, distractors and anchors in the prompt, and the same answer under similar questions. They change the AUROC of the probe trace by \V{reread.min} to \V{reread.max} and lower it in \V{reread.neg} of \V{reread.n} cases: the states at the last token of an answer appear to hold what the model can tell about it.

\lead{Peer review, distillation, reasoning on demand, steering, other distributions.} Letting every jury member also rate the other members' answers adds \V{peer.min} to \V{peer.max} points: small models rarely recognise a correct answer they could not produce. Fine-tuning Qwen2.5-0.5B on its own solutions as selected by the trace-weighted vote yields cleaner pseudo-labels than self-consistency (\V{p27.precision.trace} against \V{p27.precision.sc} correct) but no better greedy accuracy (\V{p27.trace} against \V{p27.labelled} without pseudo-labels), so the gain is available only at inference. Using the critic to trigger a chain of thought instead of an abstention gains \V{cot.gated.mean} points on average over \V{cot.n} factual-QA settings, no more than gating by the token-wise control. Steering is the actuator of abstention and nothing more: a single-pass variant in which probes gate the abstention vector inside the forward pass beats the token-wise likelihood gate in \V{sp.gt.tok} of \V{sp.n} settings. And the critic is a critic of factual recall and of checkable reasoning: fitted on TriviaQA and applied to free-form answers to TruthfulQA, its AUROC is \V{tqa.trace.min} to \V{tqa.trace.max} over \V{tqa.n} models, below the plain likelihood for \V{tqa.below.logprob} of them, because the errors there are confidently stated misconceptions, not failures to recall.


\section{The Critic: All Settings}
\label{app:critic}

\begin{table}[H]
    \centering
    \footnotesize
    \setlength{\tabcolsep}{4pt}
\begin{tabular}{@{}l p{3.6cm} p{2.3cm} l c l@{}}
\toprule
Alternative & What it reads & Extra cost at inference & Setting & Trace higher & $\Delta$AUROC: range (mean) \\
\midrule
Output probabilities & token-wise statistics of the final-layer log-probabilities & none & factual QA & 11\,/\,12 & $-0.008$ to $+0.055$ ($+0.030$) \\
 & & & reasoning & 23\,/\,23 & $+0.037$ to $+0.170$ ($+0.085$) \\
\addlinespace[2pt]
HalluTracer-style$^\dagger$ & best attention head per layer at the last prompt token, before the answer & none & factual QA & 18\,/\,18 & $+0.012$ to $+0.113$ ($+0.062$) \\
\addlinespace[2pt]
Semantic entropy & clusters of 10 sampled answers & 10 samples and an entailment model & factual QA & 12\,/\,12 & $+0.009$ to $+0.109$ ($+0.035$) \\
\addlinespace[2pt]
LiLaVe-style$^\dagger$ & 5 layers $\times$ last 16 tokens, 80 boosted-tree models & none & reasoning & 23\,/\,23 & $+0.002$ to $+0.052$ ($+0.027$) \\
\bottomrule
\end{tabular}

    \caption{\textbf{The probe trace against four alternatives} (summary of \cref{fig:critic}). ``Trace higher'' counts the settings in which the probe trace has the higher AUROC for ``this output of the model is correct''; the last column gives the range and mean of the difference. Factual QA: greedy answers to TriviaQA, NQ and PopQA; four models of 0.5B to 3B, and for the HalluTracer-style comparison also Qwen2.5-7B and Llama-3-8B. Reasoning: sampled solutions of the \V{r.n} cells of \cref{tab:vote}. The probe trace itself adds no cost at inference. \re{}Our re-implementation from the paper's description.}
    \label{tab:critic}
\end{table}

\begin{table}[H]
    \centering
    \scriptsize
    \setlength{\tabcolsep}{2.4pt}
\begin{tabular}{@{}ll c cccc l ll l@{}}
\toprule
 & & & \multicolumn{4}{c}{AUROC} & & \multicolumn{2}{c}{Trace $-$ tok., judge labels} & \\ \cmidrule(lr){4-7} \cmidrule(lr){9-10}
Model & Dataset & Acc. & log-prob & sem. & token-wise & \textbf{trace} & Trace $-$ tok.\ (s.d.) & judge 1 & judge 2 & Held-out dataset [95\%] \\
\midrule
Qwen2.5-0.5B & TriviaQA & 0.224 & 0.755 & 0.795 & 0.799 & \textbf{0.819} & $+0.020$ (0.005) & $+0.033$ & $+0.034$ & $+0.018$\,{\scriptsize[$+0.004$, $+0.033$]} \\
 & NQ & 0.111 & 0.603 & 0.705 & 0.700 & \textbf{0.749} & $+0.049$ (0.008) & $+0.074$ & $+0.099$ & $+0.076$\,{\scriptsize[$+0.044$, $+0.112$]} \\
 & PopQA & 0.114 & 0.770 & 0.814 & 0.889 & \textbf{0.923} & $+0.035$ (0.004) & $+0.031$ & $+0.029$ & $+0.018$\,{\scriptsize[$+0.003$, $+0.034$]} \\
\addlinespace[2pt]
Qwen2.5-1.5B & TriviaQA & 0.440 & 0.836 & 0.842 & 0.847 & \textbf{0.874} & $+0.028$ (0.006) & $+0.052$ & $+0.083$ & $-0.003$\,{\scriptsize[$-0.020$, $+0.013$]} \\
 & NQ & 0.157 & 0.694 & 0.753 & 0.726 & \textbf{0.763} & $+0.036$ (0.014) & $+0.069$ & $+0.118$ & $+0.061$\,{\scriptsize[$+0.035$, $+0.085$]} \\
 & PopQA & 0.139 & 0.834 & 0.892 & 0.906 & \textbf{0.937} & $+0.031$ (0.009) & $+0.025$ & $+0.051$ & $+0.015$\,{\scriptsize[$-0.003$, $+0.034$]} \\
\addlinespace[2pt]
SmolLM2-1.7B & TriviaQA & 0.487 & 0.859 & 0.863 & 0.858 & \textbf{0.872} & $+0.013$ (0.006) & $+0.031$ & $+0.042$ & $-0.009$\,{\scriptsize[$-0.025$, $+0.007$]} \\
 & NQ & 0.184 & 0.699 & 0.720 & 0.748 & 0.741 & $-0.008$ (0.017) & $+0.070$ & $+0.147$ & $+0.022$\,{\scriptsize[$+0.004$, $+0.042$]} \\
 & PopQA & 0.162 & 0.880 & 0.875 & 0.876 & \textbf{0.914} & $+0.039$ (0.007) & $+0.035$ & $+0.073$ & $+0.009$\,{\scriptsize[$-0.002$, $+0.019$]} \\
\addlinespace[2pt]
Qwen2.5-3B & TriviaQA & 0.511 & 0.842 & 0.863 & 0.841 & \textbf{0.896} & $+0.055$ (0.008) & $+0.061$ & $+0.077$ & $+0.028$\,{\scriptsize[$+0.008$, $+0.048$]} \\
 & NQ & 0.180 & 0.754 & 0.771 & 0.756 & \textbf{0.785} & $+0.029$ (0.015) & $+0.080$ & $+0.159$ & $+0.047$\,{\scriptsize[$+0.012$, $+0.079$]} \\
 & PopQA & 0.158 & 0.866 & 0.895 & 0.901 & \textbf{0.940} & $+0.039$ (0.008) & $+0.042$ & $+0.091$ & $+0.024$\,{\scriptsize[$+0.008$, $+0.043$]} \\
\bottomrule
\end{tabular}

    \caption{\textbf{Is the greedy answer correct? AUROC per setting.} log-prob: summed log-probability of the answer. sem.: the better of semantic entropy and semantic agreement (ten samples; evaluated on all questions). token-wise: the control. trace: the probe trace with the token-wise statistics; bold where it is above the control. Both are fitted on \V{f.n.train} questions and evaluated on the rest, means over ten splits, with the standard deviation of the difference. Judge 1 and 2: the same difference with labels from Llama-3-8B-Instruct and Mistral-7B-Instruct. Held-out dataset: the critic fitted on the two other datasets, with a 95\% bootstrap interval over the questions.}
    \label{tab:qa-critic}
\end{table}

\begin{table}[H]
    \centering
    \scriptsize
    \setlength{\tabcolsep}{5pt}
\begin{tabular}{@{}ll cccc@{}}
\toprule
Model & Detector & TriviaQA & NQ & PopQA & Transfer (mean of 6 pairs) \\
\midrule
Qwen2.5-0.5B & token-wise control (no hidden state) & 0.800 & 0.701 & 0.886 & 0.788 \\
 & HalluTracer-style$^\dagger$ (before the answer) & 0.783 & 0.712 & 0.907 & 0.722 \\
 & residual probe trace at the last prompt token & 0.803 & 0.727 & 0.913 & 0.772 \\
 & \textbf{probe trace (after the answer)} & \textbf{0.827} & \textbf{0.747} & \textbf{0.919} & \textbf{0.815} \\
 & probe trace + HalluTracer-style$^\dagger$ & 0.830 & 0.757 & 0.922 & 0.817 \\
\addlinespace[2pt]
Qwen2.5-1.5B & token-wise control (no hidden state) & 0.851 & 0.727 & 0.912 & 0.805 \\
 & HalluTracer-style$^\dagger$ (before the answer) & 0.796 & 0.703 & 0.898 & 0.730 \\
 & residual probe trace at the last prompt token & 0.816 & 0.705 & 0.910 & 0.767 \\
 & \textbf{probe trace (after the answer)} & \textbf{0.883} & \textbf{0.758} & \textbf{0.944} & \textbf{0.826} \\
 & probe trace + HalluTracer-style$^\dagger$ & 0.884 & 0.757 & 0.945 & 0.826 \\
\addlinespace[2pt]
SmolLM2-1.7B & token-wise control (no hidden state) & 0.856 & \textbf{0.743} & 0.877 & 0.813 \\
 & HalluTracer-style$^\dagger$ (before the answer) & 0.775 & 0.660 & 0.864 & 0.721 \\
 & residual probe trace at the last prompt token & 0.809 & 0.635 & 0.881 & 0.719 \\
 & \textbf{probe trace (after the answer)} & \textbf{0.868} & 0.734 & \textbf{0.915} & \textbf{0.818} \\
 & probe trace + HalluTracer-style$^\dagger$ & 0.869 & 0.732 & 0.914 & 0.821 \\
\addlinespace[2pt]
Qwen2.5-3B & token-wise control (no hidden state) & 0.843 & 0.751 & 0.897 & 0.821 \\
 & HalluTracer-style$^\dagger$ (before the answer) & 0.798 & 0.728 & 0.914 & 0.761 \\
 & residual probe trace at the last prompt token & 0.825 & 0.747 & 0.919 & 0.794 \\
 & \textbf{probe trace (after the answer)} & \textbf{0.894} & \textbf{0.786} & \textbf{0.939} & \textbf{0.849} \\
 & probe trace + HalluTracer-style$^\dagger$ & 0.894 & 0.786 & 0.938 & 0.849 \\
\addlinespace[2pt]
Qwen2.5-7B & token-wise control (no hidden state) & 0.847 & 0.769 & 0.879 & 0.839 \\
 & HalluTracer-style$^\dagger$ (before the answer) & 0.776 & 0.715 & 0.904 & 0.748 \\
 & residual probe trace at the last prompt token & 0.808 & 0.739 & 0.906 & 0.773 \\
 & \textbf{probe trace (after the answer)} & \textbf{0.890} & \textbf{0.805} & \textbf{0.918} & \textbf{0.857} \\
 & probe trace + HalluTracer-style$^\dagger$ & 0.888 & 0.805 & 0.919 & 0.854 \\
\addlinespace[2pt]
Llama-3-8B & token-wise control (no hidden state) & 0.788 & \textbf{0.780} & 0.837 & \textbf{0.812} \\
 & HalluTracer-style$^\dagger$ (before the answer) & 0.740 & 0.673 & 0.844 & 0.684 \\
 & residual probe trace at the last prompt token & 0.744 & 0.675 & 0.835 & 0.703 \\
 & \textbf{probe trace (after the answer)} & \textbf{0.826} & 0.779 & \textbf{0.868} & 0.805 \\
 & probe trace + HalluTracer-style$^\dagger$ & 0.824 & 0.773 & 0.874 & 0.803 \\
\bottomrule
\end{tabular}

    \caption{\textbf{Before against after the answer: AUROC of five detectors} (half of the questions for fitting, means over five splits; transfer: fitted on all questions of one dataset, applied to another, mean of the six pairs). Bold: the best single detector of a column. The residual probe trace at the last prompt token is the probe trace of \cref{sec:probe-trace} read before the answer. \re{}Our re-implementation from the paper's description.}
    \label{tab:hallutracer}
\end{table}

\section{Abstention: All Settings, Larger Models and a Fine-tuning Baseline}
\label{app:abstain}

\begin{table}[H]
    \centering
    \footnotesize
    \setlength{\tabcolsep}{4.5pt}
\begin{tabular}{@{}llcc rrrr r@{}}
\toprule
 & & & & \multicolumn{5}{c}{Correct $-$ wrong at the same abstention rate} \\ \cmidrule(l){5-9}
Model & Dataset & Accuracy & Abstains & \multicolumn{1}{c}{none} & \multicolumn{1}{c}{sum log-prob} & \multicolumn{1}{c}{token-wise} & \multicolumn{1}{c}{\textbf{critic, re-decoded}} & \multicolumn{1}{c}{critic$^\ast$} \\
\midrule
Qwen2.5-0.5B & TriviaQA & 0.212 & 0.50 & $-0.576$ & $-0.174$ & $-0.138$ & \textbf{$-0.130$} & $-0.142$ \\
 & NQ & 0.118 & 0.50 & $-0.764$ & \textbf{$-0.320$} & \textbf{$-0.320$} & $-0.336$ & $-0.312$ \\
 & PopQA & 0.116 & 0.54 & $-0.768$ & $-0.276$ & \textbf{$-0.232$} & $-0.236$ & $-0.232$ \\
\addlinespace[2pt]
Qwen2.5-1.5B & TriviaQA & 0.412 & 0.52 & $-0.176$ & $+0.168$ & $+0.180$ & \textbf{$+0.212$} & $+0.224$ \\
 & NQ & 0.162 & 0.50 & $-0.676$ & $-0.256$ & $-0.236$ & \textbf{$-0.216$} & $-0.228$ \\
 & PopQA & 0.130 & 0.55 & $-0.740$ & $-0.256$ & $-0.208$ & \textbf{$-0.206$} & $-0.200$ \\
\addlinespace[2pt]
SmolLM2-1.7B & TriviaQA & 0.487 & 0.35 & $-0.026$ & $+0.242$ & $+0.246$ & \textbf{$+0.261$} & $+0.279$ \\
 & NQ & 0.194 & 0.42 & $-0.612$ & $-0.284$ & \textbf{$-0.241$} & $-0.248$ & $-0.233$ \\
 & PopQA & 0.150 & 0.51 & $-0.700$ & $-0.206$ & $-0.214$ & \textbf{$-0.200$} & $-0.198$ \\
\addlinespace[2pt]
Qwen2.5-3B & TriviaQA & 0.524 & 0.46 & $+0.048$ & $+0.276$ & $+0.268$ & \textbf{$+0.332$} & $+0.348$ \\
 & NQ & 0.174 & 0.45 & $-0.652$ & $-0.252$ & $-0.256$ & \textbf{$-0.240$} & $-0.236$ \\
 & PopQA & 0.134 & 0.56 & $-0.732$ & $-0.196$ & $-0.184$ & \textbf{$-0.180$} & $-0.176$ \\
\bottomrule
\end{tabular}

    \caption{\textbf{Selective answering on \V{ab.n.test.min} to \V{ab.n.test.max} held-out questions per setting (half of the stored answers, at most 500): correct minus wrong answers (shares of all questions) at the same abstention rate for every gate.} Accuracy: share of correct answers without abstention. Sum log-prob, token-wise: thresholds on the summed log-probability and on the token-wise control. Critic, re-decoded: measured end to end, with rejected answers decoded again with the abstention vector (in this run the critic's output statistics were the summed log-probability and the length). Critic$^\ast$: the critic of \cref{eq:critic}, rejected answers counted as abstentions. Bold: best of the three gates compared at the measured rate. One split per setting.}
    \label{tab:abstain}
\end{table}

\begin{table}[H]
    \centering
    \footnotesize
\begin{tabular}{@{}ll cc rrr c@{}}
\toprule
Model & Dataset & Accuracy & Abstains & \multicolumn{1}{c}{none} & \multicolumn{1}{c}{sum log-prob} & \multicolumn{1}{c}{\textbf{critic, re-decoded}} & Vector abstains \\
\midrule
Qwen2.5-7B & TriviaQA & 0.590 & 0.53 & $+0.180$ & $+0.313$ & \textbf{$+0.347$} & 158\,/\,178 \\
 & NQ & 0.227 & 0.35 & $-0.547$ & $-0.233$ & \textbf{$-0.220$} & 106\,/\,108 \\
 & PopQA & 0.160 & 0.51 & $-0.680$ & $-0.207$ & \textbf{$-0.180$} & 154\,/\,156 \\
\addlinespace[2pt]
Llama-3-8B & TriviaQA & 0.740 & 0.62 & $+0.480$ & $+0.323$ & \textbf{$+0.350$} & 187\,/\,187 \\
 & NQ & 0.283 & 0.40 & $-0.433$ & $-0.117$ & \textbf{$-0.090$} & 121\,/\,121 \\
 & PopQA & 0.277 & 0.50 & $-0.447$ & $-0.043$ & \textbf{$-0.023$} & 149\,/\,149 \\
\bottomrule
\end{tabular}

    \caption{\textbf{The pipeline on two larger models} (300 held-out questions per setting): correct minus wrong at the abstention rate shown, and how many of the re-decoded answers the abstention vector turned into abstentions.}
    \label{tab:abstain-large}
\end{table}

\begin{table}[H]
    \centering
    \footnotesize
\begin{tabular}{@{}ll c rrrr@{}}
\toprule
Model & Dataset & Abstains & \multicolumn{1}{c}{LoRA} & \multicolumn{1}{c}{sum log-prob} & \multicolumn{1}{c}{token-wise} & \multicolumn{1}{c}{\textbf{probe trace}} \\
\midrule
Qwen2.5-0.5B & TriviaQA & 0.76 & $-0.024$ & $-0.020$ & $+0.000$ & \textbf{$+0.036$} \\
 & NQ & 0.88 & $-0.054$ & $-0.046$ & $-0.034$ & \textbf{$-0.022$} \\
 & PopQA & 0.86 & \textbf{$+0.036$} & $-0.020$ & $-0.012$ & $+0.028$ \\
\addlinespace[2pt]
Qwen2.5-1.5B & TriviaQA & 0.71 & $+0.140$ & $+0.204$ & $+0.196$ & \textbf{$+0.228$} \\
 & NQ & 0.85 & $-0.026$ & $-0.014$ & $-0.038$ & \textbf{$+0.006$} \\
 & PopQA & 0.87 & \textbf{$+0.064$} & $+0.024$ & $+0.036$ & $+0.060$ \\
\bottomrule
\end{tabular}

    \caption{\textbf{Fine-tuning the model to abstain against gating the frozen model}: correct minus wrong at the abstention rate that the LoRA reaches. Bold: the best of a row.}
    \label{tab:lora}
\end{table}

\section{Reasoning: Further Tables}
\label{app:reasoning}

\begin{table}[H]
    \centering
    \scriptsize
    \setlength{\tabcolsep}{4pt}
\begin{tabular}{@{}ll cc ll ccc@{}}
\toprule
 & & \multicolumn{2}{c}{Vote weighted by} & \multicolumn{2}{c}{Paired difference [95\%]} & \multicolumn{3}{c}{AUROC} \\ \cmidrule(lr){3-4} \cmidrule(lr){5-6} \cmidrule(l){7-9}
Task & Model & LiLaVe$^\dagger$ & trace & Trace $-$ LiLaVe$^\dagger$ & LiLaVe$^\dagger$ $-$ SC & tok. & LiLaVe$^\dagger$ & trace \\
\midrule
\multicolumn{9}{@{}l}{\textit{Arithmetic word problems}} \\
GSM8K & Qwen2.5-0.5B & 0.474 & 0.478 & $+0.004$\,{\scriptsize[$-0.014$, $+0.022$]} & $+0.048$\,{\scriptsize[$+0.024$, $+0.074$]} & 0.821 & 0.830 & \textbf{0.875} \\
 & Qwen2.5-1.5B & 0.712 & 0.718 & $+0.006$\,{\scriptsize[$-0.010$, $+0.022$]} & $+0.056$\,{\scriptsize[$+0.032$, $+0.082$]} & 0.822 & 0.862 & \textbf{0.902} \\
 & SmolLM2-1.7B & 0.538 & 0.548 & $+0.010$\,{\scriptsize[$-0.008$, $+0.028$]} & $+0.048$\,{\scriptsize[$+0.024$, $+0.072$]} & 0.802 & 0.822 & \textbf{0.868} \\
 & Qwen2.5-3B & 0.843 & 0.848 & $+0.005$\,{\scriptsize[$-0.010$, $+0.018$]} & $+0.070$\,{\scriptsize[$+0.040$, $+0.098$]} & 0.881 & 0.903 & \textbf{0.936} \\
\addlinespace[2pt]
SVAMP & Qwen2.5-0.5B & 0.703 & 0.720 & $+0.017$\,{\scriptsize[$-0.010$, $+0.043$]} & $+0.010$\,{\scriptsize[$-0.020$, $+0.037$]} & 0.786 & 0.830 & \textbf{0.855} \\
 & Qwen2.5-1.5B & 0.877 & 0.870 & $-0.007$\,{\scriptsize[$-0.023$, $+0.010$]} & $+0.010$\,{\scriptsize[$-0.010$, $+0.033$]} & 0.827 & 0.889 & \textbf{0.895} \\
 & SmolLM2-1.7B & 0.667 & 0.683 & $+0.017$\,{\scriptsize[$-0.007$, $+0.040$]} & $+0.040$\,{\scriptsize[$+0.017$, $+0.063$]} & 0.767 & 0.804 & \textbf{0.857} \\
 & Qwen2.5-3B & 0.910 & 0.940 & $+0.030$\,{\scriptsize[$+0.013$, $+0.050$]} & $+0.017$\,{\scriptsize[$+0.003$, $+0.033$]} & 0.852 & 0.917 & \textbf{0.938} \\
\midrule
\multicolumn{9}{@{}l}{\textit{Harder mathematics}} \\
MATH & Qwen2.5-0.5B & 0.318 & 0.328 & $+0.010$\,{\scriptsize[$-0.005$, $+0.028$]} & $+0.013$\,{\scriptsize[$-0.003$, $+0.030$]} & 0.845 & 0.863 & \textbf{0.888} \\
 & Qwen2.5-1.5B & 0.490 & 0.493 & $+0.003$\,{\scriptsize[$-0.020$, $+0.028$]} & $+0.008$\,{\scriptsize[$-0.013$, $+0.030$]} & 0.832 & 0.883 & \textbf{0.910} \\
 & Qwen2.5-3B & 0.648 & 0.650 & $+0.003$\,{\scriptsize[$-0.018$, $+0.023$]} & $+0.003$\,{\scriptsize[$-0.013$, $+0.018$]} & 0.895 & 0.913 & \textbf{0.932} \\
\midrule
\multicolumn{9}{@{}l}{\textit{Logic}} \\
ProofWriter & Qwen2.5-0.5B & 0.503 & 0.495 & $-0.008$\,{\scriptsize[$-0.035$, $+0.020$]} & $+0.033$\,{\scriptsize[$-0.003$, $+0.068$]} & 0.643 & 0.786 & \textbf{0.813} \\
 & Qwen2.5-1.5B & 0.550 & 0.560 & $+0.010$\,{\scriptsize[$-0.010$, $+0.030$]} & $+0.063$\,{\scriptsize[$+0.033$, $+0.093$]} & 0.603 & 0.707 & \textbf{0.747} \\
 & Qwen2.5-3B & 0.745 & 0.798 & $+0.053$\,{\scriptsize[$+0.030$, $+0.075$]} & $+0.035$\,{\scriptsize[$+0.010$, $+0.063$]} & 0.742 & 0.838 & \textbf{0.875} \\
\addlinespace[2pt]
Logical deduction & Qwen2.5-0.5B & 0.250 & 0.240 & $-0.010$\,{\scriptsize[$-0.033$, $+0.013$]} & $+0.005$\,{\scriptsize[$-0.023$, $+0.033$]} & 0.611 & 0.683 & \textbf{0.690} \\
 & Qwen2.5-1.5B & 0.370 & 0.380 & $+0.010$\,{\scriptsize[$-0.010$, $+0.030$]} & $+0.008$\,{\scriptsize[$-0.018$, $+0.033$]} & 0.600 & 0.652 & \textbf{0.665} \\
\midrule
\multicolumn{9}{@{}l}{\textit{Knowledge-dependent reasoning}} \\
StrategyQA & Qwen2.5-0.5B & 0.535 & 0.548 & $+0.013$\,{\scriptsize[$-0.008$, $+0.030$]} & $+0.000$\,{\scriptsize[$-0.025$, $+0.025$]} & 0.604 & 0.683 & \textbf{0.714} \\
 & Qwen2.5-1.5B & 0.583 & 0.595 & $+0.013$\,{\scriptsize[$+0.000$, $+0.025$]} & $-0.003$\,{\scriptsize[$-0.020$, $+0.015$]} & 0.616 & 0.661 & \textbf{0.703} \\
 & SmolLM2-1.7B & 0.613 & 0.625 & $+0.013$\,{\scriptsize[$-0.008$, $+0.035$]} & $-0.013$\,{\scriptsize[$-0.035$, $+0.010$]} & 0.625 & 0.637 & \textbf{0.668} \\
 & Qwen2.5-3B & 0.600 & 0.628 & $+0.028$\,{\scriptsize[$+0.013$, $+0.045$]} & $+0.010$\,{\scriptsize[$+0.000$, $+0.023$]} & 0.675 & 0.776 & \textbf{0.788} \\
\addlinespace[2pt]
ARC-Challenge & Qwen2.5-0.5B & 0.360 & 0.378 & $+0.018$\,{\scriptsize[$-0.003$, $+0.038$]} & $+0.003$\,{\scriptsize[$-0.020$, $+0.028$]} & 0.630 & 0.714 & \textbf{0.725} \\
 & Qwen2.5-1.5B & 0.710 & 0.723 & $+0.013$\,{\scriptsize[$-0.003$, $+0.028$]} & $-0.003$\,{\scriptsize[$-0.018$, $+0.013$]} & 0.723 & 0.781 & \textbf{0.783} \\
 & SmolLM2-1.7B & 0.490 & 0.500 & $+0.010$\,{\scriptsize[$-0.015$, $+0.033$]} & $+0.033$\,{\scriptsize[$+0.008$, $+0.058$]} & 0.625 & 0.712 & \textbf{0.751} \\
\bottomrule
\end{tabular}

    \caption{\textbf{The probe trace against our LiLaVe-style verifier\re{}} on the cells of \cref{tab:vote}: accuracy of the vote among eight samples weighted by the verifier and by the probe trace; paired differences with 95\% bootstrap intervals; AUROC of ``this solution is correct'' (bold: highest).}
    \label{tab:vote-full}
\end{table}

\begin{table}[H]
    \centering
    \scriptsize
    \setlength{\tabcolsep}{4pt}
\begin{tabular}{@{}ll ccc ccc ccc cc@{}}
\toprule
 & & \multicolumn{3}{c}{Self-consistency} & \multicolumn{3}{c}{Trace vote} & \multicolumn{3}{c}{Oracle} & \multicolumn{2}{c}{Confident half} \\ \cmidrule(lr){3-5} \cmidrule(lr){6-8} \cmidrule(lr){9-11} \cmidrule(l){12-13}
Task & Model & $k{=}2$ & 4 & 8 & $k{=}2$ & 4 & 8 & $k{=}2$ & 4 & 8 & SC & Trace \\
\midrule
GSM8K & Qwen2.5-0.5B & 0.328 & 0.408 & 0.426 & 0.380 & 0.448 & 0.478 & 0.430 & 0.552 & 0.642 & 0.679 & 0.768 \\
 & Qwen2.5-1.5B & 0.514 & 0.618 & 0.656 & 0.594 & 0.658 & 0.718 & 0.636 & 0.762 & 0.856 & 0.914 & 0.976 \\
 & SmolLM2-1.7B & 0.342 & 0.428 & 0.490 & 0.414 & 0.494 & 0.548 & 0.464 & 0.588 & 0.718 & 0.754 & 0.836 \\
 & Qwen2.5-3B & 0.643 & 0.753 & 0.773 & 0.733 & 0.813 & 0.848 & 0.768 & 0.855 & 0.910 & 0.974 & 0.985 \\
\addlinespace[2pt]
SVAMP & Qwen2.5-0.5B & 0.530 & 0.633 & 0.693 & 0.587 & 0.663 & 0.720 & 0.690 & 0.800 & 0.873 & 0.870 & 0.933 \\
 & Qwen2.5-1.5B & 0.683 & 0.807 & 0.867 & 0.793 & 0.830 & 0.870 & 0.840 & 0.903 & 0.943 & 0.982 & 0.993 \\
 & SmolLM2-1.7B & 0.400 & 0.567 & 0.627 & 0.530 & 0.673 & 0.683 & 0.593 & 0.743 & 0.840 & 0.848 & 0.933 \\
 & Qwen2.5-3B & 0.837 & 0.893 & 0.893 & 0.877 & 0.913 & 0.940 & 0.903 & 0.933 & 0.960 & 0.989 & 1.000 \\
\addlinespace[2pt]
MATH & Qwen2.5-0.5B & 0.250 & 0.280 & 0.305 & 0.260 & 0.288 & 0.328 & 0.305 & 0.383 & 0.475 & 0.530 & 0.585 \\
 & Qwen2.5-1.5B & 0.388 & 0.445 & 0.483 & 0.423 & 0.473 & 0.493 & 0.485 & 0.560 & 0.630 & 0.776 & 0.835 \\
 & Qwen2.5-3B & 0.563 & 0.615 & 0.645 & 0.563 & 0.615 & 0.650 & 0.598 & 0.663 & 0.738 & 0.898 & 0.955 \\
\addlinespace[2pt]
ProofWriter & Qwen2.5-0.5B & 0.348 & 0.430 & 0.470 & 0.365 & 0.430 & 0.495 & 0.425 & 0.658 & 0.843 & 0.545 & 0.570 \\
 & Qwen2.5-1.5B & 0.468 & 0.483 & 0.488 & 0.500 & 0.535 & 0.560 & 0.613 & 0.815 & 0.918 & 0.556 & 0.670 \\
 & Qwen2.5-3B & 0.618 & 0.658 & 0.710 & 0.678 & 0.743 & 0.798 & 0.720 & 0.868 & 0.960 & 0.845 & 0.935 \\
\addlinespace[2pt]
Logical deduction & Qwen2.5-0.5B & 0.188 & 0.228 & 0.245 & 0.188 & 0.233 & 0.240 & 0.275 & 0.463 & 0.660 & 0.265 & 0.290 \\
 & Qwen2.5-1.5B & 0.275 & 0.300 & 0.363 & 0.283 & 0.325 & 0.380 & 0.428 & 0.640 & 0.840 & 0.423 & 0.470 \\
\addlinespace[2pt]
StrategyQA & Qwen2.5-0.5B & 0.460 & 0.535 & 0.535 & 0.483 & 0.538 & 0.548 & 0.620 & 0.838 & 0.943 & 0.561 & 0.570 \\
 & Qwen2.5-1.5B & 0.530 & 0.558 & 0.585 & 0.573 & 0.580 & 0.595 & 0.683 & 0.828 & 0.943 & 0.629 & 0.625 \\
 & SmolLM2-1.7B & 0.600 & 0.620 & 0.625 & 0.623 & 0.615 & 0.625 & 0.758 & 0.880 & 0.950 & 0.688 & 0.740 \\
 & Qwen2.5-3B & 0.590 & 0.598 & 0.590 & 0.603 & 0.613 & 0.628 & 0.635 & 0.725 & 0.818 & 0.715 & 0.800 \\
\addlinespace[2pt]
ARC-Challenge & Qwen2.5-0.5B & 0.300 & 0.330 & 0.358 & 0.300 & 0.355 & 0.378 & 0.385 & 0.563 & 0.730 & 0.413 & 0.450 \\
 & Qwen2.5-1.5B & 0.618 & 0.710 & 0.713 & 0.645 & 0.705 & 0.723 & 0.710 & 0.838 & 0.895 & 0.849 & 0.875 \\
 & SmolLM2-1.7B & 0.400 & 0.455 & 0.458 & 0.433 & 0.485 & 0.500 & 0.535 & 0.685 & 0.815 & 0.581 & 0.665 \\
\bottomrule
\end{tabular}

    \caption{\textbf{Accuracy for two, four and eight samples}, and accuracy on the half of the test questions on which each vote is most confident (eight samples).}
    \label{tab:vote-k}
\end{table}

\begin{table}[H]
    \centering
    \footnotesize
\begin{tabular}{@{}ll cc l cc@{}}
\toprule
 & & & & & \multicolumn{2}{c}{AUROC of the critic} \\ \cmidrule(l){6-7}
Fitted on $\rightarrow$ applied to & Model & SC & Trace vote & Trace $-$ SC [95\%] & transferred & fitted on the target \\
\midrule
GSM8K $\rightarrow$ SVAMP & Qwen2.5-0.5B & 0.693 & 0.693 & $+0.000$\,{\scriptsize[$-0.030$, $+0.030$]} & 0.816 & 0.855 \\
 & Qwen2.5-1.5B & 0.867 & 0.877 & $+0.010$\,{\scriptsize[$-0.013$, $+0.033$]} & 0.875 & 0.895 \\
 & SmolLM2-1.7B & 0.627 & 0.677 & $+0.050$\,{\scriptsize[$+0.017$, $+0.083$]} & 0.797 & 0.857 \\
\addlinespace[2pt]
SVAMP $\rightarrow$ GSM8K & Qwen2.5-0.5B & 0.426 & 0.456 & $+0.030$\,{\scriptsize[$+0.006$, $+0.058$]} & 0.828 & 0.875 \\
 & Qwen2.5-1.5B & 0.656 & 0.690 & $+0.034$\,{\scriptsize[$+0.006$, $+0.060$]} & 0.834 & 0.902 \\
 & SmolLM2-1.7B & 0.490 & 0.524 & $+0.034$\,{\scriptsize[$+0.008$, $+0.060$]} & 0.804 & 0.868 \\
\bottomrule
\end{tabular}

    \caption{\textbf{Transfer between datasets}: critics fitted on the fitting questions of one dataset and applied unchanged to the test questions of another (eight samples).}
    \label{tab:transfer}
\end{table}

\begin{table}[H]
    \centering
    \scriptsize
    \setlength{\tabcolsep}{4pt}
\begin{tabular}{@{}ll c ccc ccc@{}}
\toprule
 & & & \multicolumn{3}{c}{Mean samples to reach SC@8} & \multicolumn{3}{c}{Accuracy at a mean of 3 samples} \\ \cmidrule(lr){4-6} \cmidrule(l){7-9}
Task & Model & SC@8 & count rule & trace vote, fixed $k$ & \textbf{trace rule} & count rule & trace vote, fixed $k$ & \textbf{trace rule} \\
\midrule
GSM8K & Qwen2.5-0.5B & 0.426 & 6.33 & \textbf{3.15} & 3.60 & 0.381 & 0.422 & 0.402 \\
 & Qwen2.5-1.5B & 0.656 & 5.18 & 3.90 & \textbf{2.37} & 0.610 & 0.638 & 0.672 \\
 & SmolLM2-1.7B & 0.490 & 7.04 & 3.91 & \textbf{3.67} & 0.416 & 0.448 & 0.469 \\
 & Qwen2.5-3B & 0.773 & 2.89 & 2.80 & \textbf{1.81} & 0.780 & 0.783 & 0.839 \\
\addlinespace[2pt]
SVAMP & Qwen2.5-0.5B & 0.693 & 6.98 & 5.00 & \textbf{3.64} & 0.620 & 0.650 & 0.677 \\
 & Qwen2.5-1.5B & 0.867 & 6.25 & 5.67 & \textbf{4.05} & 0.831 & 0.833 & 0.860 \\
 & SmolLM2-1.7B & 0.627 & 3.88 & \textbf{3.26} & 3.52 & 0.557 & 0.610 & 0.613 \\
 & Qwen2.5-3B & 0.893 & 2.29 & 3.14 & \textbf{1.37} & 0.897 & 0.890 & 0.938 \\
\addlinespace[2pt]
StrategyQA & Qwen2.5-0.5B & 0.535 & 5.45 & 3.94 & \textbf{1.44} & 0.526 & 0.493 & 0.519 \\
 & Qwen2.5-1.5B & 0.585 & 7.32 & 7.00 & \textbf{4.14} & 0.567 & 0.575 & 0.558 \\
 & SmolLM2-1.7B & 0.625 & 5.27 & 5.38 & \textbf{4.62} & 0.620 & 0.610 & 0.610 \\
\addlinespace[2pt]
ARC-Challenge & Qwen2.5-0.5B & 0.358 & 3.59 & 4.50 & \textbf{1.99} & 0.354 & 0.355 & 0.359 \\
 & Qwen2.5-1.5B & 0.713 & 3.46 & 4.43 & \textbf{2.42} & 0.709 & 0.675 & 0.715 \\
 & SmolLM2-1.7B & 0.458 & 7.04 & 3.21 & \textbf{1.87} & 0.455 & 0.450 & 0.475 \\
\bottomrule
\end{tabular}

    \caption{\textbf{Sampling until the critic is satisfied.} Mean number of samples each rule needs to reach the accuracy of self-consistency with eight samples (SC@8; bold: fewest), and accuracy at a mean of three samples. Thresholds are swept on the test questions.}
    \label{tab:adaptive}
\end{table}

\begin{table}[H]
    \centering
    \scriptsize
    \setlength{\tabcolsep}{4pt}
\begin{tabular}{@{}ll r rrrr rr@{}}
\toprule
 & & & \multicolumn{4}{c}{New random splits, critic refitted} & \multicolumn{2}{c}{4 of the 8 samples} \\ \cmidrule(lr){4-7} \cmidrule(l){8-9}
Task & Model & \multicolumn{1}{c}{Original} & \multicolumn{1}{c}{mean $\pm$ s.d.} & \multicolumn{1}{c}{min} & \multicolumn{1}{c}{max} & \multicolumn{1}{c}{positive} & \multicolumn{1}{c}{mean $\pm$ s.d.} & \multicolumn{1}{c}{positive} \\
\midrule
GSM8K & Qwen2.5-0.5B & $+0.052$ & $+0.056$ $\pm$ 0.008 & $+0.046$ & $+0.070$ & 10\,/\,10 & $+0.048$ $\pm$ 0.009 & 20\,/\,20 \\
 & Qwen2.5-1.5B & $+0.062$ & $+0.061$ $\pm$ 0.007 & $+0.048$ & $+0.074$ & 10\,/\,10 & $+0.064$ $\pm$ 0.011 & 20\,/\,20 \\
 & SmolLM2-1.7B & $+0.058$ & $+0.058$ $\pm$ 0.009 & $+0.046$ & $+0.076$ & 10\,/\,10 & $+0.066$ $\pm$ 0.013 & 20\,/\,20 \\
 & Qwen2.5-3B & $+0.075$ & $+0.074$ $\pm$ 0.010 & $+0.058$ & $+0.085$ & 10\,/\,10 & $+0.066$ $\pm$ 0.011 & 20\,/\,20 \\
\addlinespace[2pt]
SVAMP & Qwen2.5-0.5B & $+0.027$ & $+0.028$ $\pm$ 0.016 & $+0.010$ & $+0.057$ & 10\,/\,10 & $+0.052$ $\pm$ 0.015 & 20\,/\,20 \\
 & Qwen2.5-1.5B & $+0.003$ & $+0.016$ $\pm$ 0.009 & $+0.000$ & $+0.037$ & 9\,/\,10 & $+0.045$ $\pm$ 0.010 & 20\,/\,20 \\
 & SmolLM2-1.7B & $+0.057$ & $+0.054$ $\pm$ 0.012 & $+0.030$ & $+0.070$ & 10\,/\,10 & $+0.090$ $\pm$ 0.017 & 20\,/\,20 \\
 & Qwen2.5-3B & $+0.047$ & $+0.020$ $\pm$ 0.006 & $+0.010$ & $+0.030$ & 10\,/\,10 & $+0.032$ $\pm$ 0.010 & 20\,/\,20 \\
\addlinespace[2pt]
MATH & Qwen2.5-0.5B & $+0.023$ & $+0.018$ $\pm$ 0.006 & $+0.010$ & $+0.028$ & 10\,/\,10 & $+0.024$ $\pm$ 0.009 & 20\,/\,20 \\
 & Qwen2.5-1.5B & $+0.010$ & $+0.017$ $\pm$ 0.009 & $+0.003$ & $+0.033$ & 10\,/\,10 & $+0.022$ $\pm$ 0.011 & 19\,/\,20 \\
 & Qwen2.5-3B & $+0.005$ & $+0.007$ $\pm$ 0.005 & $+0.000$ & $+0.015$ & 8\,/\,10 & $+0.001$ $\pm$ 0.010 & 10\,/\,20 \\
\addlinespace[2pt]
ProofWriter & Qwen2.5-0.5B & $+0.025$ & $+0.034$ $\pm$ 0.011 & $+0.013$ & $+0.045$ & 10\,/\,10 & $+0.011$ $\pm$ 0.023 & 13\,/\,20 \\
 & Qwen2.5-1.5B & $+0.073$ & $+0.081$ $\pm$ 0.014 & $+0.063$ & $+0.110$ & 10\,/\,10 & $+0.051$ $\pm$ 0.013 & 20\,/\,20 \\
 & Qwen2.5-3B & $+0.088$ & $+0.071$ $\pm$ 0.009 & $+0.060$ & $+0.088$ & 10\,/\,10 & $+0.079$ $\pm$ 0.016 & 20\,/\,20 \\
\addlinespace[2pt]
Logical deduction & Qwen2.5-0.5B & $-0.005$ & $-0.005$ $\pm$ 0.007 & $-0.018$ & $+0.010$ & 1\,/\,10 & $+0.001$ $\pm$ 0.013 & 12\,/\,20 \\
 & Qwen2.5-1.5B & $+0.018$ & $+0.009$ $\pm$ 0.011 & $-0.008$ & $+0.033$ & 8\,/\,10 & $+0.021$ $\pm$ 0.012 & 19\,/\,20 \\
\addlinespace[2pt]
StrategyQA & Qwen2.5-0.5B & $+0.013$ & $+0.000$ $\pm$ 0.012 & $-0.010$ & $+0.033$ & 3\,/\,10 & $+0.003$ $\pm$ 0.011 & 11\,/\,20 \\
 & Qwen2.5-1.5B & $+0.010$ & $+0.005$ $\pm$ 0.008 & $-0.013$ & $+0.018$ & 7\,/\,10 & $+0.008$ $\pm$ 0.012 & 15\,/\,20 \\
 & SmolLM2-1.7B & $+0.000$ & $+0.005$ $\pm$ 0.008 & $-0.013$ & $+0.018$ & 7\,/\,10 & $-0.001$ $\pm$ 0.011 & 9\,/\,20 \\
 & Qwen2.5-3B & $+0.038$ & $+0.035$ $\pm$ 0.009 & $+0.023$ & $+0.053$ & 10\,/\,10 & $+0.021$ $\pm$ 0.010 & 20\,/\,20 \\
\addlinespace[2pt]
ARC-Challenge & Qwen2.5-0.5B & $+0.020$ & $+0.013$ $\pm$ 0.009 & $+0.000$ & $+0.033$ & 9\,/\,10 & $+0.009$ $\pm$ 0.017 & 12\,/\,20 \\
 & Qwen2.5-1.5B & $+0.010$ & $+0.017$ $\pm$ 0.007 & $+0.005$ & $+0.030$ & 10\,/\,10 & $+0.004$ $\pm$ 0.010 & 14\,/\,20 \\
 & SmolLM2-1.7B & $+0.043$ & $+0.032$ $\pm$ 0.012 & $+0.018$ & $+0.058$ & 10\,/\,10 & $+0.025$ $\pm$ 0.015 & 19\,/\,20 \\
\bottomrule
\end{tabular}

    \caption{\textbf{Stability of the gain of the trace-weighted vote over self-consistency.} Original: the cell of \cref{tab:vote}. New random splits: fitting and test questions pooled and split again at random, critic refitted. 4 of the 8 samples: the original critic, votes among random subsets of four samples.}
    \label{tab:stability}
\end{table}

\begin{table}[H]
    \centering
    \scriptsize
    \setlength{\tabcolsep}{4pt}
\begin{tabular}{@{}ll l c ccc l c@{}}
\toprule
Task & Model & Sampling seed & Fit / test & Greedy & SC & Trace vote & Trace $-$ SC [95\%] & AUROC: tok.\ / trace \\
\midrule
GSM8K & Qwen2.5-0.5B & first run & 400 / 500 & 0.346 & 0.426 & 0.478 & $+0.052$\,{\scriptsize[$+0.026$, $+0.080$]} & 0.82 / 0.87 \\
 &  & 1 & 300 / 400 & 0.350 & 0.415 & 0.460 & $+0.045$\,{\scriptsize[$+0.018$, $+0.073$]} & 0.82 / 0.88 \\
 &  & 2 & 300 / 400 & 0.350 & 0.428 & 0.468 & $+0.040$\,{\scriptsize[$+0.015$, $+0.068$]} & 0.81 / 0.86 \\
\addlinespace[2pt]
GSM8K & Qwen2.5-1.5B & first run & 400 / 500 & 0.556 & 0.656 & 0.718 & $+0.062$\,{\scriptsize[$+0.034$, $+0.088$]} & 0.82 / 0.90 \\
 &  & 1 & 300 / 400 & 0.560 & 0.678 & 0.723 & $+0.045$\,{\scriptsize[$+0.020$, $+0.073$]} & 0.83 / 0.90 \\
 &  & 2 & 300 / 400 & 0.560 & 0.685 & 0.750 & $+0.065$\,{\scriptsize[$+0.040$, $+0.093$]} & 0.83 / 0.90 \\
\bottomrule
\end{tabular}

    \caption{\textbf{Repetitions with another sampling seed.} Each repetition uses the first \V{r.seeds.n.train} fitting and the first \V{r.seeds.n.test} test questions of its cell, samples the eight solutions again with another seed and refits the critic; the greedy solutions are the same. First run: the cell of \cref{tab:vote}, with all its questions. Fit / test: numbers of fitting and test questions.}
    \label{tab:seeds}
\end{table}

\section{Jury: All Settings}
\label{app:jury}

\begin{figure}[H]
    \centering
    \includegraphics[width=0.84\linewidth]{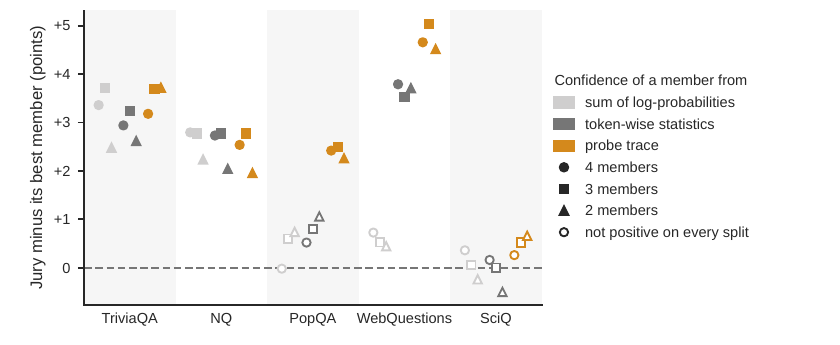}
    \caption{\textbf{The jury's gain over its best member depends on where the members' confidences come from}: the summed log-probability of the answer, the token-wise control, or the probe trace, each calibrated per member. Markers are the member sets of \cref{tab:jury} (small models only); filled markers are positive on every one of the \V{j.splits} splits.}
    \label{fig:jury}
\end{figure}

\begin{table}[H]
    \centering
    \scriptsize
    \setlength{\tabcolsep}{3pt}
\begin{tabular}{@{}ll cc lll ccc@{}}
\toprule
 & & & & \multicolumn{3}{c}{Jury accuracy (difference to the best member, splits positive)} & \multicolumn{3}{c}{Confident half} \\ \cmidrule(lr){5-7} \cmidrule(l){8-10}
Dataset & Members & Best & Oracle & sum log-prob & token-wise & \textbf{probe trace} & sum & tok. & trace \\
\midrule
TriviaQA & 0.5B, 1.5B, SmolLM2, 3B & 0.511 & 0.620 & 0.545 {\scriptsize($+0.034$, 10)} & 0.540 {\scriptsize($+0.029$, 10)} & 0.543 {\scriptsize($+0.032$, 10)} & 0.798 & 0.809 & 0.825 \\
 & 1.5B, SmolLM2, 3B & 0.511 & 0.615 & 0.548 {\scriptsize($+0.037$, 10)} & 0.543 {\scriptsize($+0.032$, 10)} & 0.548 {\scriptsize($+0.037$, 10)} & 0.799 & 0.807 & 0.827 \\
 & SmolLM2, 3B & 0.511 & 0.591 & 0.536 {\scriptsize($+0.025$, 10)} & 0.537 {\scriptsize($+0.026$, 10)} & 0.548 {\scriptsize($+0.037$, 10)} & 0.808 & 0.810 & 0.850 \\
 & Qwen2.5-7B, Llama-3-8B & 0.744 & 0.785 & 0.729 {\scriptsize($-0.015$, 1)} & 0.731 {\scriptsize($-0.013$, 1)} & 0.740 {\scriptsize($-0.004$, 3)} & 0.938 & 0.939 & 0.943 \\
\addlinespace[2pt]
NQ & 0.5B, 1.5B, SmolLM2, 3B & 0.180 & 0.308 & 0.208 {\scriptsize($+0.028$, 10)} & 0.208 {\scriptsize($+0.027$, 10)} & 0.206 {\scriptsize($+0.025$, 10)} & 0.305 & 0.315 & 0.322 \\
 & 1.5B, SmolLM2, 3B & 0.180 & 0.299 & 0.208 {\scriptsize($+0.028$, 10)} & 0.208 {\scriptsize($+0.028$, 10)} & 0.208 {\scriptsize($+0.028$, 10)} & 0.305 & 0.315 & 0.324 \\
 & SmolLM2, 3B & 0.180 & 0.260 & 0.203 {\scriptsize($+0.022$, 10)} & 0.201 {\scriptsize($+0.020$, 10)} & 0.200 {\scriptsize($+0.020$, 10)} & 0.317 & 0.316 & 0.321 \\
 & Qwen2.5-7B, Llama-3-8B & 0.286 & 0.344 & 0.293 {\scriptsize($+0.007$, 7)} & 0.297 {\scriptsize($+0.011$, 10)} & 0.301 {\scriptsize($+0.015$, 10)} & 0.453 & 0.463 & 0.467 \\
\addlinespace[2pt]
PopQA & 0.5B, 1.5B, SmolLM2, 3B & 0.158 & 0.231 & 0.158 {\scriptsize($+0.000$, 4)} & 0.163 {\scriptsize($+0.005$, 7)} & 0.182 {\scriptsize($+0.024$, 10)} & 0.286 & 0.309 & 0.350 \\
 & 1.5B, SmolLM2, 3B & 0.158 & 0.215 & 0.164 {\scriptsize($+0.006$, 7)} & 0.166 {\scriptsize($+0.008$, 9)} & 0.183 {\scriptsize($+0.025$, 10)} & 0.294 & 0.312 & 0.348 \\
 & SmolLM2, 3B & 0.158 & 0.202 & 0.165 {\scriptsize($+0.007$, 8)} & 0.169 {\scriptsize($+0.011$, 9)} & 0.181 {\scriptsize($+0.023$, 10)} & 0.306 & 0.312 & 0.340 \\
 & Qwen2.5-7B, Llama-3-8B & 0.261 & 0.282 & 0.252 {\scriptsize($-0.008$, 0)} & 0.256 {\scriptsize($-0.005$, 1)} & 0.259 {\scriptsize($-0.002$, 4)} & 0.439 & 0.450 & 0.468 \\
\addlinespace[2pt]
WebQuestions & 0.5B, 1.5B, SmolLM2, 3B & 0.289 & 0.445 & 0.296 {\scriptsize($+0.007$, 6)} & 0.327 {\scriptsize($+0.038$, 10)} & 0.335 {\scriptsize($+0.047$, 10)} & 0.402 & 0.446 & 0.506 \\
 & 1.5B, SmolLM2, 3B & 0.289 & 0.428 & 0.294 {\scriptsize($+0.005$, 6)} & 0.324 {\scriptsize($+0.035$, 10)} & 0.339 {\scriptsize($+0.050$, 10)} & 0.400 & 0.452 & 0.509 \\
 & SmolLM2, 3B & 0.293 & 0.390 & 0.297 {\scriptsize($+0.004$, 6)} & 0.330 {\scriptsize($+0.037$, 10)} & 0.338 {\scriptsize($+0.045$, 10)} & 0.390 & 0.455 & 0.513 \\
\addlinespace[2pt]
SciQ & 0.5B, 1.5B, SmolLM2, 3B & 0.537 & 0.677 & 0.540 {\scriptsize($+0.004$, 8)} & 0.538 {\scriptsize($+0.002$, 6)} & 0.539 {\scriptsize($+0.003$, 5)} & 0.758 & 0.753 & 0.760 \\
 & 1.5B, SmolLM2, 3B & 0.537 & 0.656 & 0.537 {\scriptsize($+0.001$, 6)} & 0.537 {\scriptsize($+0.000$, 5)} & 0.542 {\scriptsize($+0.005$, 6)} & 0.761 & 0.754 & 0.768 \\
 & SmolLM2, 3B & 0.537 & 0.608 & 0.534 {\scriptsize($-0.002$, 5)} & 0.532 {\scriptsize($-0.005$, 3)} & 0.543 {\scriptsize($+0.007$, 7)} & 0.741 & 0.734 & 0.752 \\
\bottomrule
\end{tabular}

    \caption{\textbf{Jury accuracy for three sources of confidence} (means over \V{j.splits} splits; in parentheses the difference to the best member and the number of splits in which it is positive), the oracle (some member is correct) and the accuracy on the more confident half of the questions.}
    \label{tab:jury-full}
\end{table}

\section{When Selection Works}
\label{app:when}

\section{When the gold answer becomes readable}
\label{app:gold-prefix}
For each of 2,400 model--question pairs we replay a stored greedy rationale. At every token boundary we append the same answer cue and teacher-force that question's full gold-answer string. We read each upper layer with final normalisation and the output head. This diagnostic has access to the key; the deployed reader in \cref{fig:overview} scores the model's completed solution from its own features. A positive change in gold log probability describes readability under the cue. Determining the time of an internal computation would require further evidence.

\begin{figure}[htbp]
\centering
\includegraphics[height=0.61\textheight,width=0.94\linewidth,keepaspectratio]{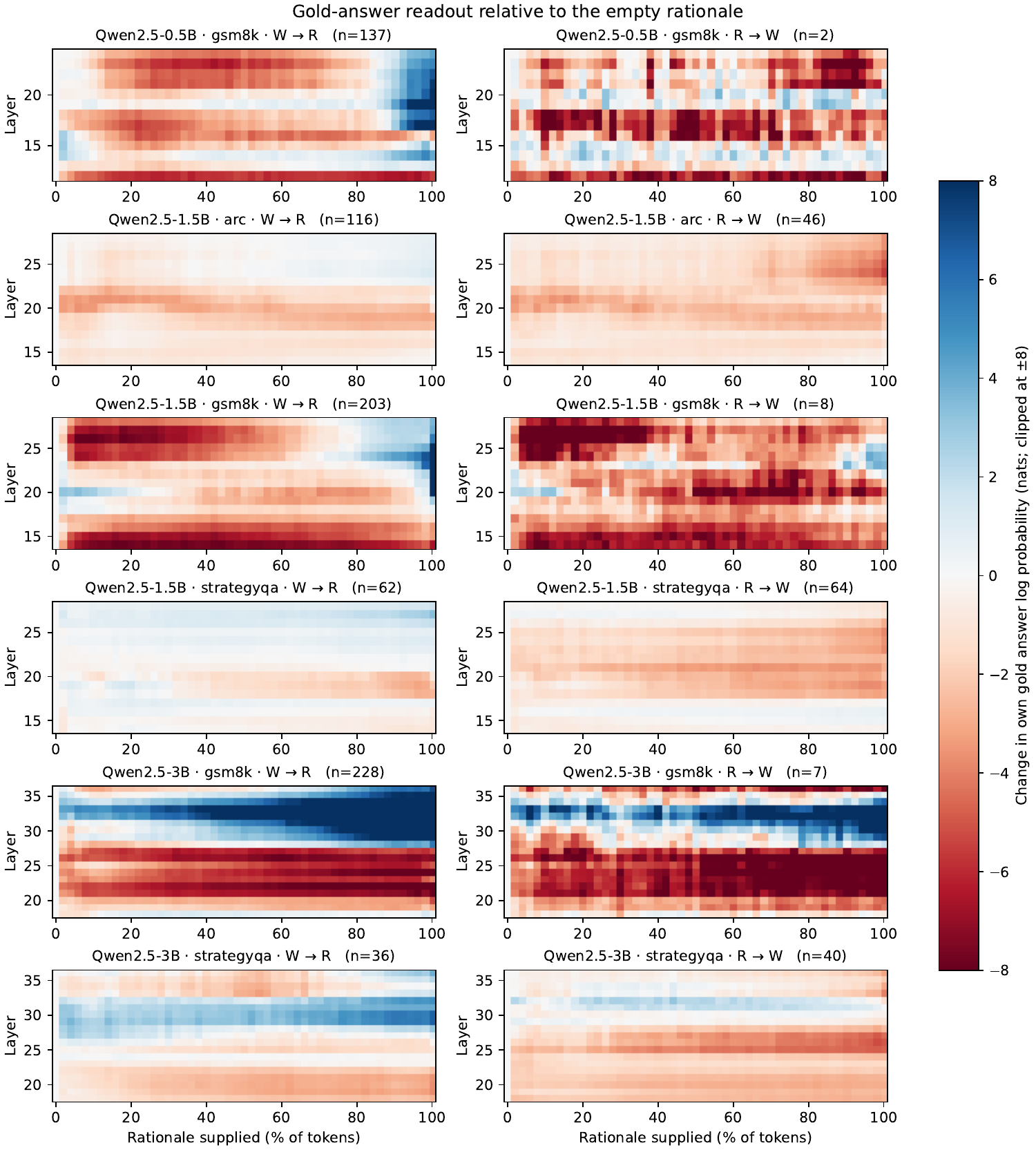}
\caption{\textbf{How the gold answer's readout changes as the model writes.} Each panel compares every prefix with that question's empty reasoning prefix at the same layer. Blue indicates increased gold-string log probability. The two columns condition on direct-answer and reasoning-answer correctness: wrong to right (left) and right to wrong (right). Each of six settings contains 400 questions before grouping. Different models share questions.}
\end{figure}

For GSM8K wrong-to-right cases with parseable competing answers, the median final-layer position of sustained preference for the gold string is 90\%, 79\%, and 74\% of rationale tokens for Qwen2.5-0.5B, 1.5B and 3B, respectively, conditional on ending ahead. Immediately before the first literal gold number, 52/78, 193/202 and 217/226 already prefer it to the direct wrong answer; 6/78, 128/202 and 181/226 retain that preference at every subsequent cut. Part of this preference precedes the rationale: at the empty prefix, 16/78, 80/202 and 37/228 comparable corrections already favour the gold answer. Excluding questions whose text contains the gold number, 6/75, 121/184 and 178/209 retain the preference from that anchor onward. In those already preferring gold at that anchor, the median lowest measured layer agreeing continuously through the final layer is 21/24, 23/28 and 28/36. Coverage differs appreciably: 78 of 137, 202 of 203 and 228 of 228 behavioural corrections have a parseable foil and a usable rationale. Absolute gold scores in the figure include the corrections missing a foil.

A stable shift can equally favour an error. On StrategyQA with Qwen2.5-1.5B, the median sustained-shift positions are 87\% for corrections and 94\% for regressions, using the final layer and the same two-candidate comparison. In 33 parseable regressions the retained rationale never literally names the new wrong yes/no answer; 31 already favour it at the last cut. The corresponding count for 3B is 16 of 20. Thus verbatim repetition of that answer cannot account for all observed shifts. Yes/no token preferences and option-letter priors complicate a layer-wise interpretation. Arithmetic regressions are rare (2, 8 and 7 total), and we do not infer a shared regression layer from them.

\section{Negative Results}
\label{app:negative}

\begin{table}[H]
    \centering
    \footnotesize
\begin{tabular}{@{}ll cccc@{}}
\toprule
Model & Eight solutions written line by line & Majority & Trace vote & Oracle & Distinct answers \\
\midrule
Qwen2.5-0.5B & independent samples, no resampling & 0.435 & 0.485 & 0.650 & 5.06 \\
 & resampled by the value probe & 0.470 & 0.485 & 0.605 & 2.83 \\
 & resampled at random (control) & 0.405 & 0.445 & 0.575 & 4.09 \\
\addlinespace[2pt]
Qwen2.5-1.5B & independent samples, no resampling & 0.645 & 0.700 & 0.820 & -- \\
 & resampled by the value probe & 0.695 & 0.690 & 0.825 & 2.27 \\
\bottomrule
\end{tabular}

    \caption{\textbf{Step-wise search with the trace} on 200 GSM8K test problems.}
    \label{tab:step}
\end{table}

\begin{table}[H]
    \centering
    \scriptsize
    \setlength{\tabcolsep}{4pt}
\begin{tabular}{@{}p{6.3cm} cc cc r@{}}
\toprule
 & \multicolumn{2}{c}{Added to the token-wise control} & \multicolumn{2}{c}{Added to the probe trace} & \\ \cmidrule(lr){2-3} \cmidrule(lr){4-5}
Additional read-out of the same answer & control & with it & trace & with it & \multicolumn{1}{c}{Change} \\
\midrule
Load test: dose of a ``doubt'' vector at which the answer yields; warning prompts & 0.850 & 0.859 & 0.885 & 0.875 & $-0.010$ \\ \addlinespace[1.5pt]
Causal trace (layer-wise patching effects) and layer-wise competition among candidates & 0.852 & 0.861 & 0.882 & 0.876 & $-0.006$ \\ \addlinespace[1.5pt]
Second looks: self-verification trace, retest under reordered examples, tracer item & 0.852 & 0.857 & 0.882 & 0.876 & $-0.005$ \\ \addlinespace[1.5pt]
In-prompt controls, TriviaQA: line-up of distractor answers and anchors & 0.851 & 0.851 & 0.883 & 0.881 & $-0.002$ \\ \addlinespace[1.5pt]
In-prompt controls, NQ: line-up of distractor answers and anchors & 0.727 & 0.735 & 0.764 & 0.743 & $-0.021$ \\ \addlinespace[1.5pt]
In-prompt controls, PopQA: line-up of distractor answers and anchors & 0.903 & 0.906 & 0.937 & 0.934 & $-0.003$ \\ \addlinespace[1.5pt]
Differential trace, TriviaQA: the same answer under twin questions, with a line-up & 0.851 & 0.852 & 0.883 & 0.883 & $+0.001$ \\ \addlinespace[1.5pt]
Differential trace, NQ: the same answer under twin questions, with a line-up & 0.727 & 0.755 & 0.764 & 0.760 & $-0.004$ \\ \addlinespace[1.5pt]
Differential trace, PopQA: the same answer under twin questions, with a line-up & 0.903 & 0.905 & 0.937 & 0.933 & $-0.004$ \\ \addlinespace[1.5pt]
\bottomrule
\end{tabular}

    \caption{\textbf{Further read-outs of the same answer} (Qwen2.5-1.5B; TriviaQA where no dataset is named): AUROC of the control and of the probe trace without and with the additional features, means over ten splits.}
    \label{tab:reread}
\end{table}

\begin{table}[H]
    \centering
    \footnotesize
\begin{tabular}{@{}l ccc@{}}
\toprule
Training data of the LoRA & Pseudo-label precision & Solutions & Greedy accuracy \\
\midrule
none (the frozen model) & -- & 0 & 0.341 \\
its own correct solutions to the labelled questions & -- & 309 & 0.360 \\
+ pseudo-labels chosen by self-consistency & 0.840 & 1309 & 0.348 \\
+ chosen by token-wise weights & 0.860 & 1309 & 0.359 \\
+ chosen by the trace vote & 0.897 & 1309 & 0.359 \\
+ chosen with the gold answers (upper bound) & 1.000 & 1757 & 0.354 \\
\bottomrule
\end{tabular}

    \caption{\textbf{Distilling selected solutions back into the model} (Qwen2.5-0.5B, GSM8K, 1319 test problems, one configuration and one seed).}
    \label{tab:distill}
\end{table}

\end{document}